%% file: neurips_2026.tex
\documentclass{article}

\usepackage{microtype}
\usepackage{graphicx}
\usepackage{amsmath,amssymb,amsthm,latexsym}
\usepackage{thm-restate} 
\usepackage{booktabs} 
\usepackage{multirow}
\usepackage{subcaption}
\usepackage{float}

\newcommand{\update}[1]{\textcolor{black}{{#1}}}
\newcommand{\updatearxiv}[1]{\textcolor{black}{{#1}}}

\newcommand{\lno}[1]{\textcolor{gray!60}{\scriptsize #1}}
\newcommand{\kw}[1]{\textcolor{deepgreen}{#1}}
\newcommand{\cmt}[1]{\textcolor{cyan}{\rmfamily #1}}
\newcommand{\str}[1]{\textcolor{red}{#1}}
\newcommand{\spk}[1]{\textcolor{blue}{\textbf{#1}}}

\newcommand{\exception}[1]{\text{\normalfont\ttfamily \textcolor{blue}{#1}}}
\newcommand{\return}[1]{\text{\normalfont\ttfamily \textcolor{deepgreen}{#1}}}

\newcommand{\defeq}[0] {:=}
\newcommand{\dom}[0]{\mathit{dom}}

\usepackage{hyperref}
\usepackage{stmaryrd}

\usepackage{booktabs}
\usepackage[normalem]{ulem}
\useunder{\uline}{\ul}{}

\usepackage{multicol}
\usepackage{ifthen}
\usepackage{thmtools}
\usepackage{tabularx}
\usepackage{xspace}
\usepackage{bbm}
\usepackage[normalem]{ulem}
\usepackage{hyperref}
\usepackage{cleveref}
\usepackage{float}
\usepackage[dvipsnames, svgnames]{xcolor}[table]
\usepackage{tikz}
\usepackage{wrapfig}

\definecolor{pythonGreen}{RGB}{0,153,0}

\usepackage{thmtools, thm-restate}

\definecolor{railgreen}{RGB}{34,139,34}
\definecolor{railorange}{RGB}{220,120,20}

\usepackage{rotating}

\usepackage[most]{tcolorbox}
\usepackage{wrapfig}

\usepackage{listings}
\definecolor{githubblue}{RGB}{49,46,138}
\definecolor{schemegreen}{RGB}{15,137,15}
\definecolor{operator}{RGB}{0,.3,.7}
\definecolor{azure}{rgb}{0,.3,.7}
\definecolor{comment_color}{rgb}{0.24, 0.51, 0.51}
\definecolor{applegreen}{rgb}{0.55, 0.71, 0.0}

\newcommand{\lang}{\textcolor{gray}{\textsf{Copper}}}

\definecolor{arsenic}{rgb}{0.23, 0.27, 0.29}
\definecolor{deepcarmine}{rgb}{0.66, 0.13, 0.24}

\DeclareRobustCommand{\propvar}{%
  \text{\textcolor{blue}{$\mathsf{P}$}}
}

\DeclareRobustCommand{\formula}{%
  \text{\textcolor{blue}{$\mathsf{F}$}}
}
\DeclareRobustCommand{\evidence}{%
  \text{\textcolor{blue}{$\mathsf{E}$}}
}
\DeclareRobustCommand{\logicor}{%
  \text{\textcolor{deepcarmine}{$\lor$}}
}
\DeclareRobustCommand{\logicand}{%
  \text{\textcolor{deepcarmine}{$\land$}}
}

\DeclareRobustCommand{\biconditional}{%
  \text{\textcolor{deepcarmine}{$\leftrightarrow$}}
}

\DeclareRobustCommand{\biconditional}{%
  \text{\textcolor{deepcarmine}{$\leftrightarrow$}}
}

\newcommand{\wmc}[2]{%
   \ifthenelse{ \equal{#2}{} }
      {\ensuremath{\textcolor{black}{\text{WMC}}\big(#1;\theta\big)}}
      {\ensuremath{\textcolor{black}{\text{WMC}}\big(#1;\theta,#2\big)}}
}
\newcommand{\simplewmc}[2]{%
   \ifthenelse{ \equal{#2}{} }
      {\ensuremath{\textcolor{black}{\text{WMC}}\big(#1\big)}}
      {\ensuremath{\textcolor{black}{\text{WMC}}\big(#1;#2\big)}}
}

\tcbuselibrary{listings}%
\tcbset{listing engine={listings}}

\usepackage{colortbl}
\definecolor{halfgray}{gray}{0.55}
\definecolor{ipython_frame}{RGB}{207, 207, 207}
\definecolor{deepblue}{rgb}{0,0,0.5}
\definecolor{deepred}{rgb}{0.6,0,0}
\definecolor{deepgreen}{rgb}{0,0.5,0}

\lstdefinelanguage[]{iPython}[]{python}{
    commentstyle=\color{cyan}\ttfamily,
    stringstyle=\color{red},
    keywordstyle=\color{deepblue}\ttb,
    keepspaces=true,
    showspaces=false,
    showstringspaces=false,
    morekeywords=[4]{assert},
    morekeywords=[3]{Implies,Or,And,Not},
    keywordstyle=[3]\color{blue}\bf\ttfamily,
    keywordstyle=[4]\color{deepred},
    frame=l,
    numbers=left,
    numberstyle=\normalsize\color{halfgray},
    xleftmargin={0.2cm},
    basicstyle=\fontfamily{cmtt}\normalsize,
    keywordstyle=\color{deepgreen},
}

\lstdefinelanguage{Scheme}{
  morekeywords=[1]{XOR,M,T,Good,Implies,And,Or,Biconditional,Not,Ref,Mref,Noise},
  morekeywords=[2]{begin},
  morekeywords=[3]{import, export},
  alsodigit=!\$\%&*+-./:<=>?@^_~,
  sensitive=true,
  escapeinside=`',
  morecomment=[l]{;},
  morecomment=[l]{\#},
  morecomment=[s]{\#|}{|\#},
  morestring=[b]",
  basicstyle=\ttfamily,
  keywordstyle=\bf\ttfamily\color[rgb]{0,.3,.7},
  commentstyle={\color[rgb]{0.24, 0.51, 0.51}},
  stringstyle={\color[rgb]{0.75, 0.49, 0.07}},
  upquote=true,
  breaklines=false, 
  breakatwhitespace=true,
  literate=*{`}{{`}}{1},
  showstringspaces=false,
}
\lstdefinestyle{churchstyle}{
  commentstyle=\color{gray},
  keywordstyle=\color{githubblue},
  numberstyle=\color{black}, 
  stringstyle=\color{red},
  basicstyle=\ttfamily\color{githubblue},
  breakatwhitespace=false,         
  breaklines=false,  
  captionpos=b,                    
  keepspaces=true,                 
  numbers=none,                    
  numbersep=5pt,                  
  showspaces=false,                
  showstringspaces=false,
  showtabs=false,                  
  tabsize=2,
  literate=*{\{}{{\textcolor{NavyBlue}{\{}}}{1}
        {\}}{{\textcolor{black}{\}}}}{1}
        {[}{{\textcolor{black}{[}}}{1}
        {]}{{\textcolor{black}{]}}}{1}
        {(}{{\textcolor{black}{(}}}{1}
        {)}{{\textcolor{black}{)}}}{1}%
}
\lstnewenvironment{tabularlstlisting}[1][]
 {%
  \lstset{aboveskip=-1.3ex,belowskip=-2.5ex,#1}%
 }
 {}

\lstdefinelanguage[]{problang}[]{python}{
    commentstyle=\color{cyan}\ttfamily,
    stringstyle=\color{red},
    keywordstyle=\color{deepblue}\ttb,
    keepspaces=true,
    showspaces=false,
    showstringspaces=false,
    morekeywords=[4]{assert},
    morekeywords=[3]{Implies,Or,And,Not,ValueError, Decision, Flip, observe, Factor, Categorical, prod},
    keywordstyle=[3]\color{blue}\bf\ttfamily,
    keywordstyle=[4]\color{deepred},
    frame=l,
    numbers=left,
    numberstyle=\scriptsize\color{halfgray},
    xleftmargin={0.2cm},
    basicstyle=\fontfamily{cmtt}\scriptsize,
    keywordstyle=\color{deepgreen},
}

\newcommand{\decision}{\textcolor{blue}{\texttt{\textbf{Flip}}}}
\newcommand{\observe}{\textcolor{blue}{\texttt{\textbf{observe}}}}
\newcommand{\categorical}{\textcolor{blue}{\texttt{\textbf{Categorical}}}}
\newcommand{\factor}{\textcolor{blue}{\texttt{\textbf{Factor}}}}

\usetikzlibrary{positioning, shapes, arrows.meta, backgrounds, calc}
\usetikzlibrary{arrows.meta, decorations.pathreplacing}
\usetikzlibrary{calc}

\usepackage[main, final]{neurips_2026}

\usepackage[utf8]{inputenc} 
\usepackage[T1]{fontenc}    
\usepackage{hyperref}       
\usepackage{url}            
\usepackage{booktabs}       
\usepackage{amsfonts}       
\usepackage{nicefrac}       
\usepackage{microtype}      
\usepackage{xcolor}         
\usepackage{tikz}
\usetikzlibrary{shadows}

\title{CoTs as Probabilistic Programs: A Programmatic View of Thinking Step-by-Step in Language Models}

\hypersetup{hidelinks} 

\author{%
  Kyle Richardson$^{1,2}$\thanks{Equal contribution. Work done while KR was at AI2. Code available at \url{https://github.com/TuLLI-AI/Copper}.}
  \,\, Yu Feng$^{3*}$ \,\, Poorva Garg$^{4}$ \\
  \textbf{Junyan Cheng}$^{5}$ \,\, \textbf{Guy Van den Broeck}$^{4}$ \,\, \textbf{Dan Roth}$^{3,6}$ \\[2pt]
  $^{1}$University of Tübingen \quad
  $^{2}$Allen Institute for AI \quad
  $^{3}$University of Pennsylvania \\
  $^{4}$University of California, Los Angeles \quad
  $^{5}$Dartmouth College \quad
  $^{6}$Oracle AI \\[2pt]
}

\begin{document}

\maketitle

\newsavebox{\boxFactor}
\begin{lrbox}{\boxFactor}
\begin{lstlisting}[language=problang, escapeinside={`}{'},
    basicstyle=\fontfamily{cmtt}\scriptsize, numbers=left,
    numberstyle=\scriptsize\color{gray}, xleftmargin=0.4cm]
P =`$\sim$' Factor(`\texttt{<str>}', `$f_{m}$'(`\texttt{$p_{1}, ...,p_{m}$}'))
\end{lstlisting}
\end{lrbox}

\newsavebox{\boxSteps}
\begin{lrbox}{\boxSteps}
\begin{lstlisting}[language=problang, escapeinside={`}{'},
    basicstyle=\fontfamily{cmtt}\scriptsize, numbers=left,
    numberstyle=\scriptsize\color{gray}, xleftmargin=0.4cm]
P: bool =`$\sim$' Flip(`\texttt{<str>}', `\texttt{<p>}')
\end{lstlisting}
\end{lrbox}

\newsavebox{\boxDeps}
\begin{lrbox}{\boxDeps}
\begin{lstlisting}[language=problang, escapeinside={`}{'},
    basicstyle=\fontfamily{cmtt}\scriptsize, numbers=left,
    numberstyle=\scriptsize\color{gray}, xleftmargin=0.4cm]
if `\texttt{<bool condition>}':
    `\texttt{<new fact or answer branch>}'
\end{lstlisting}
\end{lrbox}

\newsavebox{\boxErrors}
\begin{lrbox}{\boxErrors}
\begin{lstlisting}[language=problang, escapeinside={`}{'},
    basicstyle=\fontfamily{cmtt}\scriptsize, numbers=left,
    numberstyle=\scriptsize\color{gray}, xleftmargin=0.4cm]
if `\texttt{<bool condition>}':
    `\texttt{<new fact or answer branch>}'
else:
    raise ValueError(`\texttt{<error>}')
\end{lstlisting}
\end{lrbox}

\newsavebox{\boxReturn}
\begin{lrbox}{\boxReturn}
\begin{lstlisting}[language=problang, escapeinside={`}{'},
    basicstyle=\fontfamily{cmtt}\scriptsize, numbers=left,
    numberstyle=\scriptsize\color{gray}, xleftmargin=0.4cm]
return `\texttt{<answer output>}'
\end{lstlisting}
\end{lrbox}

\newsavebox{\boxAssert}
\begin{lrbox}{\boxAssert}
\begin{lstlisting}[language=problang, escapeinside={`}{'},
    basicstyle=\fontfamily{cmtt}\scriptsize, numbers=left,
    numberstyle=\scriptsize\color{gray}, xleftmargin=0.4cm]
assert `\texttt{<bool condition>}'
\end{lstlisting}
\end{lrbox}

\newsavebox{\boxObserve}
\begin{lrbox}{\boxObserve}
\begin{lstlisting}[language=problang, escapeinside={`}{'},
    basicstyle=\fontfamily{cmtt}\scriptsize, numbers=left,
    numberstyle=\scriptsize\color{gray}, xleftmargin=0.4cm]
observe(`\texttt{<bool condition>}')
\end{lstlisting}
\end{lrbox}

\newsavebox{\boxYield}
\begin{lrbox}{\boxYield}
\begin{lstlisting}[language=problang, escapeinside={`}{'},
    basicstyle=\fontfamily{cmtt}\scriptsize, numbers=left,
    numberstyle=\scriptsize\color{gray}, xleftmargin=0.4cm]
yield P
\end{lstlisting}
\end{lrbox}

\newsavebox{\boxCategorical}
\begin{lrbox}{\boxCategorical}
\begin{lstlisting}[language=problang, escapeinside={`}{'},
    basicstyle=\fontfamily{cmtt}\scriptsize, numbers=left,
    numberstyle=\scriptsize\color{gray}, xleftmargin=0.4cm]
A`$_{1}$',..,A`$_{n}$' =`$\sim$' Categorical(`\texttt{<p1, ..>}')
\end{lstlisting}
\end{lrbox}



\begin{abstract}
  Chain-of-thought (CoT) prompting
  has fundamentally changed how language models are used, evaluated, and developed. CoT now touches many areas of contemporary research beyond prompting, from advanced test-time inference and model tuning to interpretability, yet much of this work treats CoT traces in task-specific ways, without a shared formal account of what they are or how they compose and support inference. We argue that probabilistic programs — ordinary programs extended with stochastic choices and probabilistic conditioning — provide a natural framework for modeling CoT reasoning. To demonstrate this, we derive \lang{}, a small discrete probabilistic programming language for CoT in which reasoning steps are stochastic choices, branches encode dependencies, trace likelihoods score executions, and answers are return values. Even with a minimal reachability-based semantics, \lang{} enables a first-principles analysis of trace likelihood, exposing why likelihood alone can be a misleading model of reasoning. Motivated by this limitation, we add differentiable operators for composing scores and feedback over CoT traces. The resulting framework links several uses of CoT — scoring, evidence aggregation, feedback propagation, model tuning, and step-level sensitivity analysis — within a single probabilistic program. Through case studies, we show how this approach yields novel test-time inference strategies and new analysis techniques, offering a promising direction for programming-language-based approaches to language-model reasoning. 
\end{abstract}

\section{Introduction}

Since the seminal work of \citet{wei2022chain}, chain-of-thought (CoT) prompting has become central to how language models are used, evaluated, and improved. CoT traces now appear in \textbf{prompting}, in the \textbf{training} of large reasoning models \citep{guo2025deepseek,yeo2025demystifying,chen2025towards}, in advanced \textbf{test-time inference} for deep research agents \citep{huang2025deep}, and as a scaffold for \textbf{interpretability} analysis \citep{turpin2023language,lanham2023measuring,stechly2024chain}. However, these uses often treat traces in task-specific ways, without a shared account of what traces denote, how their steps compose, or what inferences they support. This makes it difficult to carry insights from one area (e.g., interpretability analysis) into another (e.g., the training of reasoning models) and naturally raises the question: \emph{How can we better unify these different areas of research?}

\begin{figure*}[t]
\centering
\newcommand{\cl}[2]{\node[codeln] (l#1) at (8.35,{-0.7-#1*0.48})
  {\makebox[1.3em][r]{\lnum{#1}}\hspace{0.9em}#2};}
\newcommand{\lnum}[1]{{\footnotesize\color{black!60}#1}}
\newcommand{\ind}{\phantom{\texttt{xxxx}}}
\newcommand{\synlab}[1]{{\normalfont\normalsize\itshape\color{black!70}(#1)}}
\newcommand{\qnote}[1]{{\footnotesize\color{black!75}#1}}
\newcommand{\qval}[1]{\ {\color{black!80}$=\,\mathbf{#1}$}}
\resizebox{\textwidth}{!}{%
\begin{tikzpicture}[
    font=\normalsize,
    panel/.style={font=\bfseries\large, anchor=north west, inner sep=0pt},
    stepbox/.style={rounded corners=3pt, line width=1.2pt, inner sep=5pt,
                    text width=6.9cm, align=left, font=\normalsize,
                    execute at begin node={\hyphenpenalty=10000}},
    chip/.style={rounded corners=1.5pt, inner sep=2pt, font=\scriptsize\bfseries, text=white},
    codeln/.style={anchor=north west, inner sep=0pt, minimum height=0.48cm,
                   text height=1.65ex, text depth=0.5ex, font=\small\ttfamily},
    flip/.style={anchor=west, rounded corners=2pt, line width=0.9pt,
                 inner xsep=3pt, inner ysep=1pt, font=\small\ttfamily},
    link/.style={-{Stealth[length=5pt]}, line width=1.1pt, rounded corners=4pt},
    port/.style={circle, inner sep=0pt, minimum size=5pt},
    qlink/.style={-{Stealth[length=4.5pt]}, draw=black!50, line width=1.0pt, rounded corners=3pt},
    qhead/.style={anchor=west, inner sep=0pt, font=\footnotesize\bfseries, text=black!75},
    qtag/.style={anchor=west, fill=black!10, rounded corners=1.5pt, inner sep=1.5pt,
                 font=\footnotesize\ttfamily, text=black!85},
    qrow/.style={anchor=west, inner sep=1pt, font=\small},
    rv/.style={circle, line width=0.7pt, inner sep=0pt, minimum size=0.44cm,
               font=\scriptsize\ttfamily},
    rleaf/.style={rounded corners=1.5pt, line width=0.7pt, inner xsep=2pt, inner ysep=1pt,
                  font=\scriptsize\ttfamily},
    redge/.style={-{Stealth[length=3pt]}, line width=0.8pt},
    rlab/.style={font=\scriptsize\bfseries, inner sep=1pt, text=black!70},
]
\node[panel] (Alabel) at (0,0) {(A) Chain-of-thought \synlab{concrete syntax}};
\node[below=0.2cm of Alabel.south west, anchor=north west,
      draw=black!65, line width=1.2pt, rounded corners=3pt, fill=white,
      inner sep=6pt, text width=6.8cm, align=left, font=\normalsize,
      execute at begin node={\hyphenpenalty=10000}] (prompt)
  {\textbf{Prompt:} Could the members of The Police perform lawful arrests?
   Think step-by-step.};
\node[below=0.22cm of prompt.south west, anchor=north west, font=\normalsize\bfseries]
  (cotheader) {LLM reasoning trace};
\node[below=0.12cm of cotheader.south west, anchor=north west,
      draw=blue!60, fill=blue!4, stepbox] (s1) {%
  The members of The Police were musicians.\\[2pt]
  {\small\color{black!75} deps: none \;$\cdot$\; likelihood \textbf{0.86}
   \;$\cdot$\; verbal conf.\ \textbf{0.7}}};
\node[below=0.14cm of s1.south west, anchor=north west,
      draw=red!60, fill=red!4, stepbox] (s2) {%
  Only law enforcement officers perform lawful arrests of other people.\\[2pt]
  {\small\color{black!75} deps: none \;$\cdot$\; likelihood \textbf{0.96}
   \;$\cdot$\; verbal conf.\ \textbf{0.9}}};
\node[below=0.14cm of s2.south west, anchor=north west,
      draw=teal!60, fill=teal!4, stepbox] (s3) {%
  Based on this, the answer is no. \textbf{(answer: no)}\\[2pt]
  {\small\color{black!75} deps: s1, s2 \;$\cdot$\; likelihood \textbf{0.53}
   \;$\cdot$\; verbal conf.\ \textbf{0.8}}};
\foreach \s/\c in {s1/blue, s2/red, s3/teal}
  \node[chip, fill=\c!65, anchor=east] at ([xshift=-3pt]\s.west) {\s};

\node[panel] (Blabel) at (8.15,0) {(B) Probabilistic program \synlab{abstract syntax}};
\begin{scope}[local bounding box=codebb]
\cl{1}{\spk{@CotProgParser}()}
\cl{2}{\kw{def} pp():}
\cl{3}{\ind}
\cl{4}{\ind}
\cl{5}{\ind\cmt{\# observe(P2)\ \ \# optional evidence}}
\cl{6}{\ind\kw{if} P1 \kw{and} P2:}
\cl{7}{\ind\ind}
\cl{8}{\ind\ind\spk{yield} P3\ \ \cmt{\# returns "no" if P3, else raises. syntactic sugar}}
\cl{9}{\ind\kw{else}:}
\cl{10}{\ind\ind\kw{raise} \spk{ValueError}(\str{"Cannot establish steps"})}
\cl{11}{}
\cl{12}{pp.inference(query=\{\str{"no"}\}, compute\_grad=True)}
\cl{13}{\cmt{\# grads: P1 0.509, P2 0.455, P3 0.825}}
\cl{14}{pp.inference(query=\{\str{"ValueError"}\})}
\cl{15}{pp.inference(query=\{\str{"no"}\}, use\_conf=True)}
\node[flip, fill=blue!8, draw=blue!55] (P1) at ([xshift=-3pt]l3.east)
  {P1: bool =$\sim$ \spk{Flip}(\str{"step1"}, 0.86, [0.7])};
\node[flip, fill=red!8, draw=red!55] (P2) at ([xshift=-3pt]l4.east)
  {P2: bool =$\sim$ \spk{Flip}(\str{"step2"}, 0.96, [0.9])};
\node[flip, fill=teal!8, draw=teal!55] (P3) at ([xshift=-3pt]l7.east)
  {P3: bool =$\sim$ \spk{Flip}(\str{"no"}, 0.53, [0.8])};
\end{scope}
\begin{scope}[on background layer]
  \draw[draw=black!50, line width=1.2pt, fill=black!2, rounded corners=4pt]
    ([shift={(-0.2,0.18)}]codebb.north west) rectangle ([shift={(0.25,-0.18)}]codebb.south east);
\end{scope}
\coordinate (Bright) at ([xshift=0.25cm]codebb.east);

\node[anchor=south west, draw=black!45, fill=black!2, rounded corners=3pt,
      line width=1.1pt, inner sep=4pt, text width=7.0cm, align=center, font=\small]
  (parse) at ([yshift=-0.18cm]s3.west |- codebb.south) {%
  {\setlength{\fboxsep}{1.5pt}%
   \colorbox{black!10}{\textbf{concrete syntax}}\
   $\xrightarrow{\ \text{directly read off}\ }$\
   \colorbox{blue!10}{\textbf{abstract syntax}}}\\[2pt]
  {\small\color{black!80}%
   step $\mapsto$ \texttt{Flip} \ $\cdot$\ dependency $\mapsto$ \texttt{if}\\
   answer $\mapsto$ \texttt{return} \ $\cdot$\ failure $\mapsto$ \texttt{raise}}};
\coordinate (sepA) at ($(s3.south)!0.5!(parse.north)$);
\draw[black!35, line width=0.8pt, dash pattern=on 3pt off 2pt]
  ([xshift=-0.55cm]s3.west |- sepA) -- (s3.east |- sepA);

\coordinate (Cx) at ([xshift=0.8cm]Bright);
\coordinate (Ctag) at ([xshift=0.25cm]Cx);
\coordinate (Crow) at ([xshift=1.0cm]Cx);
\node[panel] (Clabel) at (Cx |- 0,0) {(C) Probabilistic queries};
\node[qhead] (hpar) at ([yshift=0.1cm]Ctag |- l1) {PARAMETERS};
\node[qrow] (th1) at ([yshift=0.14cm]Crow |- l2) {%
  $\theta\phantom{'} = (\textcolor{blue!70!black}{\mathbf{0.86}},\,
             \textcolor{red!70!black}{\mathbf{0.96}},\,
             \textcolor{teal!70!black}{\mathbf{0.53}})$\ \ \qnote{likelihood}};
\node[qrow] (th2) at ([yshift=0.2cm]Crow |- l3) {%
  $\theta' = (\textcolor{blue!70!black}{\mathbf{0.70}},\,
              \textcolor{red!70!black}{\mathbf{0.90}},\,
              \textcolor{teal!70!black}{\mathbf{0.80}})$\ \ \qnote{confidence}};
\node[qhead] at ([yshift=-0.04cm]Ctag |- l4) {EVIDENCE};
\node[qtag] at (Ctag |- l5) {L5};
\node[qrow] (qE) at (Crow |- l5) {$\mathbf{E} = \{\text{P2}\}$};
\node[qhead] at ($(Ctag |- l6)!0.6!(Ctag |- l7)$) {REACHABILITY SEMANTICS};
\coordinate (ry) at ($(l8.west)!0.2!(l9.west)$);
\coordinate (ey) at ($(l9.west)!0.6!(l10.west)$);
\node[rv, fill=blue!10,  draw=blue!55]  (r1) at ([xshift=0.35cm]Ctag |- ry) {P1};
\node[rv, fill=red!10,   draw=red!55]   (r2) at ([xshift=0.85cm]r1) {P2};
\node[rv, fill=teal!10,  draw=teal!55]  (r3) at ([xshift=0.85cm]r2) {P3};
\node[rleaf, fill=deepgreen!10, draw=deepgreen!60, anchor=west]
     (rret) at ([xshift=0.4cm]r3.east) {\kw{return} \str{"no"}};
\node[rleaf, fill=orange!10, draw=orange!70!red, minimum width=2.2cm] (rerr) at (r2 |- ey)
     {\kw{raise} \spk{ValueError}};
\foreach \a/\b in {r1/r2, r2/r3, r3/rret}
  \draw[redge, deepgreen!70!black] (\a) -- node[above, rlab, text=deepgreen!70!black]{T} (\b);
\foreach \a in {r1, r2, r3}
  \draw[redge, black!55] (\a.south) -- node[right, rlab]{F} (\a |- rerr.north);
\node[qhead] at (Ctag |- l11) {QUERIES};
\foreach \k in {12,13,14,15}
  \node[qtag] (t\k) at (Ctag |- l\k) {L\k};
\node[qrow] (q12) at (Crow |- t12)
  {$\mathbb{P}_{\text{pp}}(\spk{return}\ \text{\str{"no"}};\, \theta)$ \qval{0.438}};
\node[qrow] (q13) at (Crow |- t13)
  {$\nabla_{\theta}\, \mathbb{P}_{\text{pp}}(\spk{return}\ \text{\str{"no"}};\, \theta)$};
\node[qrow] (q14) at (Crow |- t14)
  {$\mathbb{P}_{\text{pp}}(\text{\kw{raise}}\ \spk{ValueError};\, \theta)$ \qval{0.562}};
\node[qrow, fill=deepgreen!10, rounded corners=2pt] (q15) at (Crow |- t15)
  {$\mathbb{P}_{\text{pp}}(\spk{return}\ \text{\str{"no"}};\, \theta')$ \qval{0.504}};
\begin{scope}[local bounding box=Cbb]
  \path (th1.east) (th2.east) (q12.east) (q13.east) (q14.east) (q15.east);
\end{scope}
\begin{scope}[on background layer]
  \draw[draw=black!50, line width=1.2pt, fill=black!2, rounded corners=4pt]
    ([yshift=0.18cm]Cx |- codebb.north) rectangle
    ([shift={(0.25,-0.18)}]Cbb.east |- codebb.south);
\end{scope}
\coordinate (Cright) at ([xshift=0.1cm]Cbb.east);
\coordinate (hEv) at ([yshift=0.27cm]Ctag |- l4);
\coordinate (hRe) at ([yshift=0.3cm]$(Ctag |- l6)!0.6!(Ctag |- l7)$);
\coordinate (hQu) at ([yshift=0.27cm]Ctag |- l11);
\foreach \y in {hEv, hRe, hQu}
  \draw[black!20, line width=0.7pt] ([xshift=-0.1cm]\y) -- (Cright |- \y);
\draw[qlink] ([xshift=3pt]l5.east) -- (Cx |- l5);
\foreach \k in {12,13,14,15}
  \draw[qlink] ([xshift=3pt]l\k.east) -- (Cx |- l\k);

\coordinate (Bleft) at ([xshift=-0.2cm]codebb.west);
\foreach \s/\c in {s1/blue!65, s2/red!65, s3/teal!65}
  \node[port, fill=\c] at (\s.east) {};
\draw[link, blue!65]  (s1.east) -- ++(0.25,0) |- (Bleft |- P1);
\draw[link, red!65]   (s2.east) -- ++(0.45,0) |- (Bleft |- P2);
\draw[link, teal!65]  (s3.east) -- ++(0.65,0) |- (Bleft |- P3);
\end{tikzpicture}%
}
\caption{\label{fig:cot-overview}
\textbf{\lang{} models CoT traces as probabilistic programs.}
(\textbf{A}) An example query adapted from \citet{geva2021did} and raw reasoning trace, interpreted directly as a program in \lang{} (\textbf{B}).
Given step-weight parameters $\theta$ (e.g., parametrized by LLM \textbf{step likelihoods} or \textbf{verbal confidences}), reachability semantics yields exact answer/failure probabilities (\textbf{lines 12, 14}), supporting conditioning (\textbf{line 5}), alternative weights $\theta'$ (\textbf{line 15}), and sensitivity analysis via step gradients (\textbf{line 13}).}
\end{figure*}
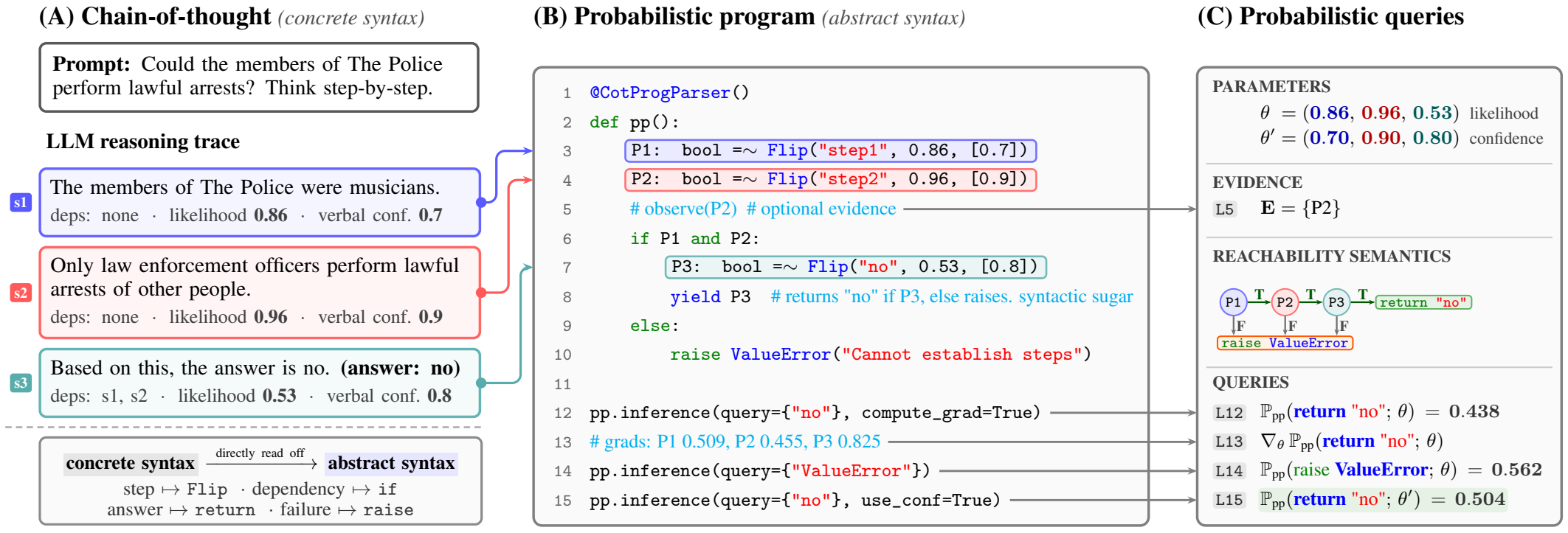

We argue that CoT traces can be naturally modeled as simple probabilistic programs (PPs): ordinary programs extended with stochastic choices and probabilistic conditioning \citep{gordon2014probabilistic, katoen2015understanding, de2015probabilistic}. For example, to represent the reasoning trace for the prompt in Figure~\ref{fig:cot-overview}\textbf{(A)}, we can use the PP in \textbf{(B)}. Here reasoning steps become stochastic assignments (via  \lstinline[language=problang,mathescape,basicstyle=\fontfamily{cmtt}\normalsize]{Flip(.)}, a standard PP operator for defining random variables), dependencies among steps are encoded as control flow, evidence is incorporated using \lstinline[language=problang,mathescape,basicstyle=\fontfamily{cmtt}\normalsize]{observe(.)} (another standard operator for variable conditioning) and answers are program outcomes. Questions about a trace then become structured probabilistic queries and inferences over the corresponding program: answer probabilities used in learning or inference are computed as differentiable marginals, while conditional probabilities and sensitivities reveal how individual reasoning steps affect answer probabilities.

\begin{wrapfigure}{r}{0.4\textwidth}
\centering
\resizebox{\linewidth}{!}{%
\begin{tikzpicture}[
  font=\normalsize,
  use/.style={
    draw=black!60, fill=black!3, rounded corners=3pt, line width=1.2pt,
    font=\normalsize\bfseries, align=center, inner sep=4pt,
    minimum width=2.3cm, minimum height=0.95cm
  },
  program/.style={
    draw=blue!65!black, fill=blue!7, rounded corners=3pt,
    align=center, inner sep=5pt, line width=1.3pt
  },
  mini/.style={
    draw=blue!55, fill=blue!3, rounded corners=2pt, line width=1.0pt,
    align=left, inner sep=3pt, font=\small\ttfamily
  },
  spoke/.style={
    -{Stealth[length=2.2mm]}, draw=black!55, line width=1.1pt
  },
  tag/.style={
    fill=white, inner sep=1pt, midway, font=\normalsize,
    text=black!85, align=center
  }
]
\node[program] (pp) at (0,0) {%
  \textbf{Probabilistic}\\[-1pt]\textbf{program} $\mathbb{P}_{\mathrm{pp}}$};

\node[mini, anchor=north west] (m1) at (-3.15,4.25)
  {\kw{if} all(P):\\\ \ \kw{return} a\\\phantom{x}};
\node[mini, anchor=north west] (m2) at ([xshift=8pt]m1.north east)
  {\kw{if} g(P):\\\ \ \kw{return} a$_1$\\\kw{else}: \ldots};
\node[mini, anchor=north west] (m3) at ([xshift=8pt]m2.north east)   
  {a =$\sim$ \spk{Cat}($\pi$)\\\spk{observe}(E$_{\text{a}}$)\\\kw{return} a};
\node[font=\normalsize, text=black!75, anchor=west] at ([xshift=2pt]m3.east) {$\cdots$};
\draw[draw=black!55, fill=black!6, rounded corners=2pt, line width=0.9pt]
  (m1.north west |- 0,4.57) rectangle (m3.north east |- 0,5.03);
\node[font=\small] at ($(m1.north west |- 0,4.8)!0.5!(m3.north east |- 0,4.8)$)
  {\textbf{CoT steps}\quad
   \texttt{P$_i$ =$\sim$ \spk{Flip}($s_i$, $\theta_i$)}};
\foreach \m in {m1,m2,m3}
  \draw[-{Stealth[length=1.6mm]}, black!60, line width=0.8pt]
    (\m.north |- 0,4.57) -- (\m.north);
\node[font=\small\itshape, text=blue!65!black, anchor=north]
  (structlab) at ([yshift=-3pt]m2.south -| 0,0)
  {program structures over CoT steps; extensible};
\draw[blue!45, dashed, rounded corners=3pt, line width=0.7pt]
  ([shift={(-0.12,-0.55)}]m1.south west) rectangle ([shift={(0.38,0.9)}]m3.north east);
\draw[spoke, draw=blue!60] ([yshift=-0.55cm]m2.south -| 0,0) --
  node[tag, right=1pt, fill=none] {defines} (pp.north);

\node[use] (prompt)   at (-2.85, 1.8)   {Prompting};
\node[use] (learn)    at ( 2.85, 1.8)   {Training};
\node[use] (infer)    at (-2.85,-1.75)  {Test-time\\inference};
\node[use] (analysis) at ( 2.85,-1.75)  {Interpretability};
\node[use, draw=green!45!black, fill=green!5]
           (robust)   at ( 0,  -2.7)   {Robustness};

\draw[spoke] ([yshift=3pt]pp.west) -- node[tag] {$\mathbb{P}_{\mathrm{pp}}(a)$}
  (prompt.south);
\draw[spoke] ([yshift=3pt]pp.east) -- node[tag] {$\nabla_\theta \mathcal{L}_{\mathrm{pp}}$}
  (learn.south);
\draw[spoke] ([yshift=-3pt]pp.west) -- node[tag] {$\mathbb{P}_{\mathrm{pp}}(a \mid E)$}
  (infer.north);
\draw[spoke] ([yshift=-3pt]pp.east) -- node[tag, pos=0.45, anchor=south west,
    fill=none, align=left, xshift=2pt]
  {$\partial_{\theta_i}\mathbb{P}_{\mathrm{pp}}(a)$,\\[1pt] $\mathbb{P}_{\mathrm{pp}}(a \mid \mathrm{obs})$}
  (analysis.north);
\draw[spoke, draw=green!50!black] (pp.south) --
  node[tag, left=2pt, fill=none] {$\mathbb{P}_{\mathrm{pp}}(a;\theta')$} (robust.north);

\end{tikzpicture}%
}
\caption{\textbf{Modeling and querying CoT.}
At the \emph{program level}, CoT steps compose into different reasoning structures (\updatearxiv{top}) .
At the \emph{program inference level}, existing uses of CoT become queries over these programs, while the same formulation enables new forms of inference, such as robustness testing (bottom).}
\label{fig:cot-semantics}
\vspace{-8pt}
\end{wrapfigure}
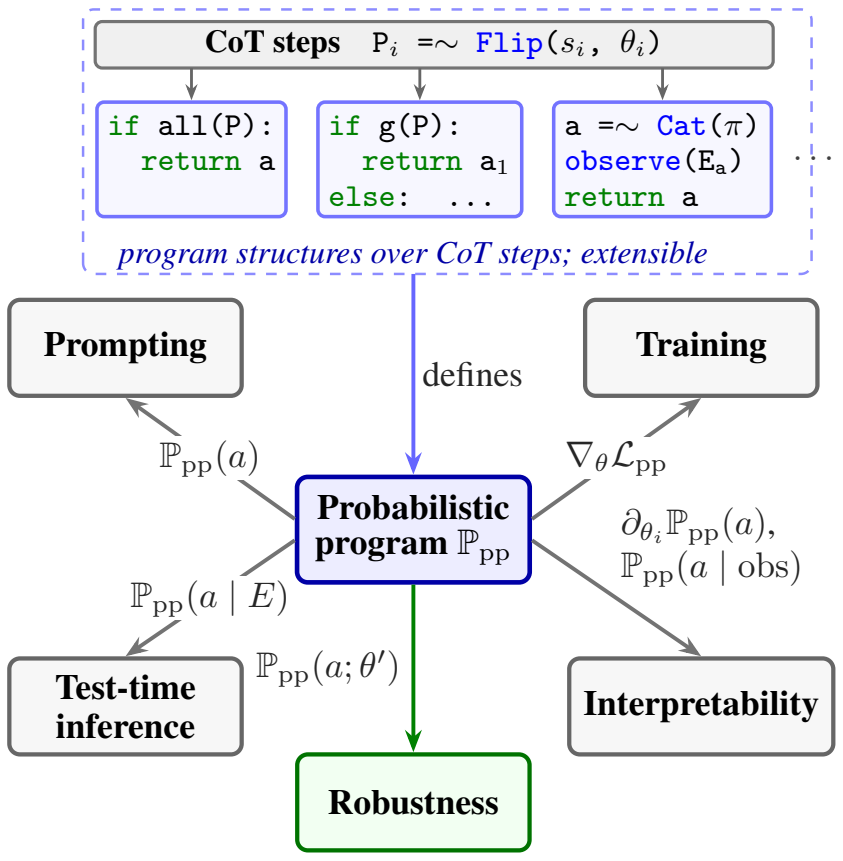

The main goal of this paper is to provide a technical outline of  how such simple PPs -- built from independent Bernoulli choices composed through control flow -- can serve as useful proxy models of LLM computations that help unify different uses of CoT and provide new formal insights. As part of this, we study CoT through a language-design lens, asking: \emph{What would a (probabilistic) programming language for CoT need to represent traces, reason over them and derive new inference and analysis strategies?}

Accordingly, we derive \lang{}, a small discrete probabilistic programming language in the style of \citet{dries2015problog2, holtzen2020scaling}. As illustrated in Figure~\ref{fig:cot-semantics}, \lang{} treats CoT steps as primitives and supports two levels of design: the \emph{program level}, which specifies how steps compose via different program structures, and the \emph{program inference level}, which specifies the queries computed over the resulting programs. At the former level, we show formally how standard trace likelihood and other common CoT computations can be expressed as simple conjunctive PPs with branching. This not only provides an exact semantic characterization of CoT computation, but also exposes important limitations of likelihood-based reasoning -- which rules out certain intuitive prompting strategies  --  and facilitates deriving new likelihood bounds through principled program transformations. 


Building on \lang{} and these formal insights, we present empirical case studies that explore both levels of design using commercial and open-weight models tested on a suite of binary and multiple-choice reasoning tasks \citep{clark-etal-2019-boolq, geva-etal-2021-aristotle, suzgun2022challengingbigbenchtaskschainofthought}. At the \emph{program level}, we derive \emph{Bayesian multi-answer CoT}, a new prompting strategy that generates multiple candidate answers in a single model call and scores them through branching and Bayesian-style step aggregation similar to \citet{feng2024bird}. This offers an alternative to costly search-based inference \citep{yao2023tree, besta2024graph} while exposing multiple reasoning paths for analysis. At the \emph{inference level}, we develop robustness tests inspired by formal verification \citep{kwiatkowska2007stochastic}, asking how much program weights can change before the predicted answer changes. We explore different perturbations: replacing weights with scores from other models or verbal confidences \citep{kadavath2022languagemodelsmostlyknow, xiong2023can}, and using gradients to locally estimate the smallest prediction-changing perturbation. We find that our new prompting strategy generally yields larger estimated robustness margins than standard likelihood-based inference, with higher-margin predictions more often correct -- illustrating how program design and analysis work together to derive new reasoning strategies and uncover their behavioral properties.

Taken all together, our paper makes the following \textbf{contributions}: We introduce probabilistic programs as a framework for CoT, deriving a small discrete language with a semantics for representing traces, and querying their behavior. We use this framework to analyze trace likelihood and derive new inference and robustness-testing strategies. 
As a \emph{Concept \& Feasibility} contribution, this work advances a broader research agenda for programming-language-based approaches to LLM reasoning, connecting different areas of CoT research.

\section{Related Work} 

Our work takes inspiration from the literature on CoT and its variants that couple CoT with advanced search techniques \citep{yao2023tree,mo2024tree, besta2024graph, bi2024forest, yang2024buffer}, external tools \citep{ye2023satlm, gao2023pal, wu2025chain} and other forms of test-time scaling \citep{khot2022decomposed, wang2022self, feng2024bird, cheng2026analytica}. In contrast, our work focuses on a general formalism for CoT rather than a specific inference strategy, similar in spirit to \citet{dohan2022language}. Our technical framework draws on probabilistic programming \citep{pfeffer2010practical, gordon2014probabilistic, katoen2015understanding, van2018introduction}, building most directly on discrete probabilistic programming \citep{holtzen2020scaling, saad2021sppl} where programs define distributions over finite executions via random choices, branching, conditioning, and return values. Our approach is also semantically closely related to probabilistic logic programming \citep{de2007problog, manhaeve2018deepproblog}. Exact inference in this setting is performed by reducing probabilistic queries to weighted model counting over compiled logical representations \citep{chavira2008probabilistic,darwiche2002knowledge, fierens2015inference}. As such, our focus on exact inference differs from other approaches that mix probabilistic programming with approximate inference and LLMs such as \citet{wong2023word, lew2023sequential} (for related, see \citet{garg2026probabilistic}). See more comparisons in Appendix~\ref{appendix:related_work}.

\section{A simple language for CoT}
CoT prompting elicits intermediate natural-language reasoning steps before a final answer. For an input query or prompt $Q$, we write a \textbf{CoT trace} as $\mathbf{T} = (T_1,\ldots,T_m)$, where each $T_i$ is an intermediate thought sampled from a language model, $T_i \sim \mathbb{P}_{\mathcal{M}}(\cdot \mid \mathbf{T}_{<i}, Q)$, and the final answer $A$ is sampled from $A \sim \mathbb{P}_{\mathcal{M}}(\cdot \mid \mathbf{T}, Q)$. A common probabilistic view of CoT is the \textbf{latent-trace model} \citep{dohan2022language, xiang2025towards}, where answer probabilities marginalize over possible reasoning traces:
$\mathbb{P}_{\text{CoT}}(A \mid Q) = \sum_{\mathbf{T}} \mathbb{P}_{\mathcal{M}}(A,\mathbf{T} \mid Q).$ {Our goal is to make the structure of a given trace $\mathbf{T}$ explicit: how its steps $T_{j}$ compose, how uncertainty is assigned to them, and how they support an answer. Accordingly, we define \lang{}, a simple Python-like probabilistic programming language for traces $\mathbf{T}$. We distinguish generating a trace from interpreting it as a program: thoughts $T_{j}$ become Boolean random variables, while program structure specifies how these thoughts determine reasoning outcomes. We next introduce our language, then express trace likelihood $\mathbb{P}_{\mathcal{M}}(A,\mathbf{T} \mid Q)$ and novel variants as simple programs (\S~\ref{sec:copper_formal}) and analyze limitations of likelihood-based reasoning (\S~\ref{sec:limitations_likelihood}).}

\begin{figure*}[t]
    \begin{subfigure}[t]{.64\linewidth}
\caption{\textbf{Core syntax of \lang{} and grounding in CoT}} \label{tab:constructs}
\resizebox{0.9\linewidth}{!}{%
{\scriptsize%
\begin{tabular}{@{}>{\raggedright\arraybackslash}p{3.5cm} @{\hspace{0.5cm}}p{4cm} >{\centering\arraybackslash}p{1.5cm} @{}}
\\ 
\toprule
\textbf{CoT Concept} & \textbf{Syntax} & \textbf{Program Vars} \\
\midrule
\textbf{Steps are probabilistic Booleans}   & \usebox{\boxSteps} & $\,\,\,\mathcal{V}_{\text{dec}}$ \\ 
\hline 
\textbf{Step dependencies are controls} & \usebox{\boxDeps} & 
\begin{tabular}{c}
$\mathsf{guards}(v)$ \\[.4cm]
\end{tabular}
\\ \hline 
\textbf{Reasoning Errors are Exceptions}    & \usebox{\boxErrors} & 
\begin{tabular}{c}
\\[.6cm]
$\mathcal{V}_{\neg \text{dec}}$
\end{tabular}
\\ \hline 
\textbf{Answers are returns}                & \usebox{\boxReturn} & $\,\,\,\,\mathcal{V}_{\neg \text{dec}}$\\ \hline 
\update{\textbf{Conditions are observes}}    & \usebox{\boxObserve} & $\,\,\,\,\text{evidence}$ \\ \hline
\textbf{Chains/answers can be unique}    & \usebox{\boxCategorical} & $\,\,\,\,\mathcal{V}_{\text{dec}}$ \\ \hline 
\update{\textbf{Scores can be aggregated}}    & \usebox{\boxFactor} & $\,\,\,\,\mathcal{V}_{\text{dec}}$ \\
\bottomrule
\end{tabular}%
}}
    \end{subfigure}%
    \hfill
    \begin{subfigure}[t]{0.33\textwidth}
    \caption{\textbf{Reachability semantics}}\label{fig:exec-tree}
\centering
\begin{tikzpicture}[
    scale=0.63, 
    transform shape,
    flipnode/.style={
        rounded corners=2pt, inner sep=3pt, 
        font=\scriptsize\ttfamily, minimum width=2.4cm,
    },
    branchlabel/.style={font=\scriptsize\bfseries, midway},
    leafnode/.style={
        rounded corners=3pt, inner sep=4pt,
        font=\scriptsize\ttfamily, minimum width=1.6cm, 
        minimum height=0.6cm, align=center,
    },
    problabel/.style={font=\tiny, text=gray, midway},
    guardlabel/.style={font=\tiny, align=center},
]

\node[](root) {};
\node[flipnode, fill=blue!10, draw=blue!50, below=0.1cm of root] (P1) {
    P1: \kw{bool} =$\sim$ \spk{Flip}(\str{"s1"}, 0.86)
};

\node[flipnode, fill=red!10, draw=red!50,
      below=0.9cm of P1] (P2) {
    P2: \kw{bool} =$\sim$ \spk{Flip}(\str{"s2"}, 0.96)
};

\node[leafnode, fill=orange!10, draw=orange!70!red,
      right=0.5cm of P2] (err1) {
    \kw{raise} \spk{ValueError}
};

\node[flipnode, fill=teal!10, draw=teal!50,
      below=0.9cm of P2] (P3) {
    P3: \kw{bool} =$\sim$ \spk{Flip}(\str{"s3"}, 0.53)
};

\node[leafnode, fill=orange!10, draw=orange!70!red,
      right=0.5cm of P3] (err2) {
    \kw{raise} \spk{ValueError}
};

\node[leafnode, fill=green!8, draw=green!50!black,
      below=0.9cm of P3] (ret) {
    \kw{return} \str{"no"}
};

\node[leafnode, fill=orange!10, draw=orange!70!red,
      right=0.5cm of ret] (err3) {
    \kw{raise} \spk{ValueError}
};

\draw[-{Stealth[length=3pt]}, green!50!black, very thick] (P1) -- (P2)
    node[branchlabel, left, text=green!50!black] {T}
    node[problabel, right=4pt] {0.86};

\draw[-{Stealth[length=3pt]}, green!50!black, very thick] (P2) -- (P3)
    node[branchlabel, left, text=green!50!black] {T}
    node[problabel, right=4pt] {0.96};

\draw[-{Stealth[length=3pt]}, green!50!black, very thick] (P3) -- (ret)
    node[branchlabel, left, text=green!50!black] {T}
    node[problabel, right=4pt] {0.53};

\draw[-{Stealth[length=3pt]}, thick, black!40] (P1) -- (err1)
    node[branchlabel, above, text=orange!70!red] {F}
    node[problabel, below] {0.14};

\draw[-{Stealth[length=3pt]}, thick, black!40] (P2) -- (err2)
    node[branchlabel, above, text=orange!70!red] {F}
    node[problabel, below] {0.04};

\draw[-{Stealth[length=3pt]}, thick, black!40] (P3) -- (err3)
    node[branchlabel, above, text=orange!70!red] {F}
    node[problabel, below] {0.47};

\node[guardlabel, text=black, below=6pt of ret, align=center] {
    $v_{\lstinline[language=problang,mathescape,basicstyle=\fontfamily{cmtt},escapeinside={`}{'}]{return "no"}}$ \\
    $\, \biconditional \underbrace{\propvar1 \, \logicand \,  \propvar2 \, \logicand \,  \propvar3}_{\text{return guard}}$
};

\node[guardlabel, text=black, below=6pt of err3, align=center] {
    $v_{\textbf{\exception{ValueError}}}$ \\
    $\, \biconditional \underbrace{\neg\propvar1 \, \logicor \,  \neg\propvar2 \, \logicor \,  \neg\propvar3}_{\text{exception guard}}$
};

\end{tikzpicture}
    \end{subfigure}

    \par\vspace{2pt}   
\begin{subfigure}[b]{0.48\linewidth}
    \caption{\textbf{Boolean program encoding}}\label{fig:bool_encoding}
    \centering
    \begin{tcolorbox}[
        colback=gray!10, colframe=gray!40,
        boxrule=0.5pt, arc=3pt,
        left=4pt, right=4pt, top=0pt, bottom=2pt,
        width=0.97\linewidth, halign=center,
    ]
    {\scriptsize
    $\displaystyle
        \formula := \mathop{\textcolor{deepcarmine}{\textstyle\bigwedge}}\limits_{v \in \mathcal{V}_{\neg\mathrm{dec}}} \bigg(
        v \,  \biconditional \mathop{\textcolor{deepcarmine}{\textstyle\bigvee}}\limits_{g \in \mathsf{guards}(v)} g \bigg)
        \quad
        \evidence := \mathop{\textcolor{deepcarmine}{\textstyle\bigwedge}}\limits_{e \in \mathsf{evidence}} e
    $}
    \end{tcolorbox}
\end{subfigure}%
    \hfill
\begin{subfigure}[b]{0.48\linewidth}
    \caption{\textbf{Probabilistic query computation}}\label{fig:query_prob}
    \centering
    \begin{tcolorbox}[
        colback=gray!10, colframe=gray!40,
        boxrule=0.5pt, arc=3pt,
        left=4pt, right=4pt, top=3pt, bottom=2pt,
        width=0.97\linewidth, halign=center,
    ]
    {\scriptsize
    {$\displaystyle
        \mathbb{P}_{\formula}(q \mid \evidence; \theta) =
        \frac{\mathrm{WMC}(\formula \, \logicand \, \evidence \, \logicand \, q;\, \theta)}
             {\mathrm{WMC}(\formula \, \logicand \, \evidence;\, \theta)}
    $}}
    \end{tcolorbox}
\end{subfigure}
    \caption{\textbf{Syntax and semantics of \lang{}.} \textbf{(a)} Core language constructs.
\textbf{(b)} \textbf{Reachability semantics}: each path corresponds to a program execution, with path weights determined by local decision probabilities; guards specify the Boolean conditions under which evidence-conditioned program points are reached. 
\textbf{(c)} Boolean encoding of the program and evidence formulas.
\textbf{(d)} Exact conditional query probabilities computed by weighted model counting (WMC). 
    }
\end{figure*}

\textbf{Syntax and Program Level.} Figure~\ref{tab:constructs} summarizes the syntax of \lang{}, whose basic primitives are CoT steps. Each step or  thought $T_i$ in $\mathbf{T}$ is represented by a Boolean random variable $\mathsf{P}_i$, sampled using \lstinline[language=problang,mathescape,basicstyle=\fontfamily{cmtt}\normalsize]{Flip(.)} with probability \texttt{<p>} $= \theta_i$. Step dependencies are encoded through ordinary \emph{if-then} control flow over Boolean conditions involving step variables. Reasoning errors are represented as \lstinline[language=problang,mathescape,basicstyle=\fontfamily{cmtt}\normalsize]{ValueError} exceptions, background constraints through \lstinline[language=problang,mathescape,basicstyle=\fontfamily{cmtt}\normalsize]{observe(.)}, and answers as return values. \lstinline[language=problang,mathescape,basicstyle=\fontfamily{cmtt}\normalsize]{Categorical(.)}  represents mutually exclusive alternatives, while \lstinline[language=problang,mathescape,basicstyle=\fontfamily{cmtt}\normalsize]{Factor(.)} combines step scores into new Bernoulli variables (introduced below). A \lang{} program is any valid composition of these constructs, rather than a fixed template; its structure -- which can be modified to include additional constraints or properties -- reflects the reasoning steps and dependencies produced by the model, often following a structure dictated in the prompt $Q$.

{Importantly, \lang{} is agnostic to the source and interpretation of $\theta$: step weights may be derived from LLM logits or verbal confidences (as we show in Figure~\ref{fig:cot-overview} and consider below), or external models  (e.g., reward models), without necessarily representing probabilities of step truth.}

\textbf{Semantics and Inference Level.} A \lang{} program defines a distribution over executions $\sigma$, which assign values to stochastic decision variables, such as \texttt{P1}, \texttt{P2}, and \texttt{P3} in Figure~\ref{fig:cot-overview}. These assignments determine the branches taken and program events reached. Probabilistic queries therefore reduce to \textbf{reachability}: computing the probability of reaching a return value, exception, or intermediate point. We characterize reachability using \textbf{guards} \citep{dijkstra1975guarded}, Boolean formulas specifying when program events occur (Figure~\ref{fig:exec-tree}). Let $\mathcal{V}_{\mathrm{dec}}$ denote the Boolean decision variables and $\mathcal{V}_{\neg\mathrm{dec}}$ the deterministic program-event variables. An execution $\sigma:\mathcal{V}_{\mathrm{dec}}\to \{\mathsf{true},\mathsf{false}\}$ uniquely determines each event variable $v$: it is true exactly when at least one guard in $\mathsf{guards}(v)$ is satisfied.

Formally, we define the \textbf{program formula} $\formula$ and \textbf{evidence formula} $\evidence$ in Figure~\ref{fig:bool_encoding}. A query $q$ is any Boolean condition over program variables, such as $q=$\lstinline[language=problang,mathescape,basicstyle=\fontfamily{cmtt}\normalsize]{ return "no"} and $q=$\lstinline[language=problang,mathescape,basicstyle=\fontfamily{cmtt}\normalsize]{ ValueError}. Its probability, conditioned on optional evidence, is computed in Figure~\ref{fig:query_prob} by \textbf{weighted model counting} (WMC)  \citep{chavira2008probabilistic, fierens2015inference}: 
{$$
\mathrm{WMC}(\phi; \theta) :=
\sum_{\sigma \in \mathrm{Exec}(\phi)}
\prod_{\propvar \in \mathcal{V}_{\mathrm{dec}}}
w_\mathsf{P}(\sigma(\propvar))
$$}where $\mathrm{Exec}(\phi)$ contains the Boolean decision assignments whose guard-determined extensions satisfy $\phi$, and $w_{\mathsf{P}}(\mathsf{true})= \theta_{\mathsf{P}}, w_{\mathsf{P}}(\mathsf{false})=1- \theta_{\mathsf{P}}$ for \lstinline[language=problang,escapeinside=`',mathescape,basicstyle=\fontfamily{cmtt}\normalsize]{P =$\sim$ Flip($\cdot$, $\theta_{\mathsf{P}}$)} (similarly for categorical variables). Our implementation follows compilation-based approaches to PP \citep{holtzen2020scaling}, which translate programs into tractable circuits \citep{darwiche2011sdd, darwiche2021tractable} that permit exact WMC inference (See \Cref{app:compilation} for a formal description of \lang{}).

\subsection{What can we do with this simple language?} 
\label{sec:copper_formal}

\paragraph{Formal reasoning about CoT.}
Although \lang{} is minimal -- effectively an IMP-style language
\citep{winskel1993formal} with probabilistic primitives -- it 
recovers familiar CoT computations as ordinary program structures and queries.
Table~\ref{tab:program-sketches} gives two programs that represent
$k$ CoT traces $\mathbf{T}^{a_i}=(s_{i,1},\ldots,s_{i,n_i})$
via branching, each including its final answer $a_i$.
Each trace is represented by a sequence of flip assignments
\lstinline[language=problang,mathescape,basicstyle=\fontfamily{cmtt}\normalsize]{P$_{i,j}$ =$\sim$ Flip($s_{i,j}, \theta_{i,j}$)},
one per step. As a first choice of weights, we will assume a \textbf{LM likelihood
parameterization} where each $\theta_{i,j}=\mathbb{P}_{\mathcal{M}}
(s_{i,j}\mid s_{i,<j},Q)$. 
Under this parameterization, the independent-branch program
$\formula_a$ with $k=1$ recovers ordinary trace likelihood:

\begin{restatable}[\textcolor{blue}{\emph{CoT likelihood}}]{prop}{cotlikelihood}
\label{prop:cotlikelihood}
Under the LM likelihood parameterization, $\formula_a$ with $k=1$
satisfies
$$\mathbb{P}_{\formula_a}(\neg\exception{ValueError};\theta)
=\mathbb{P}_{\mathcal{M}}(\mathbf{T}^{a_1}\mid Q).$$
\end{restatable}

\lstdefinestyle{sketch}{
  language=problang, mathescape=true, columns=flexible,
  basicstyle=\fontfamily{cmtt}\selectfont\scriptsize,
  frame=none, numbers=left, numberstyle=\tiny\color{gray},
  numbersep=4pt, xleftmargin=1.1em, firstnumber=auto,
  aboveskip=0pt, belowskip=0pt, lineskip=0.5pt,
  commentstyle=\color{black!45},
}
\lstdefinestyle{sketchdiff}{style=sketch,
  backgroundcolor=\color{yellow!55}, framesep=0pt}
\newcommand{\vsub}[1]{\makebox[1.9em][l]{$_{#1}$}}
\newcommand{\vd}{\quad\raisebox{-0.3pt}[0pt][0pt]{\resizebox{!}{7pt}{$\vdots$}}}

\begin{wraptable}{r}{0.62\columnwidth}
\vspace{-\intextsep}
\centering
\caption{Program structures for modeling standard CoT computations \updatearxiv{with the likelihood special case (left, Prop.~\ref{prop:cotlikelihood}) and categorical branching (right, Prop.~\ref{prop:multitracelikelihood}ii) highlighted.} }
\label{tab:program-sketches}
\vspace{2pt}
\begin{minipage}[t]{0.44\linewidth}
\centering\small\textbf{Independent branching} $\formula_{a}$\par
\vspace{1pt}\hrule height 0.6pt\vspace{3pt}
\begin{lstlisting}[style=sketch]
# trace 1
P$\vsub{1,1}$ =$\sim$ Flip(s$_{1,1}$, $\theta_{1,1}$)...
P$\vsub{1,n_1}$ =$\sim$ Flip(s$_{1,n_1}$, $\theta_{1,n_1}$) ...
# trace k
P$\vsub{k,1}$ =$\sim$ Flip(s$_{k,1}$, $\theta_{k,1}$)...
P$\vsub{k,n_k}$ =$\sim$ Flip(s$_{k,n_k}$, $\theta_{k,n_k}$)
\end{lstlisting}
\vspace{2pt}
\begin{lstlisting}[style=sketchdiff, firstnumber=last]
if P$_{1,1}$ and $\ldots$ and P$_{1,n_1}$:
    return a$_1$
\end{lstlisting}
\begin{lstlisting}[style=sketch, firstnumber=last]...
elif P$_{k,1}$ and $\ldots$ and P$_{k,n_k}$:
    return a$_k$
else:
    raise ValueError
\end{lstlisting}
\end{minipage}\hfill
\begin{minipage}[t]{0.5\linewidth}
\centering\small\textbf{Categorical branching} $\formula_{c}$\par
\vspace{1pt}\hrule height 0.6pt\vspace{3pt}
\begin{lstlisting}[style=sketch]
# trace 1
P$\vsub{1,1}$ =$\sim$ Flip(s$_{1,1}$, $\theta_{1,1}$) ...
P$\vsub{1,n_1}$ =$\sim$ Flip(s$_{1,n_1}$, $\theta_{1,n_1}$) ...
# trace k
P$\vsub{k,1}$ =$\sim$ Flip(s$_{k,1}$, $\theta_{k,1}$) ...
P$\vsub{k,n_k}$ =$\sim$ Flip(s$_{k,n_k}$, $\theta_{k,n_k}$)
\end{lstlisting}
\vspace{2pt}
\begin{lstlisting}[style=sketchdiff, firstnumber=last]
A$_1$,$\,\ldots$, A$_k$, A$_\neg$ =$\sim$ Categorical(
    prod($\theta_{1,:}$),$\,\ldots$, prod($\theta_{k,:}$),
    1 - $\sum_i$prod($\theta_{i,:}$))
\end{lstlisting}
\begin{lstlisting}[style=sketch, firstnumber=last]
if A$_1$: return a$_{1}$ ...
elif A$_k$: return a$_{k}$
else: raise ValueError
\end{lstlisting}
\end{minipage}
\par\vspace{3pt}\hrule height 0.6pt
\vspace{-6pt}
\end{wraptable}

This gives likelihood an explicit conjunctive semantics whose
negative logarithm recovers the standard training loss, showing the close link between inference and learning \citep{xu2018semantic}. 
For $k>1$, branching determines how individual trace
probabilities combine: independent branches model alternative
routes to a successful return, while categorical branches
represent mutually exclusive trace outcomes and the LLM's total probability mass for the chains, recovering a finite
latent-trace approximation when all branches return the same answer.

\begin{restatable}[\textcolor{blue}{\emph{Multi-trace likelihood}}]
{prop}{multitracelikelihood}
\label{prop:multitracelikelihood}
Under the LM likelihood parameterization, for $k>1$ traces:
\textbf{(i, noisy-or)} independent branches give
$\mathbb{P}_{\formula_a}(\neg\exception{ValueError};\theta)
=1-\prod_{i=1}^{k}
(1-\mathbb{P}_{\mathcal M}(\mathbf{T}^{a_i}\mid Q))$;
\textbf{(ii, total mass)} for distinct, mutually exclusive complete traces,
$\mathbb{P}_{\formula_c}(\neg\exception{ValueError};\theta)
=\sum_{i=1}^{k}\mathbb{P}_{\mathcal M}(\mathbf{T}^{a_i}\mid Q)$;
\textbf{(iii, latent trace)} if additionally all $a_i=a$, this sum equals
$\mathbb{P}_{\formula_c}(\textnormal{return }a;\theta)$
and gives a finite approximation to the latent-trace
marginal $\mathbb{P}_{\mathrm{CoT}}(a\mid Q)$.
\end{restatable}

These correspondences are elementary, but their role is foundational: \emph{standard CoT likelihoods and latent-trace marginals arise directly from the same reachability semantics used for arbitrary program queries}. {The programming formulation makes assumptions about traces explicit and formally analyzable, while the schemata in Table~\ref{tab:program-sketches} provide declarative templates for constructing richer reasoning strategies.} Self-consistency \citep{wang2022self}, for example,
approximates the latent-trace marginal by sampling traces and
aggregating them by answer. Best-of-N, verifier-guided, and
process-reward methods
\citep{cobbe2021training, lightman2023lets, setlur2024rewarding}
add answer-, trace-, or step-level scores to select or reweight
traces, which in our framework correspond to different parameterizations, queries, or extensions of these templates.

\begin{wraptable}{r}{0.42\columnwidth}
\vspace{-\intextsep}
\centering
\caption{A relaxation of the trace likelihood program $\formula_{a}$ ($k=1$).}
\label{tab:program-threshold}
\vspace{2pt}
\begin{minipage}[t]{0.9\linewidth}
\centering\small\textbf{$d$-of-$n$ program} $\formula_{d}$\par
\vspace{1pt}\hrule height 0.6pt\vspace{3pt}
\begin{lstlisting}[style=sketch]
P$_{1}$ =$\sim$ Flip(s$_{1}$, $\theta_{1}$) ...
P$_{n}$ =$\sim$ Flip(s$_{n}$, $\theta_{n}$)
\end{lstlisting}
\vspace{2pt}
\begin{lstlisting}[style=sketchdiff, firstnumber=last]
if sum(P) >= d : 
    return a
else: 
    raise ValueError
\end{lstlisting}
\par\vspace{3pt}\hrule height 0.6pt
\end{minipage}
\vspace{-6pt}
\end{wraptable}

Importantly, these probabilistic programs factorize over independent Boolean
choices and hence serve as simple proxies for the full LLM distribution.
Their exact correspondence with trace likelihoods nevertheless
lets us derive bounds by relaxing reachability conditions.
For example, in Table~\ref{tab:program-threshold}, $\formula_d$ relaxes $\formula_{a}$ by requiring that \emph{at least $d$} steps hold (\textbf{line 3}, denoted by \texttt{sum(P) >= d}), which captures disjunction
($d=1$) and conjunction ($d=n$).
Building on \citet{richardson2026token}, we observe that increasing $d$ tightens
these bounds. 
\begin{restatable}[\textcolor{blue}{\emph{Novel likelihood bounds}}]
{prop}{likelihoodbounds}
\label{prop:likelihoodbounds}
Under the LM likelihood parameterization, for 
a trace and answer $\mathbf{T}^{a}$ with $n$ steps:
$$\underbrace{\mathbb{P}_{\formula_{d=1}}(\return{return } \mathsf{a};\theta)}_{\lor}
\geq \mathbb{P}_{\formula_{d=2}}(\return{return } \mathsf{a};\theta)
\geq \cdots
\geq \underbrace{\mathbb{P}_{\formula_{d=n}}(\return{return } \mathsf{a};\theta)}_{\land}
= \mathbb{P}_{\mathcal M}(\mathbf{T}^{a}\mid Q).$$
\end{restatable}
Though also simple, this result demonstrates a different role for our probabilistic programming approach: \emph{deriving new inference targets through principled program transformations.}

\subsection{Understanding the limitations of likelihood} 
\label{sec:limitations_likelihood}

\textbf{A sensible but bad prompting strategy: likelihood-driven multi-answer CoT.} Advanced test-time reasoning methods often rely on search, external solvers, or reward models \citep{yao2023tree,yao2022react,gao2023pal,zhong2026p2s}, typically requiring many additional model calls. We ask instead: \emph{Can better program design yield richer reasoning from fewer model calls by structuring and using the model’s own likelihood signals more effectively?} Here we use our program formulation to investigate this possibility and identify limitations of likelihood that rule out certain reasoning strategies.

We investigate \textbf{multi-answer CoT}, which instructs the model (below) to generate multiple candidate reasoning paths and answers in a single call, resulting in a branching program like discussed above. 
\begin{tcolorbox}[
        colback=gray!10,
        before skip=\topsep,
        after skip=\topsep,
        boxrule=0pt,
        sharp corners,
        colframe=white,
        breakable,
        boxsep=2pt,
        bottom=2pt,
        top=2pt,
        left=2pt,right=2pt,
    ]\small{}
    	\textcolor{blue}{\textbf{Instruction}}: Please answer each question thinking step-by-step. Rather than giving a single answer, however, I want you to express different possible reasoning paths. Number your \textcolor{blue}{steps} and identify \textcolor{gray}{step dependencies}.  \\ 
        \textcolor{blue}{\textbf{Query}}: Would a sea kayak fit into a normal car? \\  
        \textcolor{blue}{\textbf{Example Trace}} \emph{(Llama-3.3-70B-turbo-instruct)} \textcolor{blue}{\textbf{1.}} A sea kayak is typically around 14-18 feet long \textcolor{blue}{\textbf{2.}} Most cars have a maximum interior length of around 6-8 feet  \textcolor{blue}{\textbf{3.}} Based on 1 and 2, the answer is: no \textcolor{gray}{(ref. 1, 2) (final answer: no)} \textcolor{blue}{\textbf{4.}} Some cars have roof racks that can carry long items like kayaks  \textcolor{blue}{\textbf{5.}} Alternatively, based on 4, the answer is: yes \textcolor{gray}{(ref. 4) (final answer: yes)} \\ 
        \textbf{\textcolor{blue}{Step likelihoods}} (length normalized) (\textcolor{gray}{\emph{for no}}) $\textcolor{blue}{\mathsf{P1}}$ 0.839 $\textcolor{blue}{\mathsf{P2}}$ 0.99 $\textcolor{blue}{\mathsf{P3}}$ 0.951. (\textcolor{gray}{\emph{for yes}}) $\textcolor{blue}{\mathsf{P4}}$ 0.921 $\textcolor{blue}{\mathsf{P5}}$ 0.92 \\ 
        \textbf{\textcolor{blue}{Program sketch}}:  \lstinline[language=problang,escapeinside=`',mathescape,basicstyle=\fontfamily{cmtt}\normalsize]{if P1 and P2 and P3: return "no" elif P4 and P5: return "yes"}
    \end{tcolorbox}
Such an approach has the advantage of allowing candidate paths to share, contrast, or revise steps explicitly, without independent model calls or additional reward models. While the resulting text leaves answer selection unspecified, our PP formulation provides a natural selection rule: rank answers by the marginal probabilities of their supporting conjunctions and guards. Yet this favors \emph{yes} ($0.847$ versus $0.790$), despite the \emph{no} path having higher mean log step support. Conjunction penalizes additional steps even when their probabilities are length-normalized, exposing a structural limitation of likelihood-based scoring that we call the length confound.  
\begin{restatable}[{\textcolor{blue}{\emph{Length confound}}}]{prop}{lengthconfound}
\label{prop:lengthconfound}
Let $t_1,t_2$ be two CoT chains with lengths $n_1,n_2$, log-likelihoods $\ell_1,\ell_2<0$, and \underline{}mean log-likelihoods $\bar{\ell}_i=\ell_i/n_i$. If $\bar{\ell}_1>\bar{\ell}_2$, then likelihood prefers $t_1$ over $t_{2}$ only under the following condition: $$\ell_1>\ell_2 \Longleftrightarrow \frac{n_1}{n_2}<\frac{|\bar{\ell}_2|}{|\bar{\ell}_1|}.$$
\end{restatable}

While related to ordinary length biases in sequence modeling, this confound arises at the \emph{program level}: multiplying even token-length-normalized step probabilities penalizes longer paths.  The proposition characterizes exactly the tradeoff: \emph{higher mean log step support yields higher likelihood only when $n_1<n_2|\bar{\ell}_2|/|\bar{\ell}_1|$.} Crucially, rearranging steps into branches or dependencies does not remove this penalty from conjunctively scored paths, limiting what structural rearrangement or program transformations alone can achieve. Our threshold relaxations in Prop.~\ref{prop:likelihoodbounds} yield alternative scores and likelihood bounds, but do not ensure comparability across path lengths.

\begin{figure*}[t]
\centering
\newcommand{\dl}[2]{\node[codeln] (d#1) at (13.6,{-0.7-#1*0.48})
  {\makebox[1.3em][r]{\lno{#1}}\hspace{0.9em}#2};}
\newcommand{\stag}[2]{{\setlength{\fboxsep}{1.5pt}\colorbox{#1}{\footnotesize\bfseries\color{white}#2}}\ \ }
\newcommand{\slik}[1]{\hfill{\small\color{black!55}\,lik.\ \textbf{#1}}}
\newcommand{\aggop}[1]{{\setlength{\fboxsep}{1pt}\colorbox{violet!10}{\textcolor{violet}{\textbf{#1}}}}}
\newcommand{\yv}[1]{\textcolor{green!45!black}{\mathbf{#1}}}
\newcommand{\nv}[1]{\textcolor{red!70!black}{\mathbf{#1}}}
\resizebox{\textwidth}{!}{%
\begin{tikzpicture}[
    font=\normalsize,
    panel/.style={font=\bfseries\large, anchor=north west, inner sep=0pt},
    ghdr/.style={anchor=north west, rounded corners=3pt, inner xsep=6pt, inner ysep=3pt,
                 text width=11.5cm, font=\normalsize\bfseries},
    srow/.style={anchor=north west, inner xsep=6pt, inner ysep=3pt, text width=11.5cm,
                 align=left, font=\normalsize, execute at begin node={\hyphenpenalty=10000}},
    port/.style={circle, inner sep=0pt, minimum size=5pt},
    codeln/.style={anchor=north west, inner sep=0pt, minimum height=0.48cm,
                   text height=1.65ex, text depth=0.5ex, font=\small\ttfamily},
    slink/.style={-{Stealth[length=4.5pt]}, line width=1.0pt, rounded corners=3pt},
    qlink/.style={-{Stealth[length=4.5pt]}, draw=black!50, line width=1.0pt},
    qhead/.style={anchor=west, inner sep=0pt, font=\scriptsize\bfseries, text=black!60},
    qtag/.style={anchor=west, fill=black!10, rounded corners=1.5pt, inner sep=1.5pt,
                 font=\scriptsize\ttfamily, text=black!70},
    qrow/.style={anchor=west, inner sep=1pt, font=\small},
]
\node[panel] (Alabel) at (0,0) {(A) \update{Multi-answer chain-of-thought}};

\node[below=0.2cm of Alabel.south west, anchor=north west,
      draw=black!65, line width=1.2pt, rounded corners=3pt, fill=white,
      inner xsep=6pt, inner ysep=5pt, text width=11.5cm, align=left, font=\normalsize] (query)
  {\textbf{Query $Q$:} Would a sea kayak fit into a normal car? Think \mbox{step-by-step}.};

\node[below=0.3cm of query.south west, anchor=north west, font=\large\bfseries]
  (cotheader) {LLM reasoning trace\ \
  {\setlength{\fboxsep}{1.5pt}\colorbox{yellow!35}{\normalfont\small single generation call}}};

\begin{scope}[local bounding box=ybb]
\node[ghdr, fill=green!12, text=green!40!black, below=0.25cm of cotheader.south west, anchor=north west]
  (yeshdr) {For \emph{yes}\hfill{\normalfont\small\color{black!60}verbal confidence \textbf{0.4}}};
\node[srow, below=0pt of yeshdr.south west, anchor=north west] (y1)
  {\stag{green!50!black}{s1}A sea kayak can vary in size, but some fit into larger vehicles.\slik{0.642}};
\node[srow, below=0pt of y1.south west, anchor=north west] (y2)
  {\stag{green!50!black}{s2}Some cars, especially SUVs, have foldable seats and ample space.\slik{0.595}};
\node[srow, below=0pt of y2.south west, anchor=north west] (y3)
  {\stag{green!50!black}{s3}If the kayak is small and the car large enough, it might fit.\slik{0.698}};
\node[srow, below=0pt of y3.south west, anchor=north west] (y4)
  {\stag{green!50!black}{s4}Based on this, the answer is: \textbf{yes}};
\end{scope}

\begin{scope}[local bounding box=nbb]
\node[ghdr, fill=red!10, text=red!65!black, below=0.35cm of y4.south west, anchor=north west]
  (nohdr) {For \emph{no}\hfill{\normalfont\small\color{black!60}verbal confidence \textbf{0.7}}};
\node[srow, below=0pt of nohdr.south west, anchor=north west] (n1)
  {\stag{red!65}{s5}Sea kayaks are typically 12--18 feet long.\slik{0.831}};
\node[srow, below=0pt of n1.south west, anchor=north west] (n2)
  {\stag{red!65}{s6}Most cars cannot handle such long objects.\slik{0.733}};
\node[srow, below=0pt of n2.south west, anchor=north west] (n3)
  {\stag{red!65}{s7}Even with foldable seats, a kayak exceeds interior space.\slik{0.676}};
\node[srow, below=0pt of n3.south west, anchor=north west] (n4)
  {\stag{red!65}{s8}Based on this, the answer is: \textbf{no}};
\end{scope}

\begin{scope}[on background layer]
  \fill[green!3, rounded corners=3pt] (ybb.south west) rectangle (ybb.north east);
  \fill[red!3,   rounded corners=3pt] (nbb.south west) rectangle (nbb.north east);
\end{scope}
\foreach \r in {y1,y2,y3} \draw[green!30, line width=0.7pt] (\r.south west) -- (\r.south east);
\foreach \r in {n1,n2,n3} \draw[red!25,   line width=0.7pt] (\r.south west) -- (\r.south east);
\draw[green!50!black, line width=1.3pt, rounded corners=3pt] (ybb.south west) rectangle (ybb.north east);
\draw[red!65,         line width=1.3pt, rounded corners=3pt] (nbb.south west) rectangle (nbb.north east);

\node[panel] (Blabel) at (13.4,0) {(B) \update{\lang{} program}};

\begin{scope}[local bounding box=codebb]
\dl{1}{yes =$\sim$ \spk{Flip}(\str{"yes"}, 0.4)}
\dl{2}{P1 =$\sim$ \spk{Flip}(\str{"s1"}, 0.642)}
\dl{3}{P2 =$\sim$ \spk{Flip}(\str{"s2"}, 0.595)}
\dl{4}{P3 =$\sim$ \spk{Flip}(\str{"s3"}, 0.698)}
\dl{5}{EY =$\sim$ \spk{Factor}(\str{"yes\_E"}, \aggop{LogitPool}(P1, P2, P3))}
\dl{6}{}
\dl{7}{no =$\sim$ \spk{Flip}(\str{"no"}, 0.7)}
\dl{8}{P5 =$\sim$ \spk{Flip}(\str{"s5"}, 0.831)}
\dl{9}{P6 =$\sim$ \spk{Flip}(\str{"s6"}, 0.733)}
\dl{10}{P7 =$\sim$ \spk{Flip}(\str{"s7"}, 0.676)}
\dl{11}{EN =$\sim$ \spk{Factor}(\str{"no\_E"}, \aggop{LogitPool}(P5, P6, P7))}
\dl{12}{}
\dl{13}{A =$\sim$ \spk{Categorical}(\str{"yes"}, \aggop{Combine}(yes, no))}
\dl{14}{\spk{observe}((A \kw{and} EY) \kw{or} ((\kw{not} A) \kw{and} EN))}
\dl{15}{\kw{if} A: \kw{return} \str{"yes"}}
\dl{16}{\kw{else}: \kw{return} \str{"no"}}
\end{scope}
\begin{scope}[on background layer]
  \draw[draw=black!50, line width=1.2pt, fill=black!2, rounded corners=4pt]
    ([shift={(-0.2,0.18)}]codebb.north west) rectangle ([shift={(0.25,-0.18)}]codebb.south east);
\end{scope}
\coordinate (Bright) at ([xshift=0.25cm]codebb.east);

\coordinate (Cx) at ([xshift=0.8cm]Bright);          
\coordinate (Ctag) at ([xshift=0.25cm]Cx);           
\coordinate (Crow) at ([xshift=1.0cm]Cx);            
\node[panel] (Clabel) at (Cx |- 0,0) {(C) \update{Probabilistic model}};

\coordinate (p0) at ([yshift=0.12cm]Ctag |- d1);
\node[qhead] at (p0) {PARAMETERS};
\node[qrow] (th1) at ([yshift=-0.38cm]Crow |- p0)
  {$\theta_{\text{verbal}} = (\yv{0.4},\, \nv{0.7})$};
\node[qrow] (th2) at ([yshift=-0.76cm]Crow |- p0)
  {$\theta_{\text{like.}} = (\yv{0.642},\, \yv{0.595},\, \yv{0.698},$};
\node[qrow] (th3) at ([yshift=-1.12cm]Crow |- p0)
  {$\phantom{\theta_{\text{like.}} = (}\nv{0.831},\, \nv{0.733},\, \nv{0.676})$};

\node[qhead] at ([yshift=-0.06cm]Ctag |- d4) {EVIDENCE};
\node[qtag] at (Ctag |- d5) {L5};
\node[qrow] (qEY) at (Crow |- d5)
  {$\mathbb{P}_{\text{evidence}}(\mathbf{T}_{\text{yes}} \mid A{=}\text{yes};\, \theta_{\text{like.}})$};
\node[qtag] at (Ctag |- d11) {L11};
\node[qrow] (qEN) at (Crow |- d11)
  {$\mathbb{P}_{\text{evidence}}(\mathbf{T}_{\text{no}} \mid A{=}\text{no};\, \theta_{\text{like.}})$};

\node[qhead] at ([yshift=-0.04cm]Ctag |- d12) {PRIOR \& POSTERIOR};
\node[qtag] at (Ctag |- d13) {L13};
\node[qrow] (qprior) at (Crow |- d13)
  {$\mathbb{P}_{\text{prior}}(A \mid Q;\, \theta_{\text{verbal}})$};
\node[qtag] at (Ctag |- d14) {L14};
\node[qrow] (qobs) at (Crow |- d14)
  {{\color{black!60}condition on the trace} $\mathbf{T}$};
\node[qtag] at (Ctag |- d15) {L15};
\node[qrow, fill=deepgreen!10, rounded corners=2pt] (qpost) at (Crow |- d15)
  {$\mathbb{P}_{\text{posterior}}(A \mid \mathbf{T}, Q;\, \theta)$};

\begin{scope}[local bounding box=Cbb]
  \path (th2.east) (qEY.east) (qEN.east) (qprior.east) (qobs.east) (qpost.east);
\end{scope}
\coordinate (aggc) at ($(Cx |- d5)!0.5!(Cbb.east |- d11)$);
\node[draw=violet!50, fill=violet!4, rounded corners=3pt, line width=1.0pt,
      inner xsep=8pt, inner ysep=5pt, align=center, font=\small]
  (qagg) at ([xshift=0.12cm]aggc) {%
  {\scriptsize\bfseries\color{violet!70!black}AGGREGATION}\\[3pt]
  \aggop{LogitPool},\ \aggop{Combine}\\[3pt]
  $f : [0,1]^n \to [0,1]$};
\coordinate (Cright) at ([xshift=0.1cm]Cbb.east);
\begin{scope}[on background layer]
  \draw[draw=black!50, line width=1.2pt, fill=black!2, rounded corners=4pt]
    ([yshift=0.18cm]Cx |- codebb.north) rectangle
    ([shift={(0.25,-0.18)}]Cbb.east |- codebb.south);
\end{scope}

\foreach \y in {d4, d12}
  \draw[black!20, line width=0.7pt] ([xshift=-0.1cm, yshift=0.27cm]Ctag |- \y) -- ([yshift=0.27cm]Cright |- \y);

\foreach \k in {5,11,13,14,15}
  \draw[qlink] ([xshift=3pt]d\k.east) -- (Cx |- d\k);

\coordinate (Bleft) at ([xshift=-0.2cm]codebb.west);
\foreach \src/\l/\c/\col in {yeshdr/1/0.15/green!50!black, y1/2/0.27/green!50!black,
                             y2/3/0.39/green!50!black, y3/4/0.51/green!50!black,
                             nohdr/7/0.63/red!65, n1/8/0.75/red!65,
                             n2/9/0.87/red!65, n3/10/0.99/red!65}{
  \node[port, fill=\col] at (ybb.east |- \src) {};
  \draw[slink, \col] (ybb.east |- \src) -- ([xshift=\c cm]ybb.east |- \src) |- (Bleft |- d\l);
}

\end{tikzpicture}%
}
\caption{\textbf{Bayesian multi-answer CoT}, a prompting strategy derived from our framework that elicits multiple candidate answers and supporting reasoning paths.
\textbf{(A)}~An example \texttt{gpt-4o} trace produced in a single forward call.
\textbf{(B)}~The corresponding \lang{} program and its underlying probabilistic model \textbf{(C)}, which uses differentiable operators \updatearxiv{(e.g., $\mathsf{LogitPool}$)} to aggregate step-level evidence using a mixture of LM likelihood signals ($\theta_{\text{likelihood}}$) and verbal probabilistic feedback ($\theta_{\text{verbal}}$).}
\label{fig:bayesian}
\end{figure*}
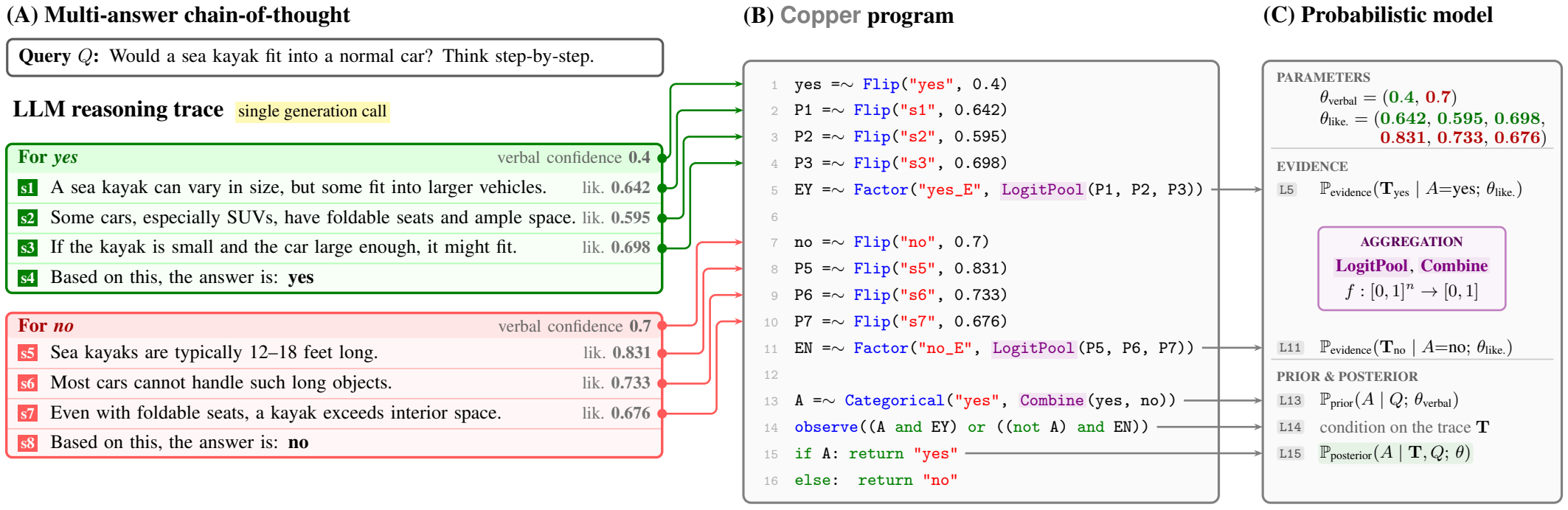

\paragraph{Step aggregation through Factor} Returning to our language-design question, this motivates more flexible score aggregation. We therefore develop the \lstinline[language=problang,escapeinside=`',mathescape,basicstyle=\fontfamily{cmtt}\normalsize]{Factor} construct listed in Figure~\ref{tab:constructs} (see example program in Figure.~\ref{fig:bayesian}). Given any differentiable function $f_m:[0,1]^m\to[0,1]$, it defines a new Boolean variable that is true with probability $f_m(p_1,\ldots,p_m)$. This permits arbitrary differentiable aggregation of step probabilities beyond sum-product composition. Importantly, this lifts \lang{} from a purely probabilistic PL to a differentiable PL over LLM outputs~\citep{Lew_2023, Tjoa_2025}, which facilitates defining more complex probabilistic models and computation graphs over CoT traces, as we discuss next.

\section{Case Studies in Designing and Testing CoT Programs}
\label{sec:bayesian}
We present case studies illustrating the two levels of design in Figure~\ref{fig:cot-semantics}. At the \emph{program level}, we derive a new prompting strategy, \emph{Bayesian multi-answer CoT} (\S~\ref{sec:bayesin_cot}) that explores the multi-answer CoT strategy discussed previously. At the \emph{program inference level}, we compare the resulting programs with standard likelihood programs from \S~\ref{sec:copper_formal} and through parameter perturbations, alternative weight assignments, and sensitivity queries.

\subsection{Program design level: deriving new prompting strategies}
\label{sec:bayesin_cot}
Figure~\ref{fig:bayesian} illustrates Bayesian multi-answer CoT. Like the multi-answer strategy discussed above, it elicits multiple candidate answers and reasoning paths in a single model call. Unlike ordinary CoT, which assumes a structure $(T_{1},...,T_{n},a)$, it reverses the generation order to $(a, T_{1},...,T_{n})$: the LLM is first asked to produce candidate answers $a$ and initial confidence estimates, then generate reasoning steps $\mathbf{T}$ conditioned on each answer. Formally, this design uses a Bayesian-style factorization: $$\mathbb{P}_{\mathrm{post}}(A\mid\mathbf{T},Q)\propto\mathbb{P}_{\mathrm{evidence}}(\mathbf{T}\mid A,Q)\mathbb{P}_{\mathrm{prior}}(A\mid Q).$$ Initial answer confidences define the priors, while step weights -- either token-length-normalized LM conditional \textbf{step likelihoods} derived from \textbf{logits}, or model-reported probabilities (\textbf{verbal confidences}) -- are combined according to the reasoning dependencies to define evidence scores. \textcolor{black}{Operationally, the model is instructed to produce extra structure in its output and assign numbers to each CoT step, generate verbal confidences (\texttt{verbal conf.}) directly after each line and identity step dependencies (\texttt{deps}) and answers (\texttt{answers:})} (as illustrated in Figure~\ref{fig:cot-overview}). While \lang{} supports different aggregation strategies, we experiment with a specific aggregation operator $\mathsf{LogitPool}$, inspired by \citet{feng2024bird}, which averages step log-odds and maps the result back to a probability. The resulting program selects an answer through exact conditional inference, making both the prior and evidence contributions explicit (see Table~\ref{tab:bayesian-cot-config} for further program parameters and details).

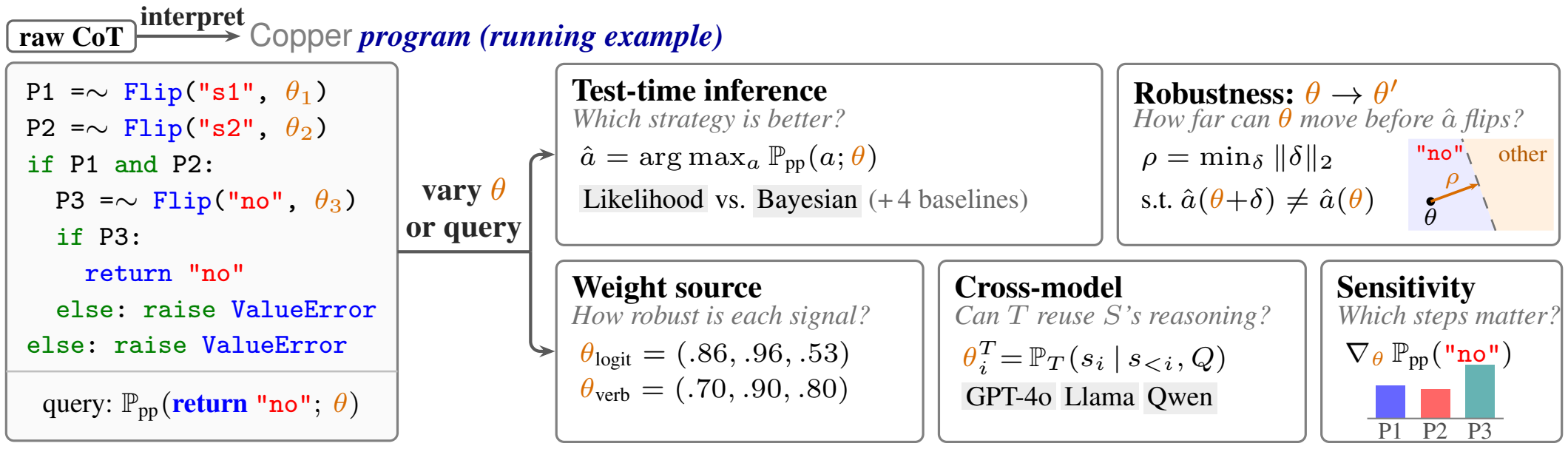
\begin{figure*}[t]
\centering
\newcommand{\pl}[1]{\textcolor{orange!85!black}{#1}}
\newcommand{\tagb}[1]{{\setlength{\fboxsep}{1pt}\colorbox{black!7}{#1}}}
\begin{tikzpicture}[
    font=\scriptsize,
    card/.style={draw=black!50, fill=white, rounded corners=2pt, line width=0.6pt,
                 anchor=north west, minimum height=\ch cm, inner sep=0pt},
    ttl/.style={anchor=north west, inner sep=0pt, font=\footnotesize\bfseries},
    body/.style={anchor=north west, inner sep=0pt, align=left, font=\scriptsize},
    grp/.style={anchor=south west, inner sep=0pt, font=\footnotesize\bfseries\itshape,
                text=blue!60!black},
    arr/.style={-{Stealth[length=4pt]}, line width=0.8pt, draw=black!65},
    lbl/.style={font=\scriptsize\bfseries, text=black!85, align=center, inner sep=1.5pt},
    clbl/.style={font=\footnotesize\bfseries, text=black!85, align=center, inner sep=2pt},
]
\def\top{0}          
\def\ch{1.62}        
\def\rg{0.14}        
\pgfmathsetmacro{\bot}{\top-2*\ch-\rg}     
\pgfmathsetmacro{\yb}{\top-\ch-\rg}        
\pgfmathsetmacro{\mid}{(\top+\bot)/2}      
\def\gw{8.95}        
\def\gx{4.95}        
\def\gap{0.12}       

\def\pw{3.5}         
\def\qh{0.62}        
\coordinate (pNW) at (0.04,\top);
\coordinate (pSE) at ({0.04+\pw},\bot);
\coordinate (pSep) at (0.04,{\bot+\qh});    
\node[inner sep=0pt, align=left,
      font=\fontsize{7.4}{9.2}\fontfamily{cmtt}\selectfont\frenchspacing]
  (code) at ($(pNW)!0.5!(pSE |- pSep)$)
  {P1 =$\sim$ \spk{Flip}(\str{"s1"}, \pl{$\theta_1$})\\
   P2 =$\sim$ \spk{Flip}(\str{"s2"}, \pl{$\theta_2$})\\
   \kw{if} P1 \kw{and} P2:\\
   \ \ P3 =$\sim$ \spk{Flip}(\str{"no"}, \pl{$\theta_3$})\\
   \ \ \kw{if} P3:\\
   \ \ \ \ \spk{return} \str{"no"}\\
   \ \ \kw{else}: \kw{raise} \spk{ValueError}\\
   \kw{else}: \kw{raise} \spk{ValueError}};
\node[inner sep=0pt, font=\scriptsize] (cq) at ($(pSep)!0.5!(pSE)$)
  {query: $\mathbb{P}_{\text{pp}}(\spk{return}\ \text{\ttfamily\str{"no"}};\,\pl{\theta})$};
\begin{scope}[on background layer]
  \draw[draw=black!50, fill=black!2, rounded corners=2pt, line width=0.6pt] (pNW) rectangle (pSE);
  \draw[black!25, line width=0.5pt] (pSep) -- (pSE |- pSep);
\end{scope}
\node[draw=black!60, fill=white, rounded corners=1.5pt, line width=0.6pt, anchor=south west,
      inner xsep=3pt, inner ysep=1.5pt, font=\scriptsize\bfseries]
  (raw) at ([yshift=2.5pt]pNW) {raw CoT};
\node[grp, anchor=base west] (ptitle) at ([xshift=1.0cm]raw.base east) {{\normalfont\lang{}} program (running example)};
\draw[arr, shorten >=2pt] (raw.east) -- node[lbl, above, inner sep=1pt]{interpret} (raw.east -| ptitle.west);

\pgfmathsetmacro{\waA}{\gw-\gap-3.95}                                
\pgfmathsetmacro{\waB}{\gw-\waA-\gap}        
\def\wbC{2.15}                               
\pgfmathsetmacro{\wbA}{(\gw-\wbC-2*\gap)/2}  

\node[card, minimum width=\waA cm] (a1) at (\gx,\top) {};
\node[card, minimum width=\waB cm] (a2) at ([xshift=\gap cm]a1.north east) {};
\node[card, minimum width=\wbA cm] (b1) at (\gx,\yb) {};
\node[card, minimum width=\wbA cm] (b2) at ([xshift=\gap cm]b1.north east) {};
\node[card, minimum width=\wbC cm] (b3) at ([xshift=\gap cm]b2.north east) {};
\foreach \n/\t in {a1/Test-time inference, a2/{Robustness: $\pl{\theta} \to \pl{\theta'}$},
                   b1/Weight source, b2/Cross-model, b3/Sensitivity}
  \node[ttl] at ([shift={(4pt,-4pt)}]\n.north west) {\t};
\foreach \n/\q in {a1/{Which strategy is better?},
                   a2/{How far can \pl{$\theta$} move before $\hat a$ flips?},
                   b1/{How robust is each signal?},
                   b2/{Can $T$ reuse $S$'s reasoning?},
                   b3/{Which steps matter?}}
  \node[anchor=north west, inner sep=0pt, font=\scriptsize\itshape, text=black!55]
    at ([shift={(4pt,-0.4cm)}]\n.north west) {\q};
\def\bodyat#1{([shift={(6pt,-0.72cm)}]#1.north west)}

\node[body] at \bodyat{a1}
  {$\hat a = \arg\max_a \mathbb{P}_{\text{pp}}(a;\pl{\theta})$\\[3pt]
   \tagb{Likelihood} vs.\ \tagb{Bayesian} {\color{black!60}(+\,4 baselines)}};

\node[body] (rt) at \bodyat{a2}
  {$\rho = \min_\delta \|\delta\|_2$\\[3pt]
   s.t.\ $\hat a(\pl{\theta}{+}\delta) \neq \hat a(\pl{\theta})$};
\begin{scope}[shift={([xshift=0.28cm, yshift=4pt]rt.east |- a2.south)}, x=1cm, y=1cm]
  \fill[blue!8]    (0,0) -- (0.78,0) -- (0.48,0.82) -- (0,0.82) -- cycle;
  \fill[orange!12] (0.78,0) -- (1.3,0) -- (1.3,0.82) -- (0.48,0.82) -- cycle;
  \draw[black!55, dashed, line width=0.5pt] (0.78,0) -- (0.48,0.82);
  \node[font=\tiny\ttfamily, text=red, anchor=north west, inner sep=1.5pt] at (0,0.82) {"no"};
  \node[font=\tiny, text=orange!70!black, anchor=north east, inner sep=1.5pt] at (1.3,0.82) {other};
  \coordinate (th) at (0.2,0.26);
  \coordinate (ft) at ($(0.78,0)!(th)!(0.48,0.82)$);
  \fill (th) circle (1.1pt) node[below, font=\tiny, inner sep=1.5pt] {$\theta$};
  \draw[-{Stealth[length=2.3pt]}, orange!85!black, line width=0.7pt]
    (th) -- node[above, font=\tiny, inner sep=1pt, pos=0.45] {$\rho$} (ft);
\end{scope}

\node[body] at \bodyat{b1}
  {$\pl{\theta}_{\text{logit}} = (.86{,}\,.96{,}\,.53)$\\[1pt]
   $\pl{\theta}_{\text{verb}} = (.70{,}\,.90{,}\,.80)$};

\node[body] at \bodyat{b2}
  {$\pl{\theta}^{T}_i {=}\, \mathbb{P}_T(s_i \,|\, s_{<i}, Q)$\\[2pt]
   \tagb{GPT-4o}\,\tagb{Llama}\,\tagb{Qwen}};

\node[body] at \bodyat{b3} {$\nabla_{\pl{\theta}}\, \mathbb{P}_{\text{pp}}(\text{\ttfamily\str{"no"}})$};
\begin{scope}[shift={([shift={(0.5cm,0.22cm)}]b3.south west)}]
  \foreach \x/\v/\c/\l in {0/0.509/blue/P1, 0.4/0.456/red/P2, 0.8/0.826/teal/P3}{
    \fill[\c!60] (\x,0) rectangle ++(0.26,{\v*0.58});
    \node[font=\tiny, inner sep=0pt, anchor=north, text=black!70] at (\x+0.13,-0.03) {\l};
  }
  \draw[black!50, line width=0.4pt] (-0.08,0) -- (1.14,0);
\end{scope}

\coordinate (sp) at ([xshift=-0.22cm]\gx,\mid);
\draw[line width=0.8pt, draw=black!65] (pSE |- sp) -- (sp);
\draw[arr, rounded corners=2.5pt] (sp) |- (a1.west);
\draw[arr, rounded corners=2.5pt] (sp) |- (b1.west);
\node[clbl, anchor=south] at ($(pSE |- sp)!0.5!(sp)$) {vary \pl{$\theta$}\\or query};
\end{tikzpicture}
\caption{\label{fig:case-studies}
\textbf{High-level overview of case studies.} A raw CoT is interpreted as a \lang{} program whose structure is then held fixed. Each analysis is a probabilistic query over this program that varies only its step weights \pl{$\theta$} or the query itself.
\emph{Comparing CoT strategies:} \textbf{test-time inference} compares the likelihood (from \S~\ref{sec:copper_formal}) and Bayesian (Figure~\ref{fig:bayesian}) programs against standard prompting baselines, and \textbf{robustness} measures the smallest weight change $\rho$ that flips the predicted answer.
\emph{Analyzing a single CoT:} \textbf{weight source} compares logit and verbalized step weights, \textbf{cross-model} scoring tests whether one model can reuse another model's reasoning trace, and \textbf{sensitivity} identifies the steps the answer depends on most (here bars show step gradients in the example program).}
\end{figure*}
\subsection{Program inference level: testing and analyzing CoT}

Having defined the programs, we now use inference to test and analyze their behavior. Figure~\ref{fig:case-studies} provides an overview of these analyses using the running example from Figure~\ref{fig:cot-overview}.
We show how probabilistic queries in \lang{} enable us to analyze CoTs at the \emph{\textbf{program inference level}}. 
To \textbf{compare CoT strategies}, we evaluate the likelihood program for standard CoT and the Bayesian program for multi-answer CoT introduced in \S\ref{sec:bayesian}. We compare their accuracy against standard prompting baselines and demonstrate how explicit program structure helps diagnose prediction errors. We further conduct a unified robustness analysis that estimates the smallest weight perturbation needed to change a prediction, finding that Bayesian multi-answer CoT generally exhibits larger and more informative robustness margins.
For any \textbf{individual CoT trace}, we can keep its program structure fixed and conduct diverse analyses through program inference. Using Bayesian multi-answer CoT as an example, we compare verbalized and logit-based probabilities, finding that verbalized answer priors drive better predictive performance. We investigate cross-model trace reuse, showing that weaker models can benefit from stronger models' traces and vice versa that stronger models can extract additional signal from weaker models' traces. Finally, gradient-based sensitivity analysis reveals that different models can be sensitive to different reasoning steps within the same trace.

\paragraph{Experimental setup.}
\label{sec:experiment_setup}
We evaluate three commercial and open-weight models: GPT-4o \citep{openai2024gpt4ocard}, Llama-3.3-70B-Instruct, and Qwen-2.5-7B-Instruct\footnote{https://huggingface.co/meta-llama/Llama-3.3-70B-Instruct and https://huggingface.co/Qwen/Qwen2.5-7B-Instruct.} on a suite of commonsense reasoning tasks consisting of binary QA tasks  BoolQ \citep{clark-etal-2019-boolq} and StrategyQA \citep{geva-etal-2021-aristotle}, as well as three multiple-choice BIG-Bench Hard tasks \citep{suzgun2022challengingbigbenchtaskschainofthought}: \texttt{Date Understanding}, \texttt{Geometric Shapes}, and \texttt{Salient Translation Error Detection}, selected for difficulty and diversity. Dataset statistics and implementation details appear in Appendix Table~\ref{tab:datasets} and \S~\ref{appendix:setup}; further testing protocols are described below.

\input{final_content/experiment}

\input{final_content/7_limitations}

\bibliographystyle{icml2025} 
\bibliography{cited}

\newpage
\appendix
\input{final_content/appendix}

\clearpage
\input{checklist.tex}

\end{document}

%% file: final_content/experiment.tex
\tikz[baseline=(title.base)]{
  \node (title) [
    fill=gray!10, text=blue!60!black, font=\bfseries\itshape,
    inner xsep=4pt, inner ysep=2pt,
    drop shadow={shadow xshift=0pt, shadow yshift=-0.5pt, fill=gray!50}
  ] {Test-time Inference Analysis.};
}\label{sec:direct} \emph{How do predictions obtained through program inference compare with standard prompting?} Table~\ref{tab:direct_baseline} compares both programs with prompting baselines, including search-based Tree-of-Thoughts \citep{yao2023tree}. Both improve on direct prompting across all three models. Bayesian multi-answer CoT approaches standard CoT accuracy and exceeds Tree-of-Thoughts on Qwen, though larger gaps remain on GPT-4o and Llama. Using a single generation call, it demonstrates the feasibility of an alternative to repeated search calls. The explicit program structure also supports error diagnosis, distinguishing incorrect elicited evidence from evidence overridden by answer priors, which we further discuss in \S~\ref{sec:direct_baseline}. These results highlight an initial tradeoff and caveat: \emph{while the programs enable structured analysis, they can incur an accuracy cost relative to standard prompting.} This can in part be due to the need for the model to follow a more complex instruction involving producing CoT steps with the extra structure described above: step numbers and step-wise verbal confidences, explicit step dependencies and answer annotations.

\begin{table}[h]
\caption{Task-averaged accuracy (\%) across models and
prompting/ inference methods.}
\vspace{5pt}
\centering
\small
\setlength{\tabcolsep}{4pt}
\scalebox{0.9}{
\begin{tabular}{lcccccc}
\toprule
\textbf{Task}
& \textbf{Direct}
& \textbf{CoT}
& \textbf{Combined CoT}
& \textbf{Tree-of-Thoughts}
& \textbf{Likelihood}
& \textbf{Bayesian} \\
\midrule
Qwen-7B & 59.60 & 65.70 & 35.81 & 39.90 & 65.25 & 64.62 \\
GPT-4o & 76.89 & 81.87 & 78.68 & 83.49 & 80.75 & 77.22 \\
Llama-3.3-70B & 74.82 & 82.48 & 80.08 & 81.03 & 78.68 & 75.10 \\
\bottomrule
\end{tabular}}
\vspace{0.5em}
\label{tab:direct_baseline}
\end{table}

\begin{table}[t]
\caption{Accuracy and robustness margins of the likelihood and Bayesian multi-answer CoT programs on BoolQ and StrategyQA. $\rho$ estimates the smallest $L_2$ perturbation to program parameters needed to change the predicted answer, using a first-order approximation. $\rho_{\mathrm{norm}}=\rho/\sqrt{n}$ normalizes by the number of parameters $n$, expressing the estimated perturbation as a root-mean-square change per parameter. Median and mean summarize per-example margins within each model--dataset pair; larger margins indicate greater local robustness. See \S\ref{appendix:robustness_margin} for details.}
\vspace{5pt}
\centering
\small
\setlength{\tabcolsep}{4pt}
\resizebox{\linewidth}{!}{
\begin{tabular}{lcccccccccc}
\toprule
\textbf{Model}
& \multicolumn{2}{c}{\textbf{Accuracy(\%)}}
& \multicolumn{2}{c}{\textbf{Median $\rho$}}
& \multicolumn{2}{c}{\textbf{Mean $\rho$}}
& \multicolumn{2}{c}{\textbf{Median $\rho_{norm}$}}
& \multicolumn{2}{c}{\textbf{Mean $\rho_{norm}$}} \\
\cmidrule(lr){2-3}
\cmidrule(lr){4-5}
\cmidrule(lr){6-7}
\cmidrule(lr){8-9}
\cmidrule(lr){10-11}
& Likelihood & Bayes
& Likelihood & Bayes
& Likelihood & Bayes
& Likelihood & Bayes
& Likelihood & Bayes \\
\midrule
\multicolumn{11}{c}{\textbf{BoolQ}} \\
\midrule
Qwen-7B 
& 74.34  & \textbf{83.94}
& 0.0919 & \textbf{0.1843} 
& 0.1130 & \textbf{0.1799} 
& 0.0430 & \textbf{0.0692} 
& 0.0493 & \textbf{0.0639} \\
GPT-4o 
& 86.40 & \textbf{91.80} 
& 0.0853 & \textbf{0.1973} 
& 0.0993 & \textbf{0.2082} 
& 0.0387 & \textbf{0.0677} 
& 0.0440 & \textbf{0.0714} \\
Llama-70B 
& 88.82 & \textbf{91.20}
& 0.1083 & \textbf{0.3131} 
& 0.1003 & \textbf{0.3001} 
& 0.0447 & \textbf{0.1063} 
& 0.0428 & \textbf{0.1030} \\
\midrule
\multicolumn{11}{c}{\textbf{StrategyQA}} \\
\midrule
Qwen-7B 
& \textbf{74.71} & 66.12
& \textbf{0.1956} & 0.1195 
& \textbf{0.2231} & 0.1434 
& \textbf{0.0853} & 0.0412 
& \textbf{0.0917} & 0.0479 \\
GPT-4o 
& \textbf{81.03} & 76.71
& 0.1180 & \textbf{0.2135} 
& 0.1661 & \textbf{0.2213} 
& 0.0512 & \textbf{0.0696} 
& 0.0669 & \textbf{0.0721} \\
Llama-70B
& \textbf{79.69} & 72.49
& 0.0895 & \textbf{0.2504} 
& 0.0812 & \textbf{0.2407} 
& 0.0355 & \textbf{0.0788} 
& 0.0332 & \textbf{0.0778} \\
\bottomrule
\end{tabular}}
\vspace{0.5em}
\label{tab:like_bayes_boolq_strategyqa}
\end{table}

\tikz[baseline=(title.base)]{
  \node (title) [
    fill=gray!10, text=blue!60!black, font=\bfseries\itshape,
    inner xsep=4pt, inner ysep=2pt,
    drop shadow={shadow xshift=0pt, shadow yshift=-0.5pt, fill=gray!50}
  ] {Robustness Analysis.};
}\label{sec:robustness} \emph{How stable are predictions under changes to reasoning weights?} Robustness is critical for trustworthy reasoning, especially in high-stakes domains where small changes on a CoT should not flip the final decision~\citep{sclar2024quantifying,chen2024a}. Beyond accuracy, the program formulation lets us test how much step probabilities or answer priors must change before a prediction flips. Inspired by formal verification \citep{kwiatkowska2007stochastic}, we define the \textbf{robustness margin} $\rho$ as the smallest weight perturbation $\theta'$ that changes the prediction, i.e., 
\begin{align*}
\rho(\theta) \;=\;
\inf_{\theta' \in \mathbb{R}^{d}}
\bigl\| \theta' - \theta \bigr\|_{2}
\quad\text{s.t.}\quad
\operatorname{sign}\!\bigl(G(\theta')\bigr) \;\neq\;
\operatorname{sign}\!\bigl(G(\theta)\bigr),
\end{align*}
where $G$ is the score gap between the two diferent answers or program outcomes. We use program gradients to obtain a first-order estimate of this margin for both likelihood and Bayesian multi-answer programs (see full details in \S~\ref{appendix:robustness_margin}).

Table~\ref{tab:like_bayes_boolq_strategyqa} shows that \textbf{Bayesian multi-answer CoT has larger estimated robustness margins} than the likelihood program in five of six model–task pairs, for both mean and median margins, including after normalization by parameter count. The exception is Qwen on StrategyQA. Among Bayesian programs, Llama has the largest margins, followed by GPT-4o and Qwen.
We also examine whether stability is informative about correctness. For each model and task, we sort examples by $\rho_{\mathrm{norm}}$ and compare accuracy on the 10\% with the largest margins against the 10\% with the smallest (Figure~\ref{fig:rho-norm-deciles}). \textbf{High-margin Bayesian predictions are consistently more accurate}, whereas likelihood-program margins sometimes exhibit the reverse pattern. These findings distinguish stability from accuracy: \emph{Bayesian programs can have larger margins despite lower overall accuracy, while their margins help identify which predictions are more likely to be correct.}

\begin{table}
\caption{Dataset-size-weighted average accuracy (\%) for verbalized and logit-based Bayesian program. Verbalized answer priors drive the strongest performance.}
\vspace{5pt}
\centering
\scalebox{0.80}{
\begin{tabular}{lcccc}
\toprule
\textbf{Model} & Pure Verbalized & Logit Step + Verb Prior & Verb Step + Logit Prior & Pure Logits \\
\midrule
GPT-4o 
& \textbf{78.19} & 77.97 & 73.40 & 73.40 \\
Qwen-2.5-7B 
& 65.03 & \textbf{65.38} & 50.88 & 51.16 \\
Llama-3.3-70B 
& \textbf{76.71} & 76.42 & 70.58 & 69.95 \\
\bottomrule
\end{tabular}}
\label{tab:verbalized_logit_micro}
\end{table}

\tikz[baseline=(title.base)]{
  \node (title) [
    fill=gray!10, text=blue!60!black, font=\bfseries\itshape,
    inner xsep=4pt, inner ysep=2pt,
    drop shadow={shadow xshift=0pt, shadow yshift=-0.5pt, fill=gray!50}
  ] {Verbalized versus Logit-Based Weights.};
}\label{sec:verbalization}
\emph{How does the choice of confidence signal affect program predictions?} Verbalized confidences and logit-derived probabilities provide different ways to parameterize reasoning \citep{kadavath2022languagemodelsmostlyknow, xiong2023can}. Holding the Bayesian program’s reasoning structure fixed, we independently vary the sources of step weights and answer priors between $\theta_{\mathrm{verb}}$ and $\theta_{\mathrm{logit}}$. This isolates their effects on predictions within a shared framework of exact probabilistic inference.

Table~\ref{tab:verbalized_logit_micro} compares the four combinations of step-weight and answer-prior sources (full results in Appendix Table~\ref{tab:verbalized_logit_comparison}). \textbf{Verbalized answer priors yield the highest aggregate accuracy across all three models}, while changing the step-weight source has a smaller effect. Moreover, \textbf{logit-based priors often concentrate predictions on a single answer label} on binary tasks; verbalized priors better track the gold answer distribution (see details in Appendix Figure~\ref{fig:variant-letter-bias}). Together, these results show how \emph{controlled program reweighting can identify which confidence signals drive predictive performance and label bias.}

\tikz[baseline=(title.base)]{
  \node (title) [
    fill=gray!10, text=blue!60!black, font=\bfseries\itshape,
    inner xsep=4pt, inner ysep=2pt,
    drop shadow={shadow xshift=0pt, shadow yshift=-0.5pt, fill=gray!50}
  ] {Cross-model Trace Reuse.};
}\label{sec:crossmodel}
\emph{Can one model reuse another model’s reasoning traces?} This question is relevant to CoT distillation \citep{magister-etal-2023-teaching, chen-etal-2025-unveiling-key} and on-policy distillation \citep{agarwal2024onpolicy, zhao2026selfdistilledreasoneronpolicyselfdistillation}, where traces provide training or supervision signals. \lang{} offers an inference-time probe by separating trace generation from scoring. Using the pure-logit Bayesian variant, we hold a source model $S$’s trace fixed (e.g., one produced by gpt-4o), recompute its weights from a target model $T$’s teacher-forced probabilities on the same text (e.g., llama or qwen), and rerun exact inference. This isolates the effect of changing the scoring model while preserving the reasoning structure, testing whether a CoT can serve as a reusable reasoning artifact across models.

\begin{table}[t]
\caption{Cross-model teacher-forcing results (\%). Baseline report each model evaluated on its own generated CoTs. Cross-model $T$ on $S$ denotes target model $T$ scoring source model $S$'s CoTs. Micro Mean denotes dataset-size-weighted average accuracy across tasks. }
\vspace{5pt}
\centering
\scalebox{0.8}{
\begin{tabular}{lccccccc}
\toprule
 & \multicolumn{3}{c}{\textbf{Self CoTs}} 
 & \multicolumn{4}{c}{\textbf{Cross-model TF}} \\
\cmidrule(lr){2-4} \cmidrule(lr){5-8}
\textbf{Task} 
& GPT & Qwen (Q) & Llama (L) 
& L on Q & L on GPT & Q on GPT & Q on L \\
\midrule
BoolQ & 89.67 & 69.45 & 90.77 & 90.55 & 90.55 & 69.01 & 69.01 \\
StrategyQA & 70.71 & 45.66 & 67.63 & 68.02 & 67.63 & 45.66 & 45.66 \\
Date & 74.71 & 51.18 & 62.35 & 47.06 & 68.82 & 74.71 & 61.18 \\
Geometry & 38.36 & 25.34 & 27.40 & 30.14 & 29.45 & 30.82 & 33.56 \\
Salient & 64.89 & 38.17 & 64.12 & 29.77 & 61.07 & 64.89 & 63.36 \\
\midrule
\textbf{Micro Mean} 
& \textbf{73.40} & \textbf{51.16} & \textbf{69.95} 
& \textbf{65.31} & \textbf{70.58} & \textbf{56.86} & \textbf{55.38} \\
\bottomrule \end{tabular}}
\label{tab:cross_model_tf}
\end{table}

Table~\ref{tab:cross_model_tf} shows reuse in both directions. \textbf{Weaker models can benefit from stronger-model traces}: for example, Qwen gains 5.7 percentage points when scoring GPT-4o traces and 4.2 points when scoring Llama traces, relative to scoring its own traces. \textbf{Stronger models can also extract signal from weaker-model traces}: Llama achieves $65.3\%$ on Qwen’s traces, compared with Qwen’s own $51.2\%$, although this remains below Llama’s performance on its own traces. These results \emph{support treating CoTs as reusable reasoning artifacts whose utility depends on both their source and the model that scores them.} These results and the programming framework also suggest new directions for distillation and data selection: \emph{step-level scores and sensitivities could help to more effectively identify which traces—and which individual steps—provide useful supervision for a target model.}

\tikz[baseline=(title.base)]{
  \node (title) [
    fill=gray!10, text=blue!60!black, font=\bfseries\itshape,
    inner xsep=4pt, inner ysep=2pt,
    drop shadow={shadow xshift=0pt, shadow yshift=-0.5pt, fill=gray!50}
  ] {Interpretability and Sensitivity Analysis.};
}\label{sec:sensitivity}
\emph{Which reasoning steps is a prediction most sensitive to?} \lang{} answers this through gradients of the final answer marginal with respect to step weights. The Bayesian program analyzes candidate-answer chains jointly, exposing how changes to supporting and opposing evidence affect its prediction. Appendix Figure~\ref{fig:interpretability} illustrates the parsed multi-answer trace (A), its weights under different scoring models (B), and the resulting sensitivity profiles (C). These provide step-level signals for inspecting program behavior and potentially guiding supervision or distillation.

\paragraph{Different models yield different sensitivities over the same multi-answer CoT.}
In the illustrative \textsc{StrategyQA-0503} example, we hold
the CoT fixed and compare gradients of $P(\mathrm{yes})$.
Within the yes-supporting chain, GPT-4o is most sensitive to
P2 ($+0.108$), whereas Qwen-2.5-7B-Instruct and
Llama-3.3-70B-Instruct are most sensitive to P3
($+0.149$ and $+0.156$, respectively).
Within the no-supporting chain, GPT-4o is most sensitive to
P6 ($-0.215$), while Qwen and Llama peak at P8
($-0.121$ and $-0.243$, respectively). By analyzing both answer chains within
one Bayesian program, we can identify which supporting and
opposing steps the final prediction is most sensitive to. Importantly: \emph{these sensitivities show how the same CoT can support different program-level explanations of a prediction, depending on the model used to score its steps.}

\section{Conclusion}
We introduced \lang{}, a probabilistic programming language for representing CoT traces and reasoning over them through exact, differentiable inference. By separating program design from inference queries, the framework makes modeling assumptions explicit and connects different uses of CoT within a shared semantics. This perspective recovers standard likelihood computations, exposes their limitations, and yields new likelihood bounds. Our case studies demonstrate how it supports both deriving reasoning strategies and testing their robustness, reusability, and step-level sensitivities.

These programs remain simplified proxies for LLM computations, but make reasoning procedures explicit, testable, and amenable to principled refinement. We see \lang{} as a first step toward a broader language-design agenda for LLM reasoning, in which such formal models support both the development of new reasoning strategies and systematic analysis of their behavior. Future work could use program-level feedback and sensitivity signals to better guide supervision and data selection for learning, while extending the language with tool calls, iteration, and richer state and memory constructs to model more complex reasoning processes.

\section*{Acknowledgments}
Yu Feng was supported in part by ONR contracts N00014-23-1-2364 and N00014-23-1-2417 and NSF grant IIS-2135581. This work was also funded in part by the DARPA CLARA program under Agreement No. HR0011269E224, and gifts from Cisco Research, Qualcomm, and Amazon. {We acknowledge that both \texttt{claude} and \texttt{chatgpt} were used throughout the project to help with limited parts of the implementation of \lang{} and the corresponding experiments, to review and improve the writing/latex illustrations and provide feedback and help on the technical results. The authors made all decisions about the scientific content of the paper and the writing, and remain responsible for any mistakes.}

%% file: final_content/7_limitations.tex

%% file: final_content/appendix.tex
\section{Limitations and Future Work}

Our approach has the following limitations. \lang{} depends on reliably parsing reasoning steps and dependencies from model outputs, and its programs remain simplified proxies: exact inference within a program does not establish that it faithfully captures the LLM’s reasoning or that its weights measure step correctness. Differentiable aggregation introduces additional modeling choices, while exact inference may become expensive as program structure grows.

Our case studies establish feasibility across selected models and tasks rather than broad empirical superiority. Bayesian multi-answer CoT sometimes sacrifices accuracy, and its robustness margins are local, first-order estimates sensitive to the chosen parameterization; they do not certify robustness to textual or semantic changes. Cross-model reuse and sensitivity analyses suggest directions for distillation and supervision, but we do not evaluate their training benefits.

\label{appendix:limitation}
\section{Extended Related Work}
\label{appendix:related_work}

\textbf{CoT and Variants }Our work takes inspiration from the literature on CoT and its variants that couple CoT with advanced search techniques \citep{yao2023tree,mo2024tree, besta2024graph, bi2024forest, yang2024buffer}, external tools \citep{ye2023satlm, gao2023pal, wu2025chain} and other forms of test-time scaling \citep{khot2022decomposed, wang2022self, feng2024bird, cheng2026analytica}. In contrast, our work focuses not on a specific inference strategy but on a general formalism for CoT. As such, our work is closest to \citet{dohan2022language}, who propose a related graphical model view of CoT; however, their work is primarily conceptual, whereas we define an explicit language for CoT with a formal semantics and use it to derive new formal and empirical results. We also follow other work such as \citet{beurer2023prompting, quan-etal-2024-verification, feng2026vericot} that attempts to ground LLM inference in programming. 

\textbf{Probabilistic and Differential Programming}
Our technical framework draws on probabilistic programming \citep{pfeffer2010practical, gordon2014probabilistic, katoen2015understanding, van2018introduction}, statistical relational learning \citep{raedt2016statistical}, and differentiable programming \citep{blondel2024elements}. We build our approach and language most directly on discrete probabilistic programming \citep{holtzen2020scaling, saad2021sppl}, where programs define distributions over finite executions via random choices, branching, conditioning, and return values. Exact inference in this setting can be performed by reducing probabilistic queries to weighted model counting over compiled logical representations \citep{chavira2008probabilistic,darwiche2002knowledge}. As such, our focus on exact inference differs from other approaches that mix probabilistic programming with approximate inference and LLMs such as \citet{wong2023word, lew2023sequential}. 

While we use imperative-style program representations, our work work takes inspiration from probabilistic logic programming and other declarative-style approaches to probabilistic programming \citep{de2007problog, dries2015problog2, manhaeve2018deepproblog, li2023scallop, cozman2020joy}. Indeed, we note that the Boolean nature of our programs and our program encoding in Figure~\ref{fig:bool_encoding} operationalizes a Clark-style completion semantics \citep{clark1977negation}, however our language differs in having more complex differentiable operators. 

\textbf{Tractable Probabilistic Modeling for LLMs} Finally, our work takes inspiration from work on using tractable probabilistic models for LLM modeling problems \citep{ahmed2024controllable,zhang2023tractable,liu2025tractable, yidou2025trace, garg2026probabilistic}, and other approaches involving tractable neuro-symbolic inference \citep{xu2018semantic, ahmed2022semantic, richardson2024understanding, calanzone2024logically}.  In contrast to this work, much of which centers around constrained decoding problems, we focus on applications of probabilistic modeling of CoT.

\section{Syntax of \lang{} and Compilation to Weighted Boolean Formula}\label{app:compilation}

\newcommand{\M}[1]{\ensuremath{#1}}
\newcommand{\E}[1]{\mathop{\mathbb{E}}\!\left[#1\right]}
\newcommand{\N}{\M{\mathbb{N}}}
\newcommand{\R}{\M{\mathbb{R}}}
\newcommand{\Q}{\M{\mathbb{Q}}}
\newcommand{\denote}[1]{\left\llbracket #1 \right\rrbracket}
\newcommand{\denotef}[2]{\denote{#1}\hspace{-.2em}\left(#2\right)}
\newcommand{\zop}[1]{\operatorname{#1}}
\newcommand{\uop}[2]{\operatorname{#1}\ #2}
\newcommand{\bop}[3]{\operatorname{#1}\ #2\ #3}
\newcommand{\trop}[4]{\operatorname{#1}\ #2\ #3\ #4}
\newcommand{\qop}[5]{\operatorname{#1}\ #2\ #3\ #4\ #5}

\newcommand{\kind}[1]{\textit{#1}}
\newcommand{\defkind}[4]{
  \kind{#1} \qquad & #2 & #3\quad & #4 \\
}
\newcommand{\defkindnobr}[4]{
  \kind{#1} \qquad & #2 & #3\quad & #4
}
\newcommand{\assign}{::=}
\newcommand{\variantor}{\mid}
\newcommand{\mapt}[2]{#1 \rightharpoonup #2}

\newcommand{\etna}{\textsc{Etna}\xspace}
\newcommand{\rocq}{\textsc{Rocq}\xspace}

\newcommand{\letin}[2]{\mathrm{let\ }#1 = #2\mathrm{\ in}}
\newcommand{\letinrec}[2]{\mathrm{let\ rec\ }#1 = #2\mathrm{\ in}}
\newcommand{\bindin}[2]{\mathrm{bind\ }#1 \leftarrow #2\ \mathrm{in\ }}
\newcommand{\symweight}{\theta}
\newcommand{\dif}[3]{\mathtt{if\ }#1\mathtt{\ then\ }#2\mathtt{\ else\ }#3}

\newcommand{\qccalc}{\M{\mathcal{QC}}\xspace}
\newcommand{\qcty}{\M{\tau}}
\newcommand{\qcexpr}{\M{e}}
\newcommand{\qcwt}{\M{w}}
\newcommand{\dice}{\textsc{Dice}\xspace}
\newcommand{\ld}{\textsc{Loaded Dice}\xspace}

\begin{figure*}[t]
	\begin{align*}
		\defkind{Values}{\mathit{v}}{\assign}{
			\texttt{T}
			\variantor \texttt{F}
            \variantor x
        }
		\defkind{Boolean Expressions}{\mathit{b}}{\assign}{
			\mathit{v} \variantor \mathit{v} \vee \mathit{b} \variantor \mathit{v} \wedge \mathit{b} \variantor \neg \mathit{b}
		}
		\defkind{Statements}{s}{\assign}{
			x =\sim \decision(\theta)
            }
        \defkind{}{}{\variantor}{
            x_1, \ldots x_n =\sim \categorical(\theta_1, \theta_2, \ldots, \theta_n)}
        \defkind{}{}{\variantor}{
            x =\sim \factor(f_m(\theta_1, \ldots, \theta_m))
            \variantor \observe(\mathit{b})}
        \defkind{}{}{\variantor}{
            \dif{b}{p}{p}
            \variantor \mathtt{\textbf{\textcolor{pythonGreen}{return}}\ } t
            \variantor \mathtt{\textbf{\textcolor{pythonGreen}{raise}}\ } t
		}
    \defkind{Program}{p}{\assign}{
      s \variantor s;p %
    }
	\end{align*}%
	\caption{
    The syntax of \lang{}. The metavariable $x$ ranges over variable names, $\theta$ ranges over real numbers in the range $[0, 1]$, $t$ ranges over strings and \(f_m\) ranges over differentiable functions \([0, 1]^m \rightarrow [0, 1]\)  
	}\label{fig:syntax}
\end{figure*}
\begin{figure*}[h]
\[\Gamma, \Sigma \vdash x =\sim \decision(\theta) \rightsquigarrow (\{x : \theta, \neg x : 1 - \theta\}, \emptyset, \texttt{true})\]

\begin{align*}
\frac{\displaystyle\sum_{i=1}^n \theta_i = 1}
{\begin{array}{@{}l@{}}
\Gamma, \Sigma \vdash x_1, \ldots, x_n \sim \categorical(\theta_1, \ldots, \theta_n) \\
\multicolumn{1}{@{}r@{}}{\rightsquigarrow \left(\{x_1 : \theta_1, \ldots, x_n : \theta_n, \neg x_1 : 1, \ldots, \neg x_n : 1\},\ \emptyset,\ \texttt{\textbf{exact\_one}}(x_1, \ldots, x_n)\right)}
\end{array}}
\end{align*}

\[\Gamma, \Sigma \vdash x =\sim \factor(f_m(\theta_1, \ldots \theta_m)) \rightsquigarrow (\{x : f_m(\theta_1, \ldots \theta_m), \neg x : 1 - f_m(\theta_1, \ldots \theta_m)\}, \emptyset, \texttt{true})\]

\begin{align*}
\frac{\exists x \;\; (t, x) \in \Sigma}{\Gamma, \Sigma \vdash \mathtt{\textbf{\textcolor{pythonGreen}{return}}\ } t \rightsquigarrow (\emptyset, \{(t, x) : \texttt{true}\}, \texttt{true})}
\quad \qquad
\frac{\nexists\ x \;\; (t, x) \in \Sigma \;\;\;\;\;\;\texttt{fresh\ } x}{\Gamma, \Sigma \vdash \mathtt{\textbf{\textcolor{pythonGreen}{return}}\ } t \rightsquigarrow (\emptyset, \{(t, x) : \texttt{true}\}, \texttt{true})}
\end{align*}

\begin{align*}
\frac{\exists x \;\; (t, x) \in \Sigma}{\Gamma, \Sigma \vdash \mathtt{\textbf{\textcolor{pythonGreen}{raise}}\ } t \rightsquigarrow (\emptyset, \{(t, x) : \texttt{true}\}, \texttt{true})}
\quad \qquad
\frac{\nexists\ x \;\; (t, x) \in \Sigma \;\;\;\;\;\;\texttt{fresh\ } x}{\Gamma, \Sigma \vdash \mathtt{\textbf{\textcolor{pythonGreen}{raise}}\ } t \rightsquigarrow (\emptyset, \{(t, x) : \texttt{true}\}, \texttt{true})}
\end{align*}

\[\frac{\Gamma, \Sigma \vDash b}{\Gamma, \Sigma \vdash \observe(\mathit{b}) \rightsquigarrow (\emptyset, \emptyset, \mathit{b})}\]

\[\frac{\Gamma \vDash b \;\;\;\;\;\; \Gamma, \Sigma \vdash p_1 \rightsquigarrow (w_1, g_1, e_1) \;\;\;\;\;\; \Gamma, \Sigma \cup \dom(g_1) \vdash p_2 \rightsquigarrow (w_2, g_2, e_2)}{\Gamma, \Sigma \vdash \dif{b}{p_1}{p_2} \rightsquigarrow (w_1 \cup w_2, (b \wedge g_1) \sqcup (\neg b \wedge g_2), e_1 \wedge e_2)}\]

\[\frac{\Gamma, \Sigma \vdash s \rightsquigarrow (w_1, g_1, e_1) \;\;\;\;\;\; \Gamma \cup \dom(w_1), \Sigma \cup \dom(g_1) \vdash p \rightsquigarrow (w_2, g_2, e_2)}{\Gamma, \Sigma \vdash s; p \rightsquigarrow (w_1 \cup w_2, g_1 \sqcup g_2, e_1 \wedge e_2) }\]
\caption{Compilation of \lang{} programs to weighted Boolean formulas.}\label{fig:compile}
\end{figure*}

\Cref{fig:syntax} provides the formal syntax of \lang{} and \Cref{fig:compile} provides the formal compilation rules to weighted Boolean formulae.
To perform inference over the chain-of-thought programs represented by \lang{}, given a set of defined variables, we compile it to a weighted Boolean formula. 
Formally, the compilation judgement for \lang{} programs have the form \(\Gamma, \Sigma \vdash p \rightsquigarrow (w, g, e)\).
Here, \(\Gamma\) refers to a set of variables, \(\Sigma\) refers to a mapping from strings to variables, weights \(w\) refers to a mapping from variables to probabilities, guards \(g\) refers to a mapping from tuples of string and deterministic variables to Boolean formulae, evidence \(e\) refers to a Boolean formulae on which the probability distribution is to be conditioned. These compilation rules closely follow the rules provided in existing work for compiling discrete PPLs to weighted Boolean formulae~\citep{holtzen2019symbolicexactinferencediscrete}. In fact, it is simpler for \lang{} as it assumes that all variables are assigned distributions only once and all observations are global.

Before we describe the compilation judgement, we first define few helper functions. 
\begin{itemize}
\item For a mapping \(w\), we define its domain \(\mathit{dom}(w) := \{v \mid \exists \theta \; (v, \theta) \in w\}\). 
\item Given Boolean variables, \(x_1, x_2, \ldots x_n\), we define the constraint of exactly one of them being true as \(\mathtt{exact\_one}(x_1, x_2, \ldots x_n)\)
\begin{align*}
&\mathtt{exact\_one}(x_1, x_2, \ldots x_n) \\
&:= \begin{cases}
    x_1 & n = 1 \\
    (x_1 \wedge \bigwedge_{i=2}^{n} \neg x_i) \\
    \vee (\neg x_1 \wedge \mathtt{exact\_one}(x_2, \ldots x_n)) & n \neq 1
\end{cases}
\end{align*}
\item If for all variables \(x\) occurring in a Boolean formula \(b\), \(x \in \Gamma\), then we say that \(b\) is well defined in the context \(\Gamma\), i.e.\ \(\Gamma \vDash b\).
\item Given a mapping \(g\) from variables to Boolean formulas, and a Boolean formula \(b\), the conjunction \(b \wedge g \defeq \{((t, x), b \wedge f) \mid ((t, x), f) \in g\}\).

\item Given two mappings \(g_1\) and \(g_2\), their union is defined as 
\begin{align*}
  &(g_1 \sqcup g_2)((t, x)) := \\
  &
  \begin{cases}
    g_1((t, x)) \vee g_2((t, x)) & (t, x) \in \dom(g_1) \cap \dom(g_2),\\
    g_1((t, x))             & (t, x) \in \dom(g_1) \setminus \dom(g_2),\\
    g_2((t, x))             & (t, x) \in \dom(g_2) \setminus \dom(g_1).
  \end{cases}
\end{align*}
\item The construct \texttt{fresh\ }\(x\) retrieves a fresh variable name \(x\).
 \end{itemize}


Now with the compilation rules, if \(\emptyset, \emptyset \vdash p \rightsquigarrow (w, g, e)\), then \(\nu_{\neg\text{dec}} = \dom(g)\), \textit{guards}$(v) = g(v)$.

\section{Formal Results}
\label{appendix:proofs}

\cotlikelihood*
\begin{proof}
Let the following formula be the guard formula for reaching answer $a_{1}$: 
$$
G_1=\bigwedge_{j=1}^{n_1}\mathsf{P}_{1,j}
$$
which is satisfied exactly when \lstinline[language=problang,mathescape,basicstyle=\fontfamily{cmtt}\normalsize]{ ValueError} is not encountered. Hence, under 
the semantics of the \lstinline[language=problang,mathescape,basicstyle=\fontfamily{cmtt}\normalsize]{Flip} we have:
\begin{align*}
\mathbb{P}_{\formula_a}
    (\neg\exception{ValueError};\theta) =
\mathbb{P}_{\formula_a}(G_1;\theta) 
=
\prod_{j=1}^{n_1}\theta_{1,j}.
\end{align*}
Substituting the assumed model conditionals and applying the chain rule then yields
\begin{align*}
\prod_{j=1}^{n_1}\theta_{1,j}
=
\prod_{j=1}^{n_1}
\mathbb{P}_{\mathcal{M}}
    (s_{1,j}\mid s_{1,<j},Q) 
=
\mathbb{P}_{\mathcal{M}}
    (s_{1,1},\ldots,s_{1,n_1}\mid Q) 
=
\mathbb{P}_{\mathcal{M}}
    (\mathbf{T}^{a_1}\mid Q).
\end{align*}
which establishes the correspondence. 
\end{proof}

\multitracelikelihood*
\begin{proof}
As above, under the LM likelihood parameterization, the chain rule gives,
for each trace $i$,
$
\prod_{j=1}^{n_i}\theta_{i,j}
=
\mathbb{P}_{\mathcal M}(\mathbf{T}^{a_i}\mid Q).
$

\textbf{(i, noisy-or).}
In $\formula_a$, let
$G_i=\bigwedge_{j=1}^{n_i}\mathsf{P}_{i,j}$
be the success condition for trace $i$.
The program avoids \exception{ValueError} exactly when
at least one $G_i$ holds.
Since these guards involve disjoint sets of independent
decision variables, they are independent. Hence
\begin{align*}
\mathbb{P}_{\formula_a}
(\neg\exception{ValueError};\theta)
=
\mathbb{P}_{\formula_a}
\left(\bigvee_{i=1}^{k}G_i;\theta\right) 
&=
1-\prod_{i=1}^{k}
\left(1-\mathbb{P}_{\formula_a}(G_i;\theta)\right) \\
&=
1-\prod_{i=1}^{k}
\left(1-\mathbb{P}_{\mathcal M}
(\mathbf{T}^{a_i}\mid Q)\right).
\end{align*}
The ordering of the branches determines which answer is
returned when several guards hold, but does not affect
the probability of avoiding \exception{ValueError}.

\textbf{(ii, total mass).}
In $\formula_c$, the categorical indicators
$A_1,\ldots,A_k,A_{\neg}$ are mutually exclusive, with
$\mathbb{P}_{\formula_c}(A_i;\theta)
=\prod_{j=1}^{n_i}\theta_{i,j}$.
The assumed mutual exclusivity of the complete LM traces
ensures that these masses sum to at most one, so the
residual mass assigned to $A_{\neg}$ is nonnegative.
The program avoids \exception{ValueError} exactly when
one of $A_1,\ldots,A_k$ holds. Therefore,
\begin{align*}
\mathbb{P}_{\formula_c}
(\neg\exception{ValueError};\theta) =
\mathbb{P}_{\formula_c}
\left(\bigvee_{i=1}^{k}A_i;\theta\right) =
\sum_{i=1}^{k}
\mathbb{P}_{\formula_c}(A_i;\theta) =
\sum_{i=1}^{k}
\mathbb{P}_{\mathcal M}(\mathbf{T}^{a_i}\mid Q).
\end{align*}

\textbf{(iii, latent trace).}
If all $a_i=a$, every non-residual categorical outcome
returns $a$. Consequently,
\[
\mathbb{P}_{\formula_c}(\return{return } \mathsf{a};\theta)
=
\sum_{i=1}^{k}
\mathbb{P}_{\mathcal M}(\mathbf{T}^{a_i}\mid Q).
\]
Writing each complete trace as
$\mathbf{T}^{a_i}=(\mathbf{T}_i,a)$, this sum equals
$\sum_{i=1}^{k}
\mathbb{P}_{\mathcal M}(A=a,\mathbf{T}=\mathbf{T}_i\mid Q)$,
the restriction of the latent-trace marginal
$\mathbb{P}_{\mathrm{CoT}}(a\mid Q)$ to the selected traces.
It therefore gives the claimed finite approximation.
\end{proof}

\likelihoodbounds*
\begin{proof}
We follow the argument of \cite{richardson2026token}. Let $G_d$ be the Boolean condition \texttt{sum(P) >= d}
guarding the return in $\formula_d$.
If at least $d+1$ step variables are true, then at least
$d$ are true. Hence
$G_n\models G_{n-1}\models\cdots\models G_1$.
All programs use the same decision variables and weights,
so their return events are nested. By monotonicity of
probability (see \cite{xu2018semantic}), it follows then that: 
\[
\mathbb{P}_{\formula_{d=1}}
(\return{return } \mathsf{a};\theta)
\geq\cdots\geq
\mathbb{P}_{\formula_{d=n}}
(\return{return } \mathsf{a};\theta).
\]
Finally, $G_n$ requires all $n$ step variables to be true
and is therefore equivalent to their conjunction.
By Proposition~\ref{prop:cotlikelihood},
$\mathbb{P}_{\formula_{d=n}}
(\return{return } \mathsf{a};\theta)
=\mathbb{P}_{\mathcal M}(\mathbf{T}^{a}\mid Q)$,
establishing the result.
\end{proof}

\lengthconfound*
\begin{proof}
 Raw likelihood prefers $t_1$ iff $\ell_1 > \ell_2$. Since $\bar{\ell}_i=\ell_i/n_i$, we have $\ell_i=n_i\bar{\ell}_i$, so this is equivalent to $n_1\bar{\ell}_1 > n_2\bar{\ell}_2.$
 Because log-likelihoods are negative, write $\bar{\ell}_i=-|\bar{\ell}_i|$. Then $-n_1|\bar{\ell}_1| > -n_2|\bar{\ell}_2|.$ Multiplying by -1 then reverses the inequality:
$n_1|\bar{\ell}_1| < n_2|\bar{\ell}_2|.$ Dividing both sides by $n_2|\bar{\ell}_1|>0$ gives
$$
\frac{n_1}{n_2}
<
\frac{|\bar{\ell}_2|}{|\bar{\ell}_1|}.
$$
Therefore 
$$
\ell_1>\ell_2
\quad\Longleftrightarrow\quad
\frac{n_1}{n_2}
<
\frac{|\bar{\ell}_2|}{|\bar{\ell}_1|}.
$$
\end{proof}

\section{Experiment}

\subsection{Configuration axes for the Bayesian multi-answer CoT
framework}

We present configuration axes for the Bayesian multi-answer CoT
framework in Table~\ref{tab:bayesian-cot-config}.

\begin{table}[!htbp]
\centering
\small
\setlength{\tabcolsep}{4pt}
\renewcommand{\arraystretch}{1.2}
\begin{tabularx}{\textwidth}{l p{1.8cm} X}
\toprule
\textbf{Dimension} & \textbf{Options} & \textbf{Description} \\
\midrule
\multicolumn{3}{l}{\textit{Trace elicitation (Fig.~\ref{fig:cot-overview}A)}} \\
\midrule
\texttt{\#calls}
  & \textbf{1}\newline $N$
  & Number of forward LLM calls used to obtain the trace.\newline
    \textbf{1}: a single call argues every candidate.\newline
    $N$: one call per candidate.\\
\midrule
verbal conf.
  & \textbf{enabled}\newline disabled
  & Whether per-step ``(confidence: $X$\%)'' tags and per-candidate ``initial confidence: $X$\%'' tags are parsed from the trace.\newline
    \textbf{enabled}: parsed and used as an alternative source for step weights and the answer prior.\newline
    disabled: not parsed.\\
\midrule
verbal step deps.
  & enabled\newline \textbf{disabled}
  & Whether parsed ``(ref.\ $i,j$)'' premise references are elicited and used.\newline
    enabled: references are parsed; only has effect when \texttt{step\_dependency\_mode}$\neq$\texttt{flat}.\newline
    \textbf{disabled}: not elicited.\\

\midrule
\multicolumn{3}{l}{\textit{Program construction (Fig.~\ref{fig:cot-overview}B)}} \\
\midrule
\texttt{answer\_aggregation\_fn}
  & c\newline p\newline \textbf{cal}\newline mean\newline max\newline min
  & Per-candidate prior \texttt{Flip} attribute fed into \texttt{Mixture}.\newline
    c: verbalized ``initial confidence: $X$\%'' only.\newline
    p: token logprobs of "correct" vs. "incorrect" from a single judgment call over all options. \newline
    \textbf{cal}: calibrated combination of the verbalized and logit slots.\newline
    mean/max/min: arithmetic combination of the two slots.\newline
    If neither slot is populated, the prior reduces to uniform $1/N$.\\
\midrule
\texttt{statement\_aggregation\_fn}
  & c\newline p\newline \textbf{mean}\newline max\newline min\newline pool
  & Per-step \texttt{Flip} attribute used inside the pool.\newline
    c: verbalized ``(confidence: $X$\%)'' only.\newline
    p: token logprob only.\newline
    \textbf{mean}/max/min: arithmetic combination of the verbalized-confidence and token-logprob slots.\newline
    pool: \texttt{LogitPool} of the two slots.\\
\midrule
\texttt{pool\_mode}
  & \textbf{logitpool}
  & How per-step factors are combined into one evidence factor per candidate.\newline
    \textbf{logitpool}: unweighted logit average.\\
    
\midrule
\texttt{step\_dependency\_mode}
  & \textbf{flat}\newline gated
  & How per-step \texttt{Flip}s condition on each other.\newline
    \textbf{flat}: independent within a candidate.\newline
    gated: every \texttt{Flip} conditions on the conjunction of its referenced steps.\\
\midrule
alt.\ probs
  & \textbf{disabled}\newline single\newline multi-model
  & Optional secondary probability slot on each \texttt{Flip}, populated from a different probability source than the primary slot.\newline
    \textbf{disabled}: only one slot is used.\newline
    single: cross-model logits from one alternate LM.\newline
    multi-model: averaged across multiple LMs.\\
\bottomrule
\end{tabularx}
\vspace{0.5cm}
\caption{Configuration axes for the Bayesian multi-answer CoT
framework. Trace-elicitation rows control how the LLM produces the
raw text and which auxiliary annotations are extracted from it;
program-construction rows control how the parsed pieces are
assembled into the probabilistic program. Defaults are bolded;
unless noted otherwise, all reported numbers use these defaults
(\texttt{\#calls{=}1}, \texttt{answer\_aggregation\_fn{=}cal},
\texttt{statement\_aggregation\_fn{=}mean},
\texttt{pool\_mode{=}logitpool},
\texttt{step\_dependency\_mode{=}flat}).}
\label{tab:bayesian-cot-config}
\end{table}

\subsection{Data Statistics}
\label{appendix:data}

We present data statistics in Table~\ref{tab:datasets}.

\begin{table}[h]
\centering
\renewcommand{\arraystretch}{1.25}
\setlength{\tabcolsep}{4pt}
\begin{tabularx}{\textwidth}{@{}p{2.4cm} p{1.5cm} p{0.75cm} p{0.75cm} p{1.6cm} X@{}}
\toprule
\textbf{Dataset} & \textbf{Format} & \textbf{Val} & \textbf{Test} & \textbf{License} & \textbf{Description} \\
\midrule
\textbf{BoolQ}
  & Binary  & 200 & 500 & CC BY-SA 3.0
  & Reading-comprehension yes/no questions over short passages. We sample 200 validation and 500 test examples from the BoolQ validation split. Source: \href{https://huggingface.co/datasets/google/boolq}{huggingface.co/datasets/google/boolq}. \\

\textbf{StrategyQA}
  & Binary  & 200 & 687 & MIT
  & Open-domain multi-hop yes/no questions whose answers compose implicit commonsense facts. We use the full ChilleD/StrategyQA test split for evaluation and a 200-example subsample for validation. Source: \href{https://huggingface.co/datasets/ChilleD/StrategyQA}{huggingface.co/datasets/ChilleD/StrategyQA}. \\

\textbf{Date Understanding}
  & MCQ (6) & 50  & 200 & MIT
  & BIG-Bench Hard task. Date arithmetic / calendar reasoning over short prompts; the model picks among six candidate dates. Source: \href{https://github.com/suzgunmirac/BIG-Bench-Hard}{BIG-Bench-Hard}. \\

\textbf{Geometric Shapes}
  & MCQ (11) & 50 & 200 & MIT
  & BIG-Bench Hard task. Given an SVG-style path, choose the resulting shape from eleven options. Source: \href{https://github.com/suzgunmirac/BIG-Bench-Hard}{BIG-Bench-Hard}. \\

\textbf{Salient Translation Error Detection}
  & MCQ (6) & 50 & 200 & MIT
  & BIG-Bench Hard task. Identify the type of translation error among six labels: modifiers, numerical values, named entities, negation, facts, and dropped content. Source: \href{https://github.com/suzgunmirac/BIG-Bench-Hard}{BIG-Bench-Hard}. \\
\bottomrule
\end{tabularx}
\vspace{0.2cm}
\caption{Dataset statistics, licenses, and descriptions. Val splits are used for variant selection (\S\ref{sec:experiment_setup}); test splits are used for all reported accuracies.}
\label{tab:datasets}
\end{table}

\subsection{Implementation Details}
\label{appendix:setup}
We query Qwen-2.5-7B-Instruct and Llama-3.3-70B-Instruct using the Together API, and GPT-4o using the OpenAI API. For cross-model teacher-forcing analysis, we run inference with vLLM on a node with eight NVIDIA A6000 48GB GPUs.

\subsection{Per-Task Direct-Answer Accuracy}
\label{sec:direct_baseline}

We evaluate how \lang{} supports different CoT prompting strategies and compare their predictive performance with commonly used prompting methods across five tasks and three models (Table~\ref{tab:direct_baseline_full}). We instantiate two strategies within \lang{}: \textbf{standard CoT prompting}, which generates a single reasoning chain represented by the \textbf{Likelihood} program, and \textbf{multi-answer CoT prompting}, which generates reasoning for each candidate answer represented by the \textbf{Bayesian} program. Both programs select the answer with the largest marginal computed through; the Bayesian program additionally incorporates an answer prior parsed from the trace.\footnote{Unless otherwise specified, we use
\texttt{\#calls=1},
\texttt{pool\_mode=logitpool},
\texttt{answer\_aggregation\_fn=cal},
\texttt{statement\_aggregation\_fn=mean}, and
\texttt{step\_dependency\_mode=flat}.}

For comparison, we evaluate four prompting baselines: \textbf{Direct}, zero-shot answering without intermediate reasoning; \textbf{CoT}, a single reasoning chain followed by answer extraction~\citep{wei2022chain}; \textbf{Combined CoT}, one rollout that considers all candidate answers before producing a final answer; and \textbf{Tree-of-Thoughts}, branched search with self-evaluation over intermediate states~\citep{yao2023tree}.

Table~\ref{tab:direct_baseline_full} reports per-task accuracy (\%) for
the four prompting baselines and our two probabilistic-program variants
across the five evaluation tasks and three models. The Bayesian probabilistic programs have an average accuracy gap of 4.3\% relative to commonly used baselines, but provide explicit analytical structure for examining how reasoning, answer priors, and their aggregation shape the final prediction.

The Bayesian variant performs best on several binary or lower-choice
settings, including Qwen on BoolQ and Salient Translation and GPT-4o on
BoolQ, but is weaker on some multiple-choice tasks where the answer prior
has larger influence. 


To further demonstrate the diagnostic value of the explicit program structure, we analyze cases across all datasets in which plain CoT is correct but the Bayesian program is wrong, using Claude Opus 5 as an LLM judge. Within the program, the prediction is computed solely from the declared answer prior and parsed CoT evidence, making the program-level inference path fully inspectable. We identify two major, non-exhaustive failure modes:
\begin{itemize}
    \item Incorrect elicited evidence: the multi-answer chains provide stronger evidence for an incorrect candidate, causing the program to assign it the highest posterior while revealing that the error originates in the elicited reasoning.
    \item Correct evidence overridden by the prior: the CoT evidence favors the gold answer, but not enough to overcome the prior, leaving the incorrect candidate with a posterior advantage of at most 5\%.

\end{itemize}

\begin{table}[h]
\centering
\small
\setlength{\tabcolsep}{4pt}
\scalebox{0.82}{
\begin{tabular}{lcccccc}
\toprule
\textbf{Task}
& \textbf{Direct}
& \textbf{CoT}
& \textbf{Combined CoT}
& \textbf{Tree-of-Thoughts}
& \textbf{Likelihood}
& \textbf{Bayesian} \\
\midrule
\multicolumn{7}{c}{\textbf{Qwen-2.5-7B-Instruct}} \\
\midrule
BoolQ              & 78.60 & 77.40 & 27.80 & 56.40 & 73.00 & 83.94 \\
StrategyQA         & 62.01 & 72.49 & 37.41 & 23.87 & 71.18 & 66.12 \\
Date Understanding & 63.50 & 67.50 & 55.00 & 61.50 & 70.50 & 54.70 \\
Geometric Shapes   & 16.50 & 37.00 & 27.50 & 31.00 & 47.50 & 35.59 \\
Salient Translation & 43.00 & 40.00 & 39.50 & 41.00 & 38.00 & 45.79 \\
\textbf{Micro Mean} & \textbf{59.60} & \textbf{65.70} & \textbf{35.81} & \textbf{39.90} & \textbf{65.25} & \textbf{64.62} \\
\midrule

\multicolumn{7}{c}{\textbf{GPT-4o}} \\
\midrule
BoolQ              & 91.40 & 90.80 & 87.80 & 90.40 & 85.00 & 91.80 \\
StrategyQA         & 79.91 & 83.84 & 78.89 & 82.24 & 81.80 & 76.71 \\
Date Understanding & 79.00 & 85.00 & 83.50 & 85.00 & 91.50 & 84.50 \\
Geometric Shapes   & 41.00 & 63.00 & 58.50 & 85.50 & 67.50 & 47.50 \\
Salient Translation & 64.00 & 68.50 & 70.50 & 67.00 & 69.00 & 65.00 \\
\textbf{Micro Mean} & \textbf{76.89} & \textbf{81.87} & \textbf{78.68} & \textbf{83.49} & \textbf{80.75} & \textbf{77.22} \\
\midrule
\multicolumn{7}{c}{\textbf{Llama-3.3-70B-Instruct}} \\
\midrule
BoolQ              & 92.20 & 91.80 & 90.40 & 90.40 & 88.20 & 91.20 \\
StrategyQA         & 76.71 & 83.11 & 78.02 & 82.39 & 80.06 & 72.49 \\
Date Understanding & 75.00 & 88.50 & 85.50 & 87.00 & 90.00 & 82.50 \\
Geometric Shapes   & 34.00 & 62.00 & 60.00 & 58.50 & 48.00 & 44.00 \\
Salient Translation & 65.50 & 71.50 & 76.00 & 69.50 & 69.50 & 67.50 \\
\textbf{Micro Mean} & \textbf{74.82} & \textbf{82.48} & \textbf{80.08} & \textbf{81.03} & \textbf{78.68} & \textbf{75.10} \\
\bottomrule
\end{tabular}}
\vspace{0.5em}
\caption{Per-task and micro-averaged accuracy (\%) across models and
prompting/inference methods.}
\label{tab:direct_baseline_full}
\end{table}

\subsection{Robustness Margin}
\label{appendix:robustness_margin}

\paragraph{Score gap.}
For a binary CoT program with parameter vector $\theta$ (the per-Flip
weights of every step and the answer prior), let $w_{\text{yes}}(\theta)$
and $w_{\text{no}}(\theta)$ be the marginal masses returned by symbolic
inference. The \emph{score gap} is the log-ratio
\begin{equation}
G(\theta) \;=\; \log \frac{w_{\text{yes}}(\theta)}{w_{\text{no}}(\theta)},
\end{equation}
so $\operatorname{sign}(G(\theta))$ is the program's predicted answer.

\paragraph{Robustness margin $\rho(\theta)$.}
We define the (exact) robustness margin as the smallest $L_2$
perturbation of the parameters that flips the prediction:
\begin{equation}
\rho(\theta) \;=\;
\inf_{\theta' \in \mathbb{R}^{d}}
\bigl\| \theta' - \theta \bigr\|_{2}
\quad\text{s.t.}\quad
\operatorname{sign}\!\bigl(G(\theta')\bigr) \;\neq\;
\operatorname{sign}\!\bigl(G(\theta)\bigr).
\end{equation}
Computing the constraint exactly is intractable because $G$ is a
non-linear function of $\theta$ obtained by analytical inference over
the compiled SDD circuit. We therefore use the standard first-order
linearization of $G$ around $\theta$, which gives the closed-form
distance to the decision boundary $\{\theta' : G(\theta') = 0\}$:
\begin{equation}
\rho(\theta) \;\approx\;
\frac{\bigl|\,G(\theta)\,\bigr|}
     {\bigl\|\nabla_{\theta} G(\theta)\bigr\|_{2}}.
\label{eq:rho-approx}
\end{equation}
The numerator is the model's current confidence (margin away from the
decision boundary in log-space), while the denominator is the local
slope of $G$: questions where the prediction is decided by a single
high-leverage Flip have a large gradient norm and therefore a small
$\rho$. The gradient is computed by backpropagating over the program inference computation,
which gives $\partial \log w_{r} / \partial \theta_i$ for every Flip
parameter $\theta_i$ and every return value $r \in \{\text{yes},
\text{no}\}$; we obtain $\nabla G$ as the elementwise difference.

\paragraph{Normalized margin $\rho_{\text{norm}}$.}
$\rho(\theta)$ has units of $L_2$ distance in parameter space and so is
not directly comparable across questions whose programs have different
numbers of Flips (and hence different dimension $n = \dim \theta$). We
therefore normalize by $\sqrt{n}$:
\begin{equation}
\rho_{\text{norm}}(\theta) \;=\;
\frac{\rho(\theta)}{\sqrt{n}}
\;=\;
\frac{\bigl|\,G(\theta)\,\bigr|}
     {\sqrt{n}\,\bigl\|\nabla_{\theta} G(\theta)\bigr\|_{2}},
\label{eq:rho-norm}
\end{equation}
i.e.\ the root-mean-square perturbation per parameter dimension. This
makes margins comparable across questions whose programs have different
numbers of Flips: a question with $\rho_{\text{norm}}=0.1$ flips under
an average perturbation of $0.1$ per coordinate, regardless of how many
coordinates there are.

\subsection{Robustness Margins as Confidence Signals}
\label{app:rho_norm_confidence}
\begin{figure}[h]
\centering
\includegraphics[width=\linewidth]{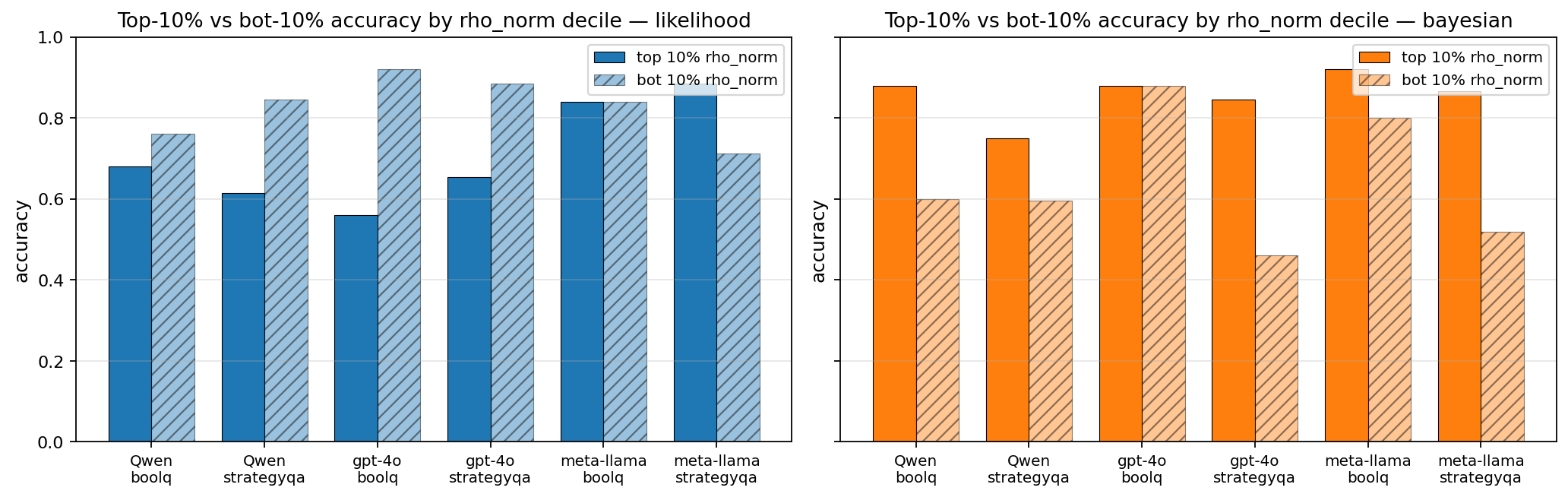}
\caption{Accuracy of the top-$10\%$ vs.\ bottom-$10\%$ $\rho_{\text{norm}}$
deciles per model $\times$ task. \textbf{Left:} likelihood program.
$\rho_{\text{norm}}$ is uncorrelated or anti-correlated with correctness. \textbf{Right:} Bayesian multi-answer program. The high-margin
decile is consistently more accurate, indicating $\rho_{\text{norm}}$ is
a more calibrated confidence signal.}
\label{fig:rho-norm-deciles}
\end{figure}

Fig.~\ref{fig:rho-norm-deciles} show the Accuracy of the top-$10\%$ vs.\ bottom-$10\%$ $\rho_{\text{norm}}$
deciles per model $\times$ task. 

\subsection{Verbalization--Logit Analysis}
\label{app:verbalization_logit}

Table~\ref{tab:verbalized_logit_comparison} reports task-level accuracy for each model and shows that variants using a verbalized answer prior generally outperform logit-prior variants, while changing the step-weight source has a much smaller effect.

\begin{table}[t]
\centering
\scalebox{0.8}{
\begin{tabular}{lcccc}
\toprule
\textbf{Task} & Pure Verbalized & Logit Step + Verb Prior & Verb Step + Logit Prior & Pure Logits \\
\midrule
\multicolumn{5}{c}{\textbf{GPT-4o}} \\
\midrule
BoolQ & 91.65 & \textbf{91.87} & 89.67 & 89.67 \\
StrategyQA & \textbf{75.92} & 75.72 & 70.71 & 70.71 \\
Date Understanding & \textbf{86.47} & 83.53 & 74.71 & 74.71 \\
Geometric Shapes & 47.95 & \textbf{49.32} & 38.36 & 38.36 \\
Salient Translation& 63.36 & 63.36 & \textbf{64.89} & \textbf{64.89} \\

\midrule
\multicolumn{5}{c}{\textbf{Qwen-2.5-7B-Instruct}} \\
\midrule
BoolQ & \textbf{83.96} & 83.74 & 69.23 & 69.45 \\
StrategyQA & \textbf{66.86} & 66.47 & 45.09 & 45.66 \\
Date Understanding & \textbf{58.24} & 52.35 & 51.18 & 51.18 \\
Geometric Shapes & 23.97 & \textbf{37.67} & 25.34 & 25.34 \\
Salient Translation& \textbf{46.56} & 45.04 & 38.17 & 38.17 \\

\midrule
\multicolumn{5}{c}{\textbf{Llama-3.3-70B-Instruct}} \\
\midrule
BoolQ & \textbf{91.43} & 91.21 & 91.21 & 90.77 \\
StrategyQA & \textbf{73.03} & 72.83 & 68.21 & 67.63 \\
Date Understanding & \textbf{82.35} & 80.59 & 62.35 & 62.35 \\
Geometric Shapes & \textbf{47.26} & \textbf{47.26} & 30.14 & 27.40 \\
Salient Translation& 65.65 & \textbf{66.41} & 64.12 & 64.12 \\
\bottomrule
\end{tabular}}

\vspace{0.5em}
\caption{Comparison of answer aggregation strategies across GPT-4o, Qwen-7B, and Llama-70B on five tasks. We report task accuracy (\%) for pure verbalized answers, logit-step aggregation with verbalized priors, verbalized-step aggregation with logit priors, and pure-logit aggregation. The best result for each model-task pair is bolded.}
\label{tab:verbalized_logit_comparison}
\end{table}

\begin{figure}[t]
\centering
\includegraphics[width=\textwidth]{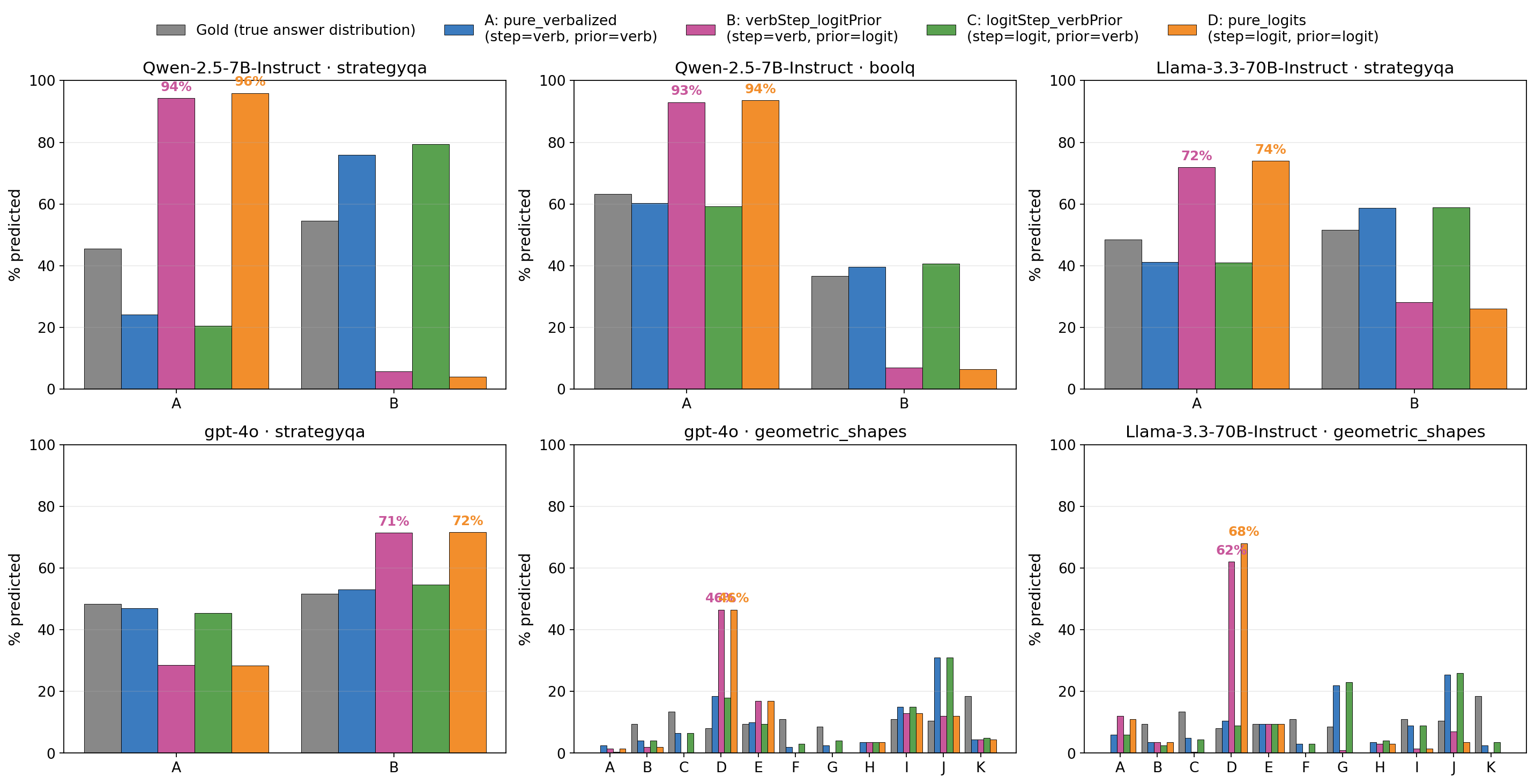}
\caption{
Predicted dataset answer distributions under different step-weight and
answer-prior sources. For each model--task pair, we compare the gold
dataset answer distribution with four Bayesian multi-answer CoT variants.
}
\label{fig:variant-letter-bias}
\end{figure}

Figure~\ref{fig:variant-letter-bias} shows the predicted dataset-level
answer distributions for the four Bayesian multi-answer CoT variants used
in \S\ref{sec:verbalization}. The comparison separates the source
of the step weights from the source of the answer prior. Variants A and C
use verbalized answer priors, while variants B and D use logit-based
answer priors. Across binary tasks, the logit-prior variants often place
most probability mass on a single answer label, whereas the verbalized
prior variants more closely match the empirical gold distribution. 

\subsection{A Qualitative Example of Sensitivity Analysis}
We present a qualitative example of sensitivity analysis in Figure~\ref{fig:interpretability}.

\begingroup
\providecolor{figTenyesfg}{HTML}{2E7D32}\providecolor{figTenyesbg}{HTML}{E8F5E9}
\providecolor{figTennofg}{HTML}{C62828}\providecolor{figTennobg}{HTML}{FFEBEE}
\providecolor{figTenkw}{HTML}{1F5FBF}\providecolor{figTenstr}{HTML}{9A3B12}
\providecolor{figTentup}{HTML}{6A1B9A}\providecolor{figTentupbg}{HTML}{F1E6FA}
\providecolor{figTencm}{HTML}{6B8E23}\providecolor{figTenflipbg}{HTML}{FFF3CD}
\providecolor{figTenpanelbg}{HTML}{FAFAFA}\providecolor{figTenrule}{HTML}{CFCFCF}
\newcommand{\figTenFigstep}[4]{\par\noindent\colorbox{figTen#1bg}{\parbox{\dimexpr\linewidth-2\fboxsep}{%
  \textcolor{white}{\colorbox{figTen#1fg}{\scriptsize\bfseries #2}}\ \scriptsize #3\par\noindent\hfill\mbox{\tiny\textcolor{gray}{#4}}}}\vspace{1.5pt}}
\newcommand{\figTenTup}[1]{{\setlength{\fboxsep}{1pt}\colorbox{figTentupbg}{\textcolor{figTentup}{\ttfamily[#1]}}}}
\newcommand{\figTenPl}[2]{\noindent\hangindent=1.8em\hangafter=1\makebox[1.2em][r]{\tiny\textcolor{gray}{#1}}\ #2\par}
\newcommand{\figTenKw}[1]{\textcolor{figTenkw}{#1}}\newcommand{\figTenSt}[1]{\textcolor{figTenstr}{#1}}\newcommand{\figTenCm}[1]{\textcolor{figTencm}{#1}}
\newcommand{\figTenFl}{\cellcolor{figTenflipbg}}
\newcommand{\figTenPanelbox}[1]{\begin{tcolorbox}[enhanced,colback=figTenpanelbg,colframe=figTenrule,boxrule=0.4pt,arc=2pt,left=4pt,right=4pt,top=3pt,bottom=3pt]#1\end{tcolorbox}}

\begin{figure}[p]
\centering
\begin{minipage}[t]{0.46\textwidth}\vspace{0pt}
\figTenPanelbox{
{\small\bfseries (A) CoT Trace (gpt-4o)}\par\vspace{2pt}
{\tiny\fbox{Settings}\ \fbox{\#calls = 1}\ \fbox{answer prior: logit only}}\par\vspace{3pt}
\fcolorbox{figTenrule}{white}{\parbox{\dimexpr\linewidth-2\fboxsep-2\fboxrule}{\scriptsize\textbf{Query:} Do the James Bond and Doctor Who series have a similarity in format?\\\textbf{Gold:} A (yes)}}\par\vspace{3pt}
{\scriptsize\bfseries\textcolor{figTenyesfg}{For A (yes)}\ \tiny\textcolor{gray}{initial confidence 70\%}}
\figTenFigstep{yes}{s1}{Both James Bond and Doctor Who are long-running series with a significant cultural impact.}{ref. none $\cdot$ 90\%}
\figTenFigstep{yes}{s2}{Both series feature a central character who is often portrayed by different actors over time.}{ref. none $\cdot$ 95\%}
\figTenFigstep{yes}{s3}{The format of both series involves standalone stories or missions, often with a recurring theme or villain.}{ref. none $\cdot$ 85\%}
\figTenFigstep{yes}{s4}{Both series have a mix of action, adventure, and science fiction elements.}{ref. none $\cdot$ 80\%}
\figTenFigstep{yes}{s5}{Based on 1, 2, 3, 4, the answer is: \textbf{A} (yes).}{ref. 1, 2, 3, 4}
\vspace{2pt}{\scriptsize\bfseries\textcolor{figTennofg}{For B (no)}\ \tiny\textcolor{gray}{initial confidence 30\%}}
\figTenFigstep{no}{s6}{James Bond is primarily a film series, while Doctor Who is a television series.}{ref. none $\cdot$ 95\%}
\figTenFigstep{no}{s7}{The narrative structure of James Bond films is typically more linear and self-contained compared to the episodic and often serialized nature of Doctor Who.}{ref. none $\cdot$ 85\%}
\figTenFigstep{no}{s8}{Doctor Who often explores more diverse genres and themes due to its episodic nature, whereas James Bond maintains a consistent spy thriller genre.}{ref. none $\cdot$ 80\%}
\figTenFigstep{no}{s9}{Based on 1, 2, 3, the answer is: \textbf{B} (no).}{ref. 1, 2, 3}
}
\end{minipage}\hfill
\begin{minipage}[t]{0.52\textwidth}\vspace{0pt}
\figTenPanelbox{
{\small\bfseries (B) Program (three scoring models)}\par\vspace{2pt}
{\tiny Tuples: [GPT-4o, Qwen-7B, Llama-70B].\\Teacher-forced probability scores; answer priors use the teacher-forced logit only.}\par\vspace{3pt}
{\fontsize{6.6pt}{8pt}\selectfont\ttfamily
\figTenPl{1}{\figTenCm{\#\# answer priors (logit only)}}
\figTenPl{2}{yes\_A: \figTenKw{bool} =\string~ \figTenKw{Flip}(\figTenSt{"yes"}, \figTenTup{0.62, 0.89, 0.65})}
\figTenPl{3}{no\_A:\ \figTenKw{bool} =\string~ \figTenKw{Flip}(\figTenSt{"no"}, \figTenTup{0.38, 0.11, 0.35})}
\figTenPl{4}{A =\string~ \figTenKw{Categorical}(\figTenSt{"answer"}, \figTenKw{Combine}(yes\_A, no\_A))}
\figTenPl{5}{\figTenCm{\#\# evidence for yes}}
\figTenPl{6}{P1: \figTenKw{bool} =\string~ \figTenKw{Flip}(\figTenSt{"s1"}, \figTenTup{0.70, 0.28, 0.38})}
\figTenPl{7}{P2: \figTenKw{bool} =\string~ \figTenKw{Flip}(\figTenSt{"s2"}, \figTenTup{0.76, 0.34, 0.58})}
\figTenPl{8}{P3: \figTenKw{bool} =\string~ \figTenKw{Flip}(\figTenSt{"s3"}, \figTenTup{0.48, 0.17, 0.82})}
\figTenPl{9}{P4: \figTenKw{bool} =\string~ \figTenKw{Flip}(\figTenSt{"s4"}, \figTenTup{0.72, 0.49, 0.30})}
\figTenPl{10}{yes\_E =\string~ \figTenKw{Factor}(\figTenSt{"yes\_E"}, \figTenKw{LogitPool}(P1, P2, P3, P4))}
\figTenPl{11}{\figTenCm{\#\# evidence for no}}
\figTenPl{12}{P6: \figTenKw{bool} =\string~ \figTenKw{Flip}(\figTenSt{"s6"}, \figTenTup{0.88, 0.58, 0.47})}
\figTenPl{13}{P7: \figTenKw{bool} =\string~ \figTenKw{Flip}(\figTenSt{"s7"}, \figTenTup{0.60, 0.40, 0.43})}
\figTenPl{14}{P8: \figTenKw{bool} =\string~ \figTenKw{Flip}(\figTenSt{"s8"}, \figTenTup{0.59, 0.27, 0.22})}
\figTenPl{15}{no\_E =\string~ \figTenKw{Factor}(\figTenSt{"no\_E"}, \figTenKw{LogitPool}(P6, P7, P8))}
\figTenPl{16}{\figTenCm{\#\# answer/evidence constraint}}
\figTenPl{17}{\figTenKw{observe}((A \figTenKw{and} yes\_E) \figTenKw{or} ((\figTenKw{not} A) \figTenKw{and} no\_E))}
\figTenPl{18}{\figTenKw{if} A:\ \ \ \figTenKw{return} \figTenSt{"yes"}}
\figTenPl{19}{\figTenKw{else}:\ \ \ \figTenKw{return} \figTenSt{"no"}}
}
}
\end{minipage}

\vspace{4pt}
\figTenPanelbox{
{\small\bfseries (C) Step sensitivity $\partial P(\text{yes})/\partial w$}\quad
{\scriptsize Mode: \texttt{teacher\_forcing}, answer prior = logit only. \textbf{Bold} = largest $|\partial P/\partial w|$ per judge within each evidence group.}\par\vspace{3pt}
\centering\scriptsize\setlength{\tabcolsep}{4pt}\renewcommand{\arraystretch}{1.05}
\resizebox{\linewidth}{!}{%
\begin{tabular}{l cccc ccc cc}
\toprule
& \multicolumn{4}{c}{\textit{evidence for ``yes''}} & \multicolumn{3}{c}{\textit{evidence for ``no''}} & \multicolumn{2}{c}{\textit{output}}\\
\cmidrule(lr){2-5}\cmidrule(lr){6-8}\cmidrule(lr){9-10}
judge & P1 & P2 & P3 & P4 & P6 & P7 & P8 & $P(\text{yes})$ & answer\\
\midrule
gpt-4o & \figTenFl$+0.093$ & \figTenFl$\mathbf{+0.108}$ & \figTenFl$+0.079$ & \figTenFl$+0.097$ & \figTenFl$\mathbf{-0.215}$ & \figTenFl$-0.095$ & \figTenFl$-0.094$ & 0.61 & \textcolor{figTenyesfg}{yes} $\checkmark$\\
Qwen-7B & \figTenFl$+0.104$ & \figTenFl$+0.094$ & \figTenFl$\mathbf{+0.149}$ & \figTenFl$+0.084$ & \figTenFl$-0.098$ & \figTenFl$-0.099$ & \figTenFl$\mathbf{-0.121}$ & 0.86 & \textcolor{figTenyesfg}{yes} $\checkmark$\\
Llama-70B & \figTenFl$+0.098$ & \figTenFl$+0.095$ & \figTenFl$\mathbf{+0.156}$ & \figTenFl$+0.110$ & \figTenFl$-0.168$ & \figTenFl$-0.170$ & \figTenFl$\mathbf{-0.243}$ & 0.73 & \textcolor{figTenyesfg}{yes} $\checkmark$\\
\bottomrule
\end{tabular}}\par\vspace{2pt}
}
\caption{Sensitivity analysis for \textsc{StrategyQA-0503}
(``Do the James Bond and Doctor Who series have a similarity in format?'';
gold answer: \textbf{yes}).
\textbf{(A)} A fixed GPT-4o multi-answer CoT with verbalized confidences
and within-chain references.
\textbf{(B)} Schematic program with teacher-forced scores in the order
[GPT-4o, Qwen-7B, Llama-70B]. The answer priors use the teacher-forced
logit only; the verbalized initial confidences in (A) are not used.
\textbf{(C)} Sensitivities of $P(\mathrm{yes})$ to program parameters,
computed by automatic differentiation through the compiled program.
Bold marks the largest absolute sensitivity within each parameter group
for each model.
Within the yes/no evidence groups, GPT-4o peaks at P2/P6, whereas
Qwen-7B and Llama-70B peak at P3/P8.}
\label{fig:interpretability}
\end{figure}

\endgroup

%% file: checklist.tex
\section*{NeurIPS Paper Checklist}
\begin{enumerate}

\item {\bf Claims}
    \item[] Question: Do the main claims made in the abstract and introduction accurately reflect the paper's contributions and scope?
    \item[] Answer: \answerYes{} 
    \item[] Justification: All the main claims in the abstract and introduction are justified in Sections 3-5.

\item {\bf Limitations}
    \item[] Question: Does the paper discuss the limitations of the work performed by the authors?
    \item[] Answer: \answerYes{}  
    \item[] Justification: Limitations are descibed in Appendix A.

\item {\bf Theory assumptions and proofs}
    \item[] Question: For each theoretical result, does the paper provide the full set of assumptions and a complete (and correct) proof?
    \item[] Answer: \answerYes{} 
    \item[] Justification: The theoretical results with their assumptions and proof can be referred in Section 3, Appendix~\ref{appendix:proofs}.

    \item {\bf Experimental result reproducibility}
    \item[] Question: Does the paper fully disclose all the information needed to reproduce the main experimental results of the paper to the extent that it affects the main claims and/or conclusions of the paper (regardless of whether the code and data are provided or not)?
    \item[] Answer: \answerYes{} 
    \item[] Justification: We describe experiment setup in Appendix~\ref{appendix:setup} and we will release dataset and code upon acceptance. 

\item {\bf Open access to data and code}
    \item[] Question: Does the paper provide open access to the data and code, with sufficient instructions to faithfully reproduce the main experimental results, as described in supplemental material?
    \item[] Answer: \answerYes{} 
    \item[] Justification: We will release the data and code upon acceptance.

\item {\bf Experimental setting/details}
    \item[] Question: Does the paper specify all the training and test details (e.g., data splits, hyperparameters, how they were chosen, type of optimizer) necessary to understand the results?
    \item[] Answer: \answerYes{} 
    \item[] Justification: We describe experiment setup in Section 5 and Appendix~\ref{appendix:data} and~\ref{appendix:setup}. 

\item {\bf Experiment statistical significance}
    \item[] Question: Does the paper report error bars suitably and correctly defined or other appropriate information about the statistical significance of the experiments?
    \item[] Answer: \answerNo{} 
    \item[] Justification: Our experiments are intended primarily as exploratory analyses of the potential uses of the proposed language.

\item {\bf Experiments compute resources}
    \item[] Question: For each experiment, does the paper provide sufficient information on the computer resources (type of compute workers, memory, time of execution) needed to reproduce the experiments?
    \item[] Answer: \answerYes{} 
    \item[] Justification: We describe experiment setup in Section 5 and Appendix~\ref{appendix:data} and~\ref{appendix:setup}. 
    
\item {\bf Code of ethics}
    \item[] Question: Does the research conducted in the paper conform, in every respect, with the NeurIPS Code of Ethics \url{https://neurips.cc/public/EthicsGuidelines}?
    \item[] Answer: \answerYes{} 
    \item[] Justification: The authors have reviewed and conformed to the Code of Ethics.

\item {\bf Broader impacts}
    \item[] Question: Does the paper discuss both potential positive societal impacts and negative societal impacts of the work performed?
    \item[] Answer: \answerNA{} 
    \item[] Justification: There is no societal impact of the work performed.
    
\item {\bf Safeguards}
    \item[] Question: Does the paper describe safeguards that have been put in place for responsible release of data or models that have a high risk for misuse (e.g., pre-trained language models, image generators, or scraped datasets)?
    \item[] Answer: \answerNA{} 
    \item[] Justification: The paper poses no such risks.

\item {\bf Licenses for existing assets}
    \item[] Question: Are the creators or original owners of assets (e.g., code, data, models), used in the paper, properly credited and are the license and terms of use explicitly mentioned and properly respected?
    \item[] Answer: \answerYes{} 
    \item[] Justification: We describe experiment setup in Section 5 and Appendix~\ref{appendix:data} and~\ref{appendix:setup}. 
    \begin{itemize}
        \item The answer \answerNA{} means that the paper does not use existing assets.
        \item The authors should cite the original paper that produced the code package or dataset.
        \item The authors should state which version of the asset is used and, if possible, include a URL.
        \item The name of the license (e.g., CC-BY 4.0) should be included for each asset.
        \item For scraped data from a particular source (e.g., website), the copyright and terms of service of that source should be provided.
        \item If assets are released, the license, copyright information, and terms of use in the package should be provided. For popular datasets, \url{paperswithcode.com/datasets} has curated licenses for some datasets. Their licensing guide can help determine the license of a dataset.
        \item For existing datasets that are re-packaged, both the original license and the license of the derived asset (if it has changed) should be provided.
        \item If this information is not available online, the authors are encouraged to reach out to the asset's creators.
    \end{itemize}

\item {\bf New assets}
    \item[] Question: Are new assets introduced in the paper well documented and is the documentation provided alongside the assets?
    \item[] Answer: \answerYes{} 
    \item[] Justification: All code and resources are public.

\item {\bf Crowdsourcing and research with human subjects}
    \item[] Question: For crowdsourcing experiments and research with human subjects, does the paper include the full text of instructions given to participants and screenshots, if applicable, as well as details about compensation (if any)? 
    \item[] Answer: \answerNA{} 
    \item[] Justification: The paper does not involve crowdsourcing nor research with human subjects.

\item {\bf Institutional review board (IRB) approvals or equivalent for research with human subjects}
    \item[] Question: Does the paper describe potential risks incurred by study participants, whether such risks were disclosed to the subjects, and whether Institutional Review Board (IRB) approvals (or an equivalent approval/review based on the requirements of your country or institution) were obtained?
    \item[] Answer: \answerNA{} 
    \item[] Justification: The paper does not involve crowdsourcing nor research with human subjects.

\item {\bf Declaration of LLM usage}
    \item[] Question: Does the paper describe the usage of LLMs if it is an important, original, or non-standard component of the core methods in this research? Note that if the LLM is used only for writing, editing, or formatting purposes and does \emph{not} impact the core methodology, scientific rigor, or originality of the research, declaration is not required.
    \item[] Answer: \answerNA{} 
    \item[] Justification: The core method development in this research does not involve LLMs as any important, original, or non-standard components.

\end{enumerate}

%% file: cited.bib
@inproceedings{dries2015problog2,
  title={Problog2: Probabilistic logic programming},
  author={Dries, Anton and Kimmig, Angelika and Meert, Wannes and Renkens, Joris and Van den Broeck, Guy and Vlasselaer, Jonas and De Raedt, Luc},
  booktitle={Joint european conference on machine learning and knowledge discovery in databases},
  pages={312--315},
  year={2015},
  organization={Springer}
}

@article{yeo2025demystifying,
  title={Demystifying long chain-of-thought reasoning in llms},
  author={Yeo, Edward and Tong, Yuxuan and Niu, Morry and Neubig, Graham and Yue, Xiang},
  journal={arXiv preprint arXiv:2502.03373},
  year={2025}
}

@article{dijkstra1975guarded,
  title={Guarded commands, nondeterminacy and formal derivation of programs},
  author={Dijkstra, Edsger W},
  journal={Communications of the ACM},
  volume={18},
  number={8},
  pages={453--457},
  year={1975},
  publisher={ACM New York, NY, USA}
}

@article{geva2021did,
  title={Did aristotle use a laptop? a question answering benchmark with implicit reasoning strategies},
  author={Geva, Mor and Khashabi, Daniel and Segal, Elad and Khot, Tushar and Roth, Dan and Berant, Jonathan},
  journal={Transactions of the Association for Computational Linguistics},
  volume={9},
  pages={346--361},
  year={2021},
  publisher={MIT Press One Rogers Street, Cambridge, MA 02142-1209, USA journals-info~…}
}

@article{turpin2023language,
  title={Language models don't always say what they think: Unfaithful explanations in chain-of-thought prompting},
  author={Turpin, Miles and Michael, Julian and Perez, Ethan and Bowman, Samuel},
  journal={Advances in Neural Information Processing Systems},
  volume={36},
  pages={74952--74965},
  year={2023}
}

@article{chen2025towards,
  title={Towards reasoning era: A survey of long chain-of-thought for reasoning large language models},
  author={Chen, Qiguang and Qin, Libo and Liu, Jinhao and Peng, Dengyun and Guan, Jiannan and Wang, Peng and Hu, Mengkang and Zhou, Yuhang and Gao, Te and Che, Wanxiang},
  journal={arXiv preprint arXiv:2503.09567},
  year={2025}
}

@inproceedings{katoen2015understanding,
  title={Understanding probabilistic programs},
  author={Katoen, Joost-Pieter and Gretz, Friedrich and Jansen, Nils and Kaminski, Benjamin Lucien and Olmedo, Federico},
  booktitle={Correct System Design: Symposium in Honor of Ernst-R{\"u}diger Olderog on the Occasion of His 60th Birthday, Oldenburg, Germany, September 8-9, 2015, Proceedings},
  pages={15--32},
  year={2015},
  organization={Springer}
}

@article{lanham2023measuring,
  title={Measuring faithfulness in chain-of-thought reasoning},
  author={Lanham, Tamera and Chen, Anna and Radhakrishnan, Ansh and Steiner, Benoit and Denison, Carson and Hernandez, Danny and Li, Dustin and Durmus, Esin and Hubinger, Evan and Kernion, Jackson and others},
  journal={arXiv preprint arXiv:2307.13702},
  year={2023}
}

@article{setlur2024rewarding,
  title={Rewarding progress: Scaling automated process verifiers for llm reasoning},
  author={Setlur, Amrith and Nagpal, Chirag and Fisch, Adam and Geng, Xinyang and Eisenstein, Jacob and Agarwal, Rishabh and Agarwal, Alekh and Berant, Jonathan and Kumar, Aviral},
  journal={arXiv preprint arXiv:2410.08146},
  year={2024}
}

@article{cobbe2021training,
  title={Training verifiers to solve math word problems},
  author={Cobbe, Karl and Kosaraju, Vineet and Bavarian, Mohammad and Chen, Mark and Jun, Heewoo and Kaiser, Lukasz and Plappert, Matthias and Tworek, Jerry and Hilton, Jacob and Nakano, Reiichiro and others},
  journal={arXiv preprint arXiv:2110.14168},
  year={2021}
}

@inproceedings{richardson2026token,
  title={From Token Probabilities to Semantic Constraints: Towards Declarative Probabilistic Evaluation of Language Models},
  author={Richardson, Kyle and Anderson, Cullen and Balakrishnan, Pranav and Ban, Takuto and Ladia, Daksha and Gupta, Ankita and Hudspeth, Marisa},
  booktitle={Proceedings of EMNLP},
  year={2026}
}

@incollection{clark1977negation,
  title={Negation as failure},
  author={Clark, Keith L},
  booktitle={Logic and data bases},
  pages={293--322},
  year={1977},
  publisher={Springer}
}

@article{cheng2026analytica,
  title={Analytica: Soft propositional reasoning for robust and scalable llm-driven analysis},
  author={Cheng, Junyan and Richardson, Kyle and Chin, Peter},
  journal={Proceedings of ICLR},
  year={2026}
}

@article{cozman2020joy,
  title={The joy of probabilistic answer set programming: Semantics, complexity, expressivity, inference},
  author={Cozman, Fabio Gagliardi and Mau{\'a}, Denis Deratani},
  journal={International Journal of Approximate Reasoning},
  volume={125},
  pages={218--239},
  year={2020},
  publisher={Elsevier}
}

@article{stechly2024chain,
  title={Chain of thoughtlessness? an analysis of cot in planning},
  author={Stechly, Kaya and Valmeekam, Karthik and Kambhampati, Subbarao},
  journal={Advances in Neural Information Processing Systems},
  volume={37},
  pages={29106--29141},
  year={2024}
}

@article{lightman2023lets,
  title={Let's Verify Step by Step},
  author={Lightman, Hunter and Kosaraju, Vineet and Burda, Yura and Edwards, Harri and Baker, Bowen and Lee, Teddy and Leike, Jan and Schulman, John and Sutskever, Ilya and Cobbe, Karl},
  journal={arXiv preprint arXiv:2305.20050},
  year={2023}
}

@article{huang2025deep,
  title={Deep research agents: A systematic examination and roadmap},
  author={Huang, Yuxuan and Chen, Yihang and Zhang, Haozheng and Li, Kang and Zhou, Huichi and Fang, Meng and Yang, Linyi and Li, Xiaoguang and Shang, Lifeng and Xu, Songcen and others},
  journal={arXiv preprint arXiv:2506.18096},
  year={2025}
}

@article{wang2022self,
  title={Self-consistency improves chain of thought reasoning in language models},
  author={Wang, Xuezhi and Wei, Jason and Schuurmans, Dale and Le, Quoc and Chi, Ed and Narang, Sharan and Chowdhery, Aakanksha and Zhou, Denny},
  journal={arXiv preprint arXiv:2203.11171},
  year={2022}
}

@article{blondel2024elements,
  title={The elements of differentiable programming},
  author={Blondel, Mathieu and Roulet, Vincent},
  journal={arXiv preprint arXiv:2403.14606},
  year={2024}
}

@article{bi2024forest,
  title={Forest-of-thought: Scaling test-time compute for enhancing llm reasoning},
  author={Bi, Zhenni and Han, Kai and Liu, Chuanjian and Tang, Yehui and Wang, Yunhe},
  journal={arXiv preprint arXiv:2412.09078},
  year={2024}
}

@inproceedings{pfeffer2010practical,
  title={Practical probabilistic programming},
  author={Pfeffer, Avi},
  booktitle={International Conference on Inductive Logic Programming},
  pages={2--3},
  year={2010},
  organization={Springer}
}

@article{feng2024bird,
  title={Bird: A trustworthy bayesian inference framework for large language models},
  author={Feng, Yu and Zhou, Ben and Lin, Weidong and Roth, Dan},
  journal={Proceedings of ICLR},
  year={2025}
}

@article{khot2022decomposed,
  title={Decomposed prompting: A modular approach for solving complex tasks},
  author={Khot, Tushar and Trivedi, Harsh and Finlayson, Matthew and Fu, Yao and Richardson, Kyle and Clark, Peter and Sabharwal, Ashish},
  journal={arXiv preprint arXiv:2210.02406},
  year={2022}
}

@article{yang2024buffer,
  title={Buffer of thoughts: Thought-augmented reasoning with large language models},
  author={Yang, Ling and Yu, Zhaochen and Zhang, Tianjun and Cao, Shiyi and Xu, Minkai and Zhang, Wentao and Gonzalez, Joseph E and Cui, Bin},
  journal={Advances in Neural Information Processing Systems},
  volume={37},
  pages={113519--113544},
  year={2024}
}

@article{wei2022chain,
  title={Chain-of-thought prompting elicits reasoning in large language models},
  author={Wei, Jason and Wang, Xuezhi and Schuurmans, Dale and Bosma, Maarten and Xia, Fei and Chi, Ed and Le, Quoc V and Zhou, Denny and others},
  journal={Advances in neural information processing systems},
  volume={35},
  pages={24824--24837},
  year={2022}
}

@article{yao2023tree,
  title={Tree of thoughts: Deliberate problem solving with large language models},
  author={Yao, Shunyu and Yu, Dian and Zhao, Jeffrey and Shafran, Izhak and Griffiths, Tom and Cao, Yuan and Narasimhan, Karthik},
  journal={Advances in neural information processing systems},
  volume={36},
  pages={11809--11822},
  year={2023}
}

@article{liu2025tractable,
  title={Tractable Transformers for Flexible Conditional Generation},
  author={Liu, Anji and Liu, Xuejie and Zhao, Dayuan and Niepert, Mathias and Liang, Yitao and Broeck, Guy Van den},
  journal={arXiv preprint arXiv:2502.07616},
  year={2025}
}

@article{ahmed2024controllable,
  title={Controllable Generation via Locally Constrained Resampling},
  author={Ahmed, Kareem and Chang, Kai-Wei and Broeck, Guy Van den},
  journal={arXiv preprint arXiv:2410.13111},
  year={2024}
}

@inproceedings{zhang2023tractable,
  title={Tractable control for autoregressive language generation},
  author={Zhang, Honghua and Dang, Meihua and Peng, Nanyun and Van den Broeck, Guy},
  booktitle={International Conference on Machine Learning},
  pages={40932--40945},
  year={2023},
  organization={PMLR}
}

@article{zhong2026p2s,
  title={P2S: Probabilistic Process Supervision for General-Domain Reasoning Question Answering},
  author={Zhong, Wenlin and Liu, Chengyuan and Wu, Yiquan and Tan, Bovin and Sun, Changlong and Wang, Yi and Liu, Xiaozhong and Kuang, Kun},
  journal={arXiv preprint arXiv:2601.20649},
  year={2026}
}

@incollection{gordon2014probabilistic,
  title={Probabilistic programming},
  author={Gordon, Andrew D and Henzinger, Thomas A and Nori, Aditya V and Rajamani, Sriram K},
  booktitle={Future of software engineering proceedings},
  pages={167--181},
  year={2014}
}

@inproceedings{besta2024graph,
  title={Graph of thoughts: Solving elaborate problems with large language models},
  author={Besta, Maciej and Blach, Nils and Kubicek, Ales and Gerstenberger, Robert and Podstawski, Michal and Gianinazzi, Lukas and Gajda, Joanna and Lehmann, Tomasz and Niewiadomski, Hubert and Nyczyk, Piotr and others},
  booktitle={Proceedings of the AAAI Conference on Artificial Intelligence},
  volume={38},
  number={16},
  pages={17682--17690},
  year={2024}
}

@inproceedings{darwiche2011sdd,
  title={SDD: A new canonical representation of propositional knowledge bases},
  author={Darwiche, Adnan},
  booktitle={IJCAI Proceedings-International Joint Conference on Artificial Intelligence},
  volume={22},
  number={1},
  pages={819},
  year={2011}
}

@article{fierens2015inference,
  title={Inference and learning in probabilistic logic programs using weighted boolean formulas},
  author={Fierens, Daan and Van den Broeck, Guy and Renkens, Joris and Shterionov, Dimitar and Gutmann, Bernd and Thon, Ingo and Janssens, Gerda and De Raedt, Luc},
  journal={Theory and Practice of Logic Programming},
  volume={15},
  number={3},
  pages={358--401},
  year={2015},
  publisher={Cambridge University Press}
}

@article{garg2026probabilistic,
  title={Probabilistic Programs of Thought},
  author={Garg, Poorva and Geh, Renato Lui and Israel, Daniel and Millstein, Todd and Richardson, Kyle and Broeck, Guy Van den},
  journal={arXiv preprint arXiv:2604.17290},
  year={2026}
}

@article{manhaeve2018deepproblog,
  title={Deepproblog: Neural probabilistic logic programming},
  author={Manhaeve, Robin and Dumancic, Sebastijan and Kimmig, Angelika and Demeester, Thomas and De Raedt, Luc},
  journal={Advances in neural information processing systems},
  volume={31},
  year={2018}
}

@inproceedings{de2007problog,
  title={ProbLog: A probabilistic Prolog and its application in link discovery},
  author={De Raedt, Luc and Kimmig, Angelika and Toivonen, Hannu},
  booktitle={Proceedings of IJCAI},
  pages={2462--2467},
  year={2007},
}

@incollection{kwiatkowska2007stochastic,
  title={Stochastic Model Checking},
  author={Kwiatkowska, Marta and Norman, Gethin and Parker, David},
  booktitle={Formal Methods for Performance Evaluation},
  pages={220--270},
  year={2007},
  publisher={Springer}
}

@article{wu2025chain,
  title={Chain-of-Tools: Utilizing Massive Unseen Tools in the CoT Reasoning of Frozen Language Models},
  author={Wu, Mengsong and Zhu, Tong and Han, Han and Zhang, Xiang and Shao, Wenbiao and Chen, Wenliang},
  journal={arXiv preprint arXiv:2503.16779},
  year={2025}
}

@article{yao2022react,
  title={React: Synergizing reasoning and acting in language models},
  author={Yao, Shunyu and Zhao, Jeffrey and Yu, Dian and Du, Nan and Shafran, Izhak and Narasimhan, Karthik and Cao, Yuan},
  journal={arXiv preprint arXiv:2210.03629},
  year={2022}
}

@inproceedings{gao2023pal,
  title={Pal: Program-aided language models},
  author={Gao, Luyu and Madaan, Aman and Zhou, Shuyan and Alon, Uri and Liu, Pengfei and Yang, Yiming and Callan, Jamie and Neubig, Graham},
  booktitle={International conference on machine learning},
  pages={10764--10799},
  year={2023},
  organization={PMLR}
}

@article{ye2023satlm,
  title={Satlm: Satisfiability-aided language models using declarative prompting},
  author={Ye, Xi and Chen, Qiaochu and Dillig, Isil and Durrett, Greg},
  journal={Advances in Neural Information Processing Systems},
  volume={36},
  pages={45548--45580},
  year={2023}
}

@article{beurer2023prompting,
  title={Prompting is programming: A query language for large language models},
  author={Beurer-Kellner, Luca and Fischer, Marc and Vechev, Martin},
  journal={Proceedings of the ACM on Programming Languages},
  volume={7},
  number={PLDI},
  pages={1946--1969},
  year={2023},
  publisher={ACM New York, NY, USA}
}

@article{guo2025deepseek,
  title={Deepseek-r1: Incentivizing reasoning capability in llms via reinforcement learning},
  author={Guo, Daya and Yang, Dejian and Zhang, Haowei and Song, Junxiao and Zhang, Ruoyu and Xu, Runxin and Zhu, Qihao and Ma, Shirong and Wang, Peiyi and Bi, Xiao and others},
  journal={arXiv preprint arXiv:2501.12948},
  year={2025}
}

@inproceedings{yidou2025trace,
  title={Trace back from the future: A probabilistic reasoning approach to controllable language generation},
  author={Yidou-Weng, Gwen and Wang, Benjie and Van den Broeck, Guy},
  booktitle={Proceedings of the 42nd International Conference on Machine Learning (ICML)},
  year={2025}
}

@article{richardson2024understanding,
  title={Understanding the logic of direct preference alignment through logic},
  author={Richardson, Kyle and Srikumar, Vivek and Sabharwal, Ashish},
  journal={Proceedings of ICML},
  year={2025}
}

@article{dohan2022language,
  title={Language model cascades},
  author={Dohan, David and Xu, Winnie and Lewkowycz, Aitor and Austin, Jacob and Bieber, David and Lopes, Raphael Gontijo and Wu, Yuhuai and Michalewski, Henryk and Saurous, Rif A and Sohl-Dickstein, Jascha and others},
  journal={arXiv preprint arXiv:2207.10342},
  year={2022}
}

@article{ahmed2022semantic,
  title={Semantic probabilistic layers for neuro-symbolic learning},
  author={Ahmed, Kareem and Teso, Stefano and Chang, Kai-Wei and Van den Broeck, Guy and Vergari, Antonio},
  journal={Advances in Neural Information Processing Systems},
  volume={35},
  pages={29944--29959},
  year={2022}
}

@article{wong2023word,
  title={From word models to world models: Translating from natural language to the probabilistic language of thought},
  author={Wong, Lionel and Grand, Gabriel and Lew, Alexander K and Goodman, Noah D and Mansinghka, Vikash K and Andreas, Jacob and Tenenbaum, Joshua B},
  journal={arXiv preprint arXiv:2306.12672},
  year={2023}
}

@article{xiong2023can,
  title={Can llms express their uncertainty? an empirical evaluation of confidence elicitation in llms},
  author={Xiong, Miao and Hu, Zhiyuan and Lu, Xinyang and Li, Yifei and Fu, Jie and He, Junxian and Hooi, Bryan},
  journal={Proceedings of ICLR},
  year={2024}
}

@article{van2018introduction,
  title={An introduction to probabilistic programming},
  author={Van de Meent, Jan-Willem and Paige, Brooks and Yang, Hongseok and Wood, Frank},
  journal={arXiv preprint arXiv:1809.10756},
  year={2018}
}

@article{holtzen2020scaling,
  title={Scaling exact inference for discrete probabilistic programs},
  author={Holtzen, Steven and Van den Broeck, Guy and Millstein, Todd},
  journal={Proceedings of the ACM on Programming Languages},
  volume={4},
  number={OOPSLA},
  pages={1--31},
  year={2020},
  publisher={ACM New York, NY, USA}
}

@article{raedt2016statistical,
  title={Statistical relational artificial intelligence: Logic, probability, and computation},
  author={De Raedt, Luc and Kersting, Kristian and Natarajan, Sriraam and Poole, David},
  journal={Synthesis lectures on artificial intelligence and machine learning},
  volume={10},
  number={2},
  pages={1--189},
  year={2016},
  publisher={Springer}
}

@inproceedings{mo2024tree,
  title={Tree of uncertain thoughts reasoning for large language models},
  author={Mo, Shentong and Xin, Miao},
  booktitle={ICASSP 2024-2024 IEEE International Conference on Acoustics, Speech and Signal Processing (ICASSP)},
  pages={12742--12746},
  year={2024},
  organization={IEEE}
}

@article{calanzone2024logically,
  title={Logically Consistent Language Models via Neuro-Symbolic Integration},
  author={Calanzone, Diego and Teso, Stefano and Vergari, Antonio},
  journal={arXiv preprint arXiv:2409.13724},
  year={2024}
}

@article{li2023scallop,
  title={Scallop: A language for neurosymbolic programming},
  author={Li, Ziyang and Huang, Jiani and Naik, Mayur},
  journal={Proceedings of the ACM on Programming Languages},
  volume={7},
  number={PLDI},
  pages={1463--1487},
  year={2023},
  publisher={ACM New York, NY, USA}
}

@article{de2015probabilistic,
  title={Probabilistic (logic) programming concepts},
  author={De Raedt, Luc and Kimmig, Angelika},
  journal={Machine Learning},
  volume={100},
  pages={5--47},
  year={2015},
  publisher={Springer}
}

@article{lew2023sequential,
  title={Sequential monte carlo steering of large language models using probabilistic programs},
  author={Lew, Alexander K and Zhi-Xuan, Tan and Grand, Gabriel and Mansinghka, Vikash K},
  journal={arXiv preprint arXiv:2306.03081},
  year={2023}
}

@inproceedings{saad2021sppl,
  title={SPPL: probabilistic programming with fast exact symbolic inference},
  author={Saad, Feras A and Rinard, Martin C and Mansinghka, Vikash K},
  booktitle={Proceedings of the 42nd acm sigplan international conference on programming language design and implementation},
  pages={804--819},
  year={2021}
}

@article{xiang2025towards,
  title={Towards system 2 reasoning in llms: Learning how to think with meta chain-of-thought},
  author={Xiang, Violet and Snell, Charlie and Gandhi, Kanishk and Albalak, Alon and Singh, Anikait and Blagden, Chase and Phung, Duy and Rafailov, Rafael and Lile, Nathan and Mahan, Dakota and others},
  journal={arXiv preprint arXiv:2501.04682},
  year={2025}
}

@book{winskel1993formal,
title={The Formal Semantics of Programming Languages: An Introduction},
author={Winskel, Glynn},
year={1993},
publisher={MIT Press}
}

@article{darwiche2002knowledge,
  title={A knowledge compilation map},
  author={Darwiche, Adnan and Marquis, Pierre},
  journal={Journal of Artificial Intelligence Research},
  volume={17},
  pages={229--264},
  year={2002}
}

@incollection{darwiche2021tractable,
  title={Tractable Boolean and arithmetic circuits},
  author={Darwiche, Adnan},
  booktitle={Neuro-Symbolic Artificial Intelligence: The State of the Art},
  pages={146--172},
  year={2021},
  publisher={IOS Press}
}

@article{chavira2008probabilistic,
  title={On probabilistic inference by weighted model counting},
  author={Chavira, Mark and Darwiche, Adnan},
  journal={Artificial Intelligence},
  volume={172},
  number={6-7},
  pages={772--799},
  year={2008},
  publisher={Elsevier}
}

@inproceedings{xu2018semantic,
  title = {A {{Semantic Loss Function}} for {{Deep Learning}} with {{Symbolic Knowledge}}},
  booktitle = {Proceedings of ICML},
  author = {Xu, Jingyi and Zhang, Zilu and Friedman, Tal and Liang, Yitao and Broeck, Guy},
  year = {2018},
  pages = {5498--5507},
}

@misc{openai2024gpt4ocard,
      title={GPT-4o System Card}, 
      author={OpenAI and : and Aaron Hurst and Adam Lerer and Adam P. Goucher and Adam Perelman and Aditya Ramesh and Aidan Clark and AJ Ostrow and Akila Welihinda and Alan Hayes and Alec Radford and Aleksander Mądry and Alex Baker-Whitcomb and Alex Beutel and Alex Borzunov and Alex Carney and Alex Chow and Alex Kirillov and Alex Nichol and Alex Paino and Alex Renzin and Alex Tachard Passos and Alexander Kirillov and Alexi Christakis and Alexis Conneau and Ali Kamali and Allan Jabri and Allison Moyer and Allison Tam and Amadou Crookes and Amin Tootoochian and Amin Tootoonchian and Ananya Kumar and Andrea Vallone and Andrej Karpathy and Andrew Braunstein and Andrew Cann and Andrew Codispoti and Andrew Galu and Andrew Kondrich and Andrew Tulloch and Andrey Mishchenko and Angela Baek and Angela Jiang and Antoine Pelisse and Antonia Woodford and Anuj Gosalia and Arka Dhar and Ashley Pantuliano and Avi Nayak and Avital Oliver and Barret Zoph and Behrooz Ghorbani and Ben Leimberger and Ben Rossen and Ben Sokolowsky and Ben Wang and Benjamin Zweig and Beth Hoover and Blake Samic and Bob McGrew and Bobby Spero and Bogo Giertler and Bowen Cheng and Brad Lightcap and Brandon Walkin and Brendan Quinn and Brian Guarraci and Brian Hsu and Bright Kellogg and Brydon Eastman and Camillo Lugaresi and Carroll Wainwright and Cary Bassin and Cary Hudson and Casey Chu and Chad Nelson and Chak Li and Chan Jun Shern and Channing Conger and Charlotte Barette and Chelsea Voss and Chen Ding and Cheng Lu and Chong Zhang and Chris Beaumont and Chris Hallacy and Chris Koch and Christian Gibson and Christina Kim and Christine Choi and Christine McLeavey and Christopher Hesse and Claudia Fischer and Clemens Winter and Coley Czarnecki and Colin Jarvis and Colin Wei and Constantin Koumouzelis and Dane Sherburn and Daniel Kappler and Daniel Levin and Daniel Levy and David Carr and David Farhi and David Mely and David Robinson and David Sasaki and Denny Jin and Dev Valladares and Dimitris Tsipras and Doug Li and Duc Phong Nguyen and Duncan Findlay and Edede Oiwoh and Edmund Wong and Ehsan Asdar and Elizabeth Proehl and Elizabeth Yang and Eric Antonow and Eric Kramer and Eric Peterson and Eric Sigler and Eric Wallace and Eugene Brevdo and Evan Mays and Farzad Khorasani and Felipe Petroski Such and Filippo Raso and Francis Zhang and Fred von Lohmann and Freddie Sulit and Gabriel Goh and Gene Oden and Geoff Salmon and Giulio Starace and Greg Brockman and Hadi Salman and Haiming Bao and Haitang Hu and Hannah Wong and Haoyu Wang and Heather Schmidt and Heather Whitney and Heewoo Jun and Hendrik Kirchner and Henrique Ponde de Oliveira Pinto and Hongyu Ren and Huiwen Chang and Hyung Won Chung and Ian Kivlichan and Ian O'Connell and Ian O'Connell and Ian Osband and Ian Silber and Ian Sohl and Ibrahim Okuyucu and Ikai Lan and Ilya Kostrikov and Ilya Sutskever and Ingmar Kanitscheider and Ishaan Gulrajani and Jacob Coxon and Jacob Menick and Jakub Pachocki and James Aung and James Betker and James Crooks and James Lennon and Jamie Kiros and Jan Leike and Jane Park and Jason Kwon and Jason Phang and Jason Teplitz and Jason Wei and Jason Wolfe and Jay Chen and Jeff Harris and Jenia Varavva and Jessica Gan Lee and Jessica Shieh and Ji Lin and Jiahui Yu and Jiayi Weng and Jie Tang and Jieqi Yu and Joanne Jang and Joaquin Quinonero Candela and Joe Beutler and Joe Landers and Joel Parish and Johannes Heidecke and John Schulman and Jonathan Lachman and Jonathan McKay and Jonathan Uesato and Jonathan Ward and Jong Wook Kim and Joost Huizinga and Jordan Sitkin and Jos Kraaijeveld and Josh Gross and Josh Kaplan and Josh Snyder and Joshua Achiam and Joy Jiao and Joyce Lee and Juntang Zhuang and Justyn Harriman and Kai Fricke and Kai Hayashi and Karan Singhal and Katy Shi and Kavin Karthik and Kayla Wood and Kendra Rimbach and Kenny Hsu and Kenny Nguyen and Keren Gu-Lemberg and Kevin Button and Kevin Liu and Kiel Howe and Krithika Muthukumar and Kyle Luther and Lama Ahmad and Larry Kai and Lauren Itow and Lauren Workman and Leher Pathak and Leo Chen and Li Jing and Lia Guy and Liam Fedus and Liang Zhou and Lien Mamitsuka and Lilian Weng and Lindsay McCallum and Lindsey Held and Long Ouyang and Louis Feuvrier and Lu Zhang and Lukas Kondraciuk and Lukasz Kaiser and Luke Hewitt and Luke Metz and Lyric Doshi and Mada Aflak and Maddie Simens and Madelaine Boyd and Madeleine Thompson and Marat Dukhan and Mark Chen and Mark Gray and Mark Hudnall and Marvin Zhang and Marwan Aljubeh and Mateusz Litwin and Matthew Zeng and Max Johnson and Maya Shetty and Mayank Gupta and Meghan Shah and Mehmet Yatbaz and Meng Jia Yang and Mengchao Zhong and Mia Glaese and Mianna Chen and Michael Janner and Michael Lampe and Michael Petrov and Michael Wu and Michele Wang and Michelle Fradin and Michelle Pokrass and Miguel Castro and Miguel Oom Temudo de Castro and Mikhail Pavlov and Miles Brundage and Miles Wang and Minal Khan and Mira Murati and Mo Bavarian and Molly Lin and Murat Yesildal and Nacho Soto and Natalia Gimelshein and Natalie Cone and Natalie Staudacher and Natalie Summers and Natan LaFontaine and Neil Chowdhury and Nick Ryder and Nick Stathas and Nick Turley and Nik Tezak and Niko Felix and Nithanth Kudige and Nitish Keskar and Noah Deutsch and Noel Bundick and Nora Puckett and Ofir Nachum and Ola Okelola and Oleg Boiko and Oleg Murk and Oliver Jaffe and Olivia Watkins and Olivier Godement and Owen Campbell-Moore and Patrick Chao and Paul McMillan and Pavel Belov and Peng Su and Peter Bak and Peter Bakkum and Peter Deng and Peter Dolan and Peter Hoeschele and Peter Welinder and Phil Tillet and Philip Pronin and Philippe Tillet and Prafulla Dhariwal and Qiming Yuan and Rachel Dias and Rachel Lim and Rahul Arora and Rajan Troll and Randall Lin and Rapha Gontijo Lopes and Raul Puri and Reah Miyara and Reimar Leike and Renaud Gaubert and Reza Zamani and Ricky Wang and Rob Donnelly and Rob Honsby and Rocky Smith and Rohan Sahai and Rohit Ramchandani and Romain Huet and Rory Carmichael and Rowan Zellers and Roy Chen and Ruby Chen and Ruslan Nigmatullin and Ryan Cheu and Saachi Jain and Sam Altman and Sam Schoenholz and Sam Toizer and Samuel Miserendino and Sandhini Agarwal and Sara Culver and Scott Ethersmith and Scott Gray and Sean Grove and Sean Metzger and Shamez Hermani and Shantanu Jain and Shengjia Zhao and Sherwin Wu and Shino Jomoto and Shirong Wu and Shuaiqi and Xia and Sonia Phene and Spencer Papay and Srinivas Narayanan and Steve Coffey and Steve Lee and Stewart Hall and Suchir Balaji and Tal Broda and Tal Stramer and Tao Xu and Tarun Gogineni and Taya Christianson and Ted Sanders and Tejal Patwardhan and Thomas Cunninghman and Thomas Degry and Thomas Dimson and Thomas Raoux and Thomas Shadwell and Tianhao Zheng and Todd Underwood and Todor Markov and Toki Sherbakov and Tom Rubin and Tom Stasi and Tomer Kaftan and Tristan Heywood and Troy Peterson and Tyce Walters and Tyna Eloundou and Valerie Qi and Veit Moeller and Vinnie Monaco and Vishal Kuo and Vlad Fomenko and Wayne Chang and Weiyi Zheng and Wenda Zhou and Wesam Manassra and Will Sheu and Wojciech Zaremba and Yash Patil and Yilei Qian and Yongjik Kim and Youlong Cheng and Yu Zhang and Yuchen He and Yuchen Zhang and Yujia Jin and Yunxing Dai and Yury Malkov},
      year={2024},
      eprint={2410.21276},
      archivePrefix={arXiv},
      primaryClass={cs.CL},
      url={https://arxiv.org/abs/2410.21276}, 
}

@inproceedings{clark-etal-2019-boolq,
    title = "{B}ool{Q}: Exploring the Surprising Difficulty of Natural Yes/No Questions",
    author = "Clark, Christopher  and
      Lee, Kenton  and
      Chang, Ming-Wei  and
      Kwiatkowski, Tom  and
      Collins, Michael  and
      Toutanova, Kristina",
    editor = "Burstein, Jill  and
      Doran, Christy  and
      Solorio, Thamar",
    booktitle = "Proceedings of the 2019 Conference of the North {A}merican Chapter of the Association for Computational Linguistics: Human Language Technologies, Volume 1 (Long and Short Papers)",
    month = jun,
    year = "2019",
    address = "Minneapolis, Minnesota",
    publisher = "Association for Computational Linguistics",
    url = "https://aclanthology.org/N19-1300/",
    doi = "10.18653/v1/N19-1300",
    pages = "2924--2936"
}

@article{geva-etal-2021-aristotle,
    title = "Did Aristotle Use a Laptop? A Question Answering Benchmark with Implicit Reasoning Strategies",
    author = "Geva, Mor  and
      Khashabi, Daniel  and
      Segal, Elad  and
      Khot, Tushar  and
      Roth, Dan  and
      Berant, Jonathan",
    editor = "Roark, Brian  and
      Nenkova, Ani",
    journal = "Transactions of the Association for Computational Linguistics",
    volume = "9",
    year = "2021",
    address = "Cambridge, MA",
    publisher = "MIT Press",
    url = "https://aclanthology.org/2021.tacl-1.21/",
    doi = "10.1162/tacl_a_00370",
    pages = "346--361"
}

@misc{suzgun2022challengingbigbenchtaskschainofthought,
      title={Challenging BIG-Bench Tasks and Whether Chain-of-Thought Can Solve Them}, 
      author={Mirac Suzgun and Nathan Scales and Nathanael Schärli and Sebastian Gehrmann and Yi Tay and Hyung Won Chung and Aakanksha Chowdhery and Quoc V. Le and Ed H. Chi and Denny Zhou and Jason Wei},
      year={2022},
      eprint={2210.09261},
      archivePrefix={arXiv},
      primaryClass={cs.CL},
      url={https://arxiv.org/abs/2210.09261}, 
}

@misc{kadavath2022languagemodelsmostlyknow,
      title={Language Models (Mostly) Know What They Know}, 
      author={Saurav Kadavath and Tom Conerly and Amanda Askell and Tom Henighan and Dawn Drain and Ethan Perez and Nicholas Schiefer and Zac Hatfield-Dodds and Nova DasSarma and Eli Tran-Johnson and Scott Johnston and Sheer El-Showk and Andy Jones and Nelson Elhage and Tristan Hume and Anna Chen and Yuntao Bai and Sam Bowman and Stanislav Fort and Deep Ganguli and Danny Hernandez and Josh Jacobson and Jackson Kernion and Shauna Kravec and Liane Lovitt and Kamal Ndousse and Catherine Olsson and Sam Ringer and Dario Amodei and Tom Brown and Jack Clark and Nicholas Joseph and Ben Mann and Sam McCandlish and Chris Olah and Jared Kaplan},
      year={2022},
      eprint={2207.05221},
      archivePrefix={arXiv},
      primaryClass={cs.CL},
      url={https://arxiv.org/abs/2207.05221}, 
}

@inproceedings{magister-etal-2023-teaching,
    title = "Teaching Small Language Models to Reason",
    author = "Magister, Lucie Charlotte  and
      Mallinson, Jonathan  and
      Adamek, Jakub  and
      Malmi, Eric  and
      Severyn, Aliaksei",
    editor = "Rogers, Anna  and
      Boyd-Graber, Jordan  and
      Okazaki, Naoaki",
    booktitle = "Proceedings of the 61st Annual Meeting of the Association for Computational Linguistics (Volume 2: Short Papers)",
    month = jul,
    year = "2023",
    address = "Toronto, Canada",
    publisher = "Association for Computational Linguistics",
    url = "https://aclanthology.org/2023.acl-short.151/",
    doi = "10.18653/v1/2023.acl-short.151",
    pages = "1773--1781"
}

@inproceedings{chen-etal-2025-unveiling-key,
    title = "Unveiling the Key Factors for Distilling Chain-of-Thought Reasoning",
    author = "Chen, Xinghao  and
      Sun, Zhijing  and
      Wenjin, Guo  and
      Zhang, Miaoran  and
      Chen, Yanjun  and
      Sun, Yirong  and
      Su, Hui  and
      Pan, Yijie  and
      Klakow, Dietrich  and
      Li, Wenjie  and
      Shen, Xiaoyu",
    editor = "Che, Wanxiang  and
      Nabende, Joyce  and
      Shutova, Ekaterina  and
      Pilehvar, Mohammad Taher",
    booktitle = "Findings of the Association for Computational Linguistics: ACL 2025",
    month = jul,
    year = "2025",
    address = "Vienna, Austria",
    publisher = "Association for Computational Linguistics",
    url = "https://aclanthology.org/2025.findings-acl.782/",
    doi = "10.18653/v1/2025.findings-acl.782",
    pages = "15094--15119",
    ISBN = "979-8-89176-256-5"
}

@inproceedings{
sclar2024quantifying,
title={Quantifying Language Models' Sensitivity to Spurious Features in Prompt Design or: How I learned to start worrying about prompt formatting},
author={Melanie Sclar and Yejin Choi and Yulia Tsvetkov and Alane Suhr},
booktitle={The Twelfth International Conference on Learning Representations},
year={2024},
url={https://openreview.net/forum?id=RIu5lyNXjT}
}

@article{
chen2024a,
title={A Survey on Large Language Models for Critical Societal Domains: Finance, Healthcare, and Law},
author={Zhiyu Chen and Jing Ma and Xinlu Zhang and Nan Hao and An Yan and Armineh Nourbakhsh and Xianjun Yang and Julian McAuley and Linda Ruth Petzold and William Yang Wang},
journal={Transactions on Machine Learning Research},
issn={2835-8856},
year={2024},
url={https://openreview.net/forum?id=upAWnMgpnH},
note={Survey Certification}
}

@inproceedings{
feng2026vericot,
title={VeriCoT: Neuro-symbolic Chain-of-Thought Validation via Logical Consistency Checks},
author={Yu Feng and Nathaniel Weir and Kaj Bostrom and Sam Bayless and Darion Cassel and Sapana Chaudhary and Benjamin Kiesl-Reiter and Huzefa Rangwala},
booktitle={The Fourteenth International Conference on Learning Representations},
year={2026},
url={https://openreview.net/forum?id=zHuV3Vatov}
}

@inproceedings{quan-etal-2024-verification,
    title = "Verification and Refinement of Natural Language Explanations through {LLM}-Symbolic Theorem Proving",
    author = "Quan, Xin  and
      Valentino, Marco  and
      Dennis, Louise A.  and
      Freitas, Andre",
    editor = "Al-Onaizan, Yaser  and
      Bansal, Mohit  and
      Chen, Yun-Nung",
    booktitle = "Proceedings of the 2024 Conference on Empirical Methods in Natural Language Processing",
    month = nov,
    year = "2024",
    address = "Miami, Florida, USA",
    publisher = "Association for Computational Linguistics",
    url = "https://aclanthology.org/2024.emnlp-main.172/",
    doi = "10.18653/v1/2024.emnlp-main.172",
    pages = "2933--2958"
}

@article{Lew_2023,
   title={ADEV: Sound Automatic Differentiation of Expected Values of Probabilistic Programs},
   volume={7},
   ISSN={2475-1421},
   url={http://dx.doi.org/10.1145/3571198},
   DOI={10.1145/3571198},
   number={POPL},
   journal={Proceedings of the ACM on Programming Languages},
   publisher={Association for Computing Machinery (ACM)},
   author={Lew, Alexander K. and Huot, Mathieu and Staton, Sam and Mansinghka, Vikash K.},
   year={2023},
   month=Jan, pages={121–153} }

@article{Tjoa_2025,
   title={Tuning Random Generators: Property-Based Testing as Probabilistic Programming},
   volume={9},
   ISSN={2475-1421},
   url={http://dx.doi.org/10.1145/3763082},
   DOI={10.1145/3763082},
   number={OOPSLA2},
   journal={Proceedings of the ACM on Programming Languages},
   publisher={Association for Computing Machinery (ACM)},
   author={Tjoa, Ryan and Garg, Poorva and Goldstein, Harrison and Millstein, Todd and Pierce, Benjamin C. and Van den Broeck, Guy},
   year={2025},
   month=Oct, pages={894–921} }

@inproceedings{
agarwal2024onpolicy,
title={On-Policy Distillation of Language Models: Learning from Self-Generated Mistakes},
author={Rishabh Agarwal and Nino Vieillard and Yongchao Zhou and Piotr Stanczyk and Sabela Ramos Garea and Matthieu Geist and Olivier Bachem},
booktitle={The Twelfth International Conference on Learning Representations},
year={2024},
url={https://openreview.net/forum?id=3zKtaqxLhW}
}

@misc{zhao2026selfdistilledreasoneronpolicyselfdistillation,
      title={Self-Distilled Reasoner: On-Policy Self-Distillation for Large Language Models}, 
      author={Siyan Zhao and Zhihui Xie and Mengchen Liu and Jing Huang and Guan Pang and Feiyu Chen and Aditya Grover},
      year={2026},
      eprint={2601.18734},
      archivePrefix={arXiv},
      primaryClass={cs.LG},
      url={https://arxiv.org/abs/2601.18734}, 
}

@misc{holtzen2019symbolicexactinferencediscrete,
      title={Symbolic Exact Inference for Discrete Probabilistic Programs}, 
      author={Steven Holtzen and Todd Millstein and Guy Van den Broeck},
      year={2019},
      eprint={1904.02079},
      archivePrefix={arXiv},
      primaryClass={cs.PL},
      url={https://arxiv.org/abs/1904.02079}, 
}
